\pdfoutput=1

\documentclass[10pt,twocolumn,letterpaper]{article}

\usepackage[pagenumbers]{wacv}      %

\usepackage{bm}
\usepackage{array}
\usepackage{xspace}
\usepackage{tikz}\usetikzlibrary{arrows.meta,positioning,calc} %

\newtheorem{prop}{Proposition}
\newcommand{\setprop}[1]{\renewcommand{\theprop}{#1}}
\newcommand{\pref}[1]{Prop.~\ref{#1}}

\usepackage{listings}

\definecolor{wacvblue}{rgb}{0.21,0.49,0.74}
\usepackage[breaklinks,colorlinks,allcolors=wacvblue]{hyperref} %

\def\wacvPaperID{*****} %
\def\confName{WACV}
\def\confYear{2027}

\title{Which Slides to Label? Choosing Training Slides and Planning Random Validation Samples for Pathology AI}

\author{Devansh Lalwani\quad Swapnil Bhat\quad Maulik Shah\quad Venkat Anand Reddy Shoda\\
TurocratesAI Private Limited\\[4pt] {\small Correspondence: \tt founders@turocrates.ai}}  %

\usepackage[absolute]{textpos}
\newcommand{\ieeenotice}{\begin{textblock*}{6.875in}(0.8125in,0.35in)\noindent\centering\scriptsize
\copyright~2027 IEEE. Personal use of this material is permitted. Permission from IEEE must be obtained for all other uses, in any current or future media, including reprinting/republishing this material for advertising or promotional purposes, creating new collective works, for resale or redistribution to servers or lists, or reuse of any copyrighted component of this work in other works.
Accepted version; Vision for Biomedical Discovery (CVPath+Vision4Neuro) workshop at WACV 2027.
\end{textblock*}}

\begin{document}

\maketitle
\ieeenotice
\begin{abstract}
The College of American Pathologists recommends validating whole slide imaging on at least 60 cases~\cite{pantanowitz2013cap,evans2022cap}; that guidance concerns the imaging system, not an AI model. %
A laboratory adopting pathology AI must also decide which slides to label when training a model, and which slides to read when checking a locked model on its own archive.
We compared these choices on three public archives.
For training, choosing slides by foundation-model image features gave modest, setting-dependent gains: on PANDA, about 2 AUROC points over random slides averaged over budgets of 25 and 50 slides, less than labelling twice as many random slides added, and a gain of more than 0.5 points over random slides drawn within each source was not established. %
Laboratories can start with random slides.
For checking a locked model, we turn established acceptance sampling into a checklist: fix the archive and the acceptable error limit, read a recorded random sample of planned size, compare the number of wrong slides with precomputed pass and fail cutoffs, and stop once the remaining slides cannot change the decision.
Sixty slides are often too few: zero errors in 60 random slides cannot show that a 2{,}221-slide archive meets a 5\% error limit, while 408 slides give at least an 80\% chance of the right decision when the true error is 2\% or less, or 8\% or more. %
The analyses are retrospective and exploratory, most training comparisons use one simple classifier, and audit results concern agreement with fixed reference labels on the archive studied.
\end{abstract}

\section{Introduction}
\label{sec:intro}
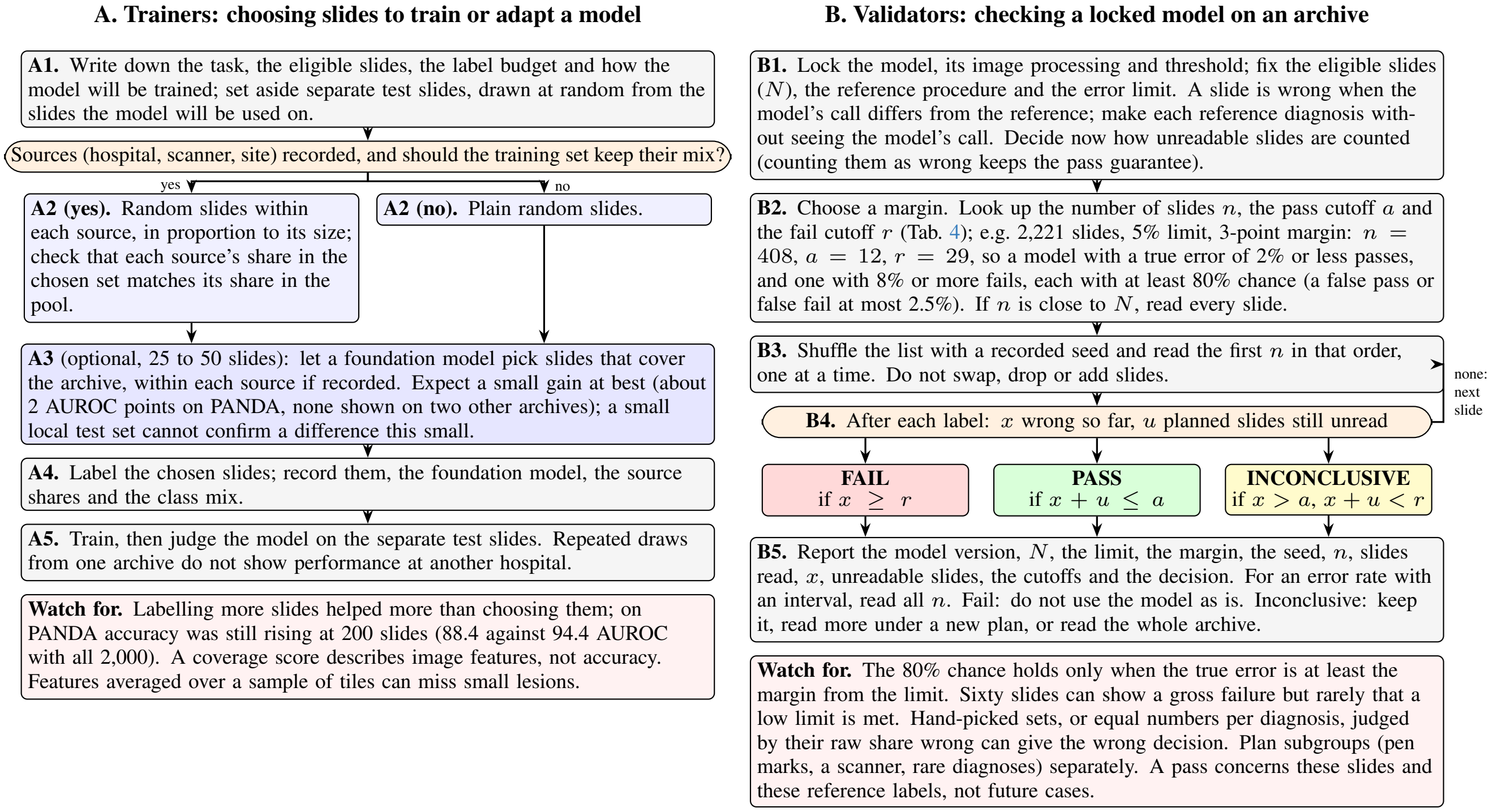
\begin{figure*}[t]
\centering
\tikzset{
  st/.style={draw, rounded corners=2pt, fill=#1, align=left, font=\scriptsize, inner sep=2.2pt, text width=0.455\textwidth},
  st/.default={black!4},
  dec/.style={draw, rounded corners=6pt, fill=orange!12, align=center, font=\scriptsize, inner sep=2pt},
  out/.style={draw, rounded corners=2pt, fill=#1, align=center, font=\scriptsize\bfseries, inner sep=2pt, minimum height=4.2mm},
  ar/.style={-{Stealth[length=1.6mm]}, semithick},
  lane/.style={font=\footnotesize\bfseries, align=center},
}
\begin{tikzpicture}[node distance=1.5mm]
\node[lane] (TA) {A. Trainers: choosing slides to train or adapt a model};
\node[st, below=of TA] (A1) {\textbf{A1.} Write down the task, the eligible slides, the label budget and how the model will be trained; set aside separate test slides, drawn at random from the slides the model will be used on.};
\node[dec, below=of A1] (Ad) {Sources (hospital, scanner, site) recorded, and should the training set keep their mix?};
\node[st={blue!6}, below=2.4mm of Ad, xshift=-0.118\textwidth, text width=0.215\textwidth] (A2a) {\textbf{A2 (yes).} Random slides within each source, in proportion to its size; check that each source's share in the chosen set matches its share in the pool.}; %
\node[st={blue!6}, below=2.4mm of Ad, xshift=0.118\textwidth, text width=0.215\textwidth] (A2b) {\textbf{A2 (no).} Plain random slides.};
\node[st={blue!10}, anchor=north, yshift=-2.4mm] (A3) at (A1.south |- A2a.south) {\textbf{A3} (optional, 25 to 50 slides): let a foundation model pick slides that cover the archive, within each source if recorded. Expect a small gain at best (about 2 AUROC points on PANDA, none shown on two other archives); a small local test set cannot confirm a difference this small.}; %
\node[st, below=of A3] (A4) {\textbf{A4.} Label the chosen slides; record them, the foundation model, the source shares and the class mix.}; %
\node[st, below=of A4] (A5) {\textbf{A5.} Train, then judge the model on the separate test slides. Repeated draws from one archive do not show performance at another hospital.};
\node[st={red!5}, below=of A5] (Aw) {\textbf{Watch for.} Labelling more slides helped more than choosing them; on PANDA accuracy was still rising at 200 slides (88.4 against 94.4 AUROC with all 2{,}000). A coverage score describes image features, not accuracy. Features averaged over a sample of tiles can miss small lesions.}; %
\draw[ar] (A1) -- (Ad);
\draw[ar] (Ad.south) -- ++(0,-1mm) -| node[pos=0.75, left, font=\tiny]{yes} (A2a.north);
\draw[ar] (Ad.south) -- ++(0,-1mm) -| node[pos=0.75, right, font=\tiny]{no} (A2b.north);
\draw[ar] (A2a.south) -- (A2a.south |- A3.north);
\draw[ar] (A2b.south) -- (A2b.south |- A3.north);
\draw[ar] (A3) -- (A4); \draw[ar] (A4) -- (A5);
\begin{scope}[xshift=0.488\textwidth]
\node[lane] (VB) {B. Validators: checking a locked model on an archive};
\node[st, below=of VB] (B1) {\textbf{B1.} Lock the model, its image processing and threshold; fix the eligible slides ($N$), the reference procedure and the error limit. A slide is wrong when the model's call differs from the reference; make each reference diagnosis without seeing the model's call. Decide now how unreadable slides are counted (counting them as wrong keeps the pass guarantee).};
\node[st, below=of B1] (B2) {\textbf{B2.} Choose a margin. Look up the number of slides $n$, the pass cutoff $a$ and the fail cutoff $r$ (\cref{tab:plan}); e.g.\ 2{,}221 slides, 5\% limit, 3-point margin: $n=408$, $a=12$, $r=29$, so a model with a true error of 2\% or less passes, and one with 8\% or more fails, each with at least 80\% chance (a false pass or false fail at most 2.5\%). If $n$ is close to $N$, read every slide.}; %
\node[st, below=of B2] (B3) {\textbf{B3.} Shuffle the list with a recorded seed and read the first $n$ in that order, one at a time. Do not swap, drop or add slides.};
\node[dec, below=of B3, text width=0.44\textwidth] (Bd) {\textbf{B4.} After each label: $x$ wrong so far, $u$ planned slides still unread};
\node[out={red!15}, below=3mm of Bd.south west, anchor=north west, text width=0.13\textwidth] (Bf) {FAIL\\[-1pt]{\normalfont if $x\ge r$}};
\node[out={green!15}, below=3mm of Bd.south, anchor=north, text width=0.13\textwidth] (Bp) {PASS\\[-1pt]{\normalfont if $x+u\le a$}};
\node[out={yellow!25}, below=3mm of Bd.south east, anchor=north east, text width=0.13\textwidth] (Bi) {INCONCLUSIVE\\[-1pt]{\normalfont if $x>a$, $x+u<r$}};
\node[st, anchor=north, yshift=-2.5mm] (B5) at (B1.south |- Bi.south) {\textbf{B5.} Report the model version, $N$, the limit, the margin, the seed, $n$, slides read, $x$, unreadable slides, the cutoffs and the decision. For an error rate with an interval, read all $n$. Fail: do not use the model as is. Inconclusive: keep it, read more under a new plan, or read the whole archive.};
\node[st={red!5}, below=of B5] (Bw) {\textbf{Watch for.} The 80\% chance holds only when the true error is at least the margin from the limit. Sixty slides can show a gross failure but rarely that a low limit is met. Hand-picked sets, or equal numbers per diagnosis, judged by their raw share wrong can give the wrong decision. Plan subgroups (pen marks, a scanner, rare diagnoses) separately. A pass concerns these slides and these reference labels, not future cases.}; %
\draw[ar] (B1) -- (B2); \draw[ar] (B2) -- (B3); \draw[ar] (B3) -- (Bd);
\draw[ar] (Bd.south -| Bf.north) -- (Bf.north);
\draw[ar] (Bd.south) -- (Bp.north);
\draw[ar] (Bd.south -| Bi.north) -- (Bi.north);
\draw[ar] (Bd.east) -- ++(1.3mm,0) |- node[pos=0.25, right, font=\tiny, align=left]{none:\\next\\slide} (B3.east);
\draw[ar] (Bf.south) -- (Bf.south |- B5.north);
\draw[ar] (Bp.south) -- (B5.north);
\draw[ar] (Bi.south) -- (Bi.south |- B5.north);
\end{scope}
\end{tikzpicture}
\caption{What to do: a two-part checklist. A: choosing training slides (\cref{sec:part1}). B: checking a locked model with the exact random-sample audit and early stopping (\cref{sec:part2}); every stop gives the decision that labelling all $n$ slides would give. The settings (2.5\% chance of a false pass and of a false fail, 80\% chance of the right decision at the margin) are our choices, not clinical standards.} %
\label{fig:checklist}
\end{figure*}

A laboratory needs labelled slides for two tasks: training or adapting an AI model, and checking the locked model on its own archive before use.
For both, someone decides which slides a pathologist labels.
The 60-case recommendation of the College of American Pathologists addresses validation of the whole slide imaging system for diagnosis~\cite{pantanowitz2013cap,evans2022cap}; it does not say how to sample slides to check an AI model. %
Guidance for AI devices asks for test data that represent the intended use population~\cite{fda2021gmlp,imdrf2025gmlp,fda2025aidraft}, and recommendations for pathology test sets favour random sampling from the target population~\cite{homeyer2022testsets,kleppe2021designing}.
Pathology foundation models (FMs)~\cite{chen2024uni,zimmermann2024virchow2} turn each slide into numerical image features without needing any label, so a natural idea is to let these features choose slides that cover the archive, for training and for checking alike.

\paragraph{One archive, two claims.}
Training labels and validation labels support different claims.
Training slides can be chosen deliberately, because the resulting model is judged afterwards on separate test slides.
An archive audit asks whether the locked model meets an agreed error limit across all eligible slides, including those left unread; our PANDA audit, for example, concerns a fixed archive of 2{,}221 slides. %
A recorded random sample supports a conclusion about that archive without assuming that the slides read represent the unread ones.
A hand-picked set generally cannot, unless the model would still meet the limit with every unread slide counted as wrong.
We study the two tasks side by side but separately (Part I, \cref{sec:part1}; Part II, \cref{sec:part2}); we did not evaluate a combined workflow or how to divide one labelling budget between them.

\paragraph{What a laboratory should do.}
\Cref{fig:checklist} gives our recommendations as a checklist.
For training, start with random slides: choosing slides by FM features gave modest average gains, and labelling more slides helped more (\cref{fig:train}).
For checking a locked model, read a planned random sample in a recorded order and compare the number of wrong slides with precomputed cutoffs (\cref{tab:plan}); stop once the remaining slides cannot change the decision.
A sampling rule guided by the model's confidence, which needs a different statistical test, needed more slides (random sampling with that test needed even more), and selected sets judged by their raw share of wrong slides sometimes gave the wrong decision.

\paragraph{Contributions.}
\begin{enumerate}[leftmargin=*,itemsep=1pt,topsep=2pt] %
  \item A comparison of ten label-free ways of choosing training slides, plus a label-based reference, on three public archives (13 FMs on PANDA), with the methods evaluated differing across archives; PANDA and NSCLC use one fixed classifier, and CAMELYON16 an exploratory attention-based model. %
  \item A practical audit for a locked model assembled from established acceptance sampling: planned random sample, pass, fail and inconclusive cutoffs, early stopping, a reporting rule and a lookup table. In 51 retrospective settings we compared it with a confidence-guided sampling rule and with two selected sets (an FM covering set and equal numbers per diagnosis and source) judged by their raw error rate; stratified sampling was compared for the precision of the error estimate only. %
  \item A two-part checklist for laboratories (\cref{fig:checklist}).
\end{enumerate}
The mathematics, proofs and statistical details are in the supplement.
\emph{Scope.} All experiments are retrospective and use the public labels; the unit is the slide; the endpoints are test AUROC (training) and the locked model's disagreement with the reference labels on the archive (validation), not patient outcomes.

\section{Related Work}
\label{sec:related}

\paragraph{Choosing training data.}
Several methods choose a labelling set whose image features represent the pool: core sets and farthest-point covering~\cite{sener2018coreset,gonzalez1985clustering}, greedy coverage objectives such as facility location~\cite{nemhauser1978analysis,wei2015submodularity}, kernel herding, which reduces the maximum mean discrepancy (MMD) between set and pool~\cite{gretton2012kernel,chen2010herding,bach2012herding}, and TypiClust and ProbCover for small budgets~\cite{hacohen2022typiclust,yehuda2022probcover}.
Which strategy works best changes with the budget~\cite{sorscher2022beyond,hacohen2023selectal}, and pathology FM features also encode the acquisition site~\cite{dejong2025unrobust,komen2024batch,howard2021site}.

\paragraph{Checking a model on a finite archive.}
Deciding from a sample whether a finite lot meets a limit is acceptance sampling~\cite{dodge1959sampling,iso2859part1,ansiz14}.
The number of defects in a simple random sample (SRS) follows the hypergeometric distribution, which gives exact cutoffs~\cite{wright1991exact,karlin1956theory}, and inspection can stop once the decision is fixed (curtailed inspection)~\cite{dodge1959sampling}.
Stratified and model-assisted designs make error estimates more precise~\cite{neyman1934representative,cochran1977sampling,sarndal1992model,breidt2017model} and have been used to evaluate models~\cite{fogliato2024framework,angelopoulos2023ppi,angelopoulos2023ppipp,fisch2024stratppi}, as have model-guided sampling (active testing)~\cite{sawade2010active,kossen2021active,kossen2022ase,zrnic2024active} and betting-based confidence bounds~\cite{waudbysmith2024betting,waudbysmith2020cswor,shekhar2023risk}; their analysis must account for how slides were chosen.
Approximate intervals can be unreliable at small error rates~\cite{brown2001interval,clopper1934use,korn1998confidence}, and sample sizes for external validation are usually set by precision~\cite{riley2024samplesize}; we size an audit by the decision it must support.

\section{Study Design}
\label{sec:setup}
\paragraph{Terms.}
An \emph{embedding} is the numerical image features an FM computes for a slide (here the mean over its tiles).
\emph{AUROC} measures how well model scores separate positive from negative slides (100 is perfect, 50 is chance). %
A \emph{source} is the recorded provider, hospital or site of a slide.
A \emph{locked model} has its model, image processing and decision threshold fixed before the audit.
The \emph{error limit} is the largest share of wrong slides a laboratory accepts, and the \emph{margin} is how far the true error must be from that limit for the planned audit to give the right decision with a chance of at least 80\%. %

\begin{table}[t]
\centering
\scriptsize
\setlength{\tabcolsep}{2.0pt} %
\caption{Archives. Training: pool (slides per replicate) and test slides. Validation: archive size $N$ and wrong slides $K$ of the audited models (PANDA: Virchow2 classifier / UNI2-h attention model; TCGA: CONCH classifier; CAMELYON16: six attention models; shift: Virchow2 classifiers). A wrong slide is a model call that differs from the reference label for the task named.} %
\label{tab:archives}
\begin{tabular}{@{}>{\raggedright}p{2.55cm}>{\raggedright}p{2.0cm}>{\raggedright\arraybackslash}p{3.3cm}@{}}
\toprule
Archive (task) & Training: pool; test & Validation \\ %
\midrule
PANDA prostate biopsies (cancer present or absent) & 2{,}000 (1{,}600); 874 & $N=2{,}221$, $K=174$ / 111 \\ %
TCGA non-small cell lung cancer (squamous or adeno) & 507 (406); 545 & $N=545$, $K=75$ \\ %
CAMELYON16 lymph nodes (metastasis or not) & 270 (216); 129 & $N=129$, $K=2$ to 3 \\ %
PANDA provider shift & -- & $N=729$ to 2{,}221; $K=81$ to 547 \\ %
\bottomrule
\end{tabular}
\end{table}

\begin{table}[t]
\centering
\scriptsize
\setlength{\tabcolsep}{1.8pt} %
\caption{Every way of choosing slides that we compared, what it needs for choosing, and where it was run (P: PANDA, N: NSCLC, C: CAMELYON16, S: provider shift). Embedding: FM image features; source: recorded provider or site; $m$: a model of each slide's chance of being wrong, fitted on development predictions. $^\dagger$Added after the training benchmark. Details: \cref{sec:s_methods}.} %
\label{tab:ways}
\begin{tabular}{@{}>{\raggedright}p{2.4cm}>{\raggedright}p{3.45cm}>{\raggedright}p{1.45cm}l@{}}
\toprule
Way & How it picks slides & Needs & Run \\ %
\midrule
\multicolumn{4}{@{}l}{\emph{Part I: training slides}} \\ %
Random & uniform, without replacement & nothing & PNC \\ %
Source-stratified random & random within each source, in proportion to its size & source & PN \\ %
$k$-means-stratified random & random within groups of similar embeddings & embedding & PC \\ %
$k$-center~\cite{gonzalez1985clustering,sener2018coreset} & repeatedly adds the slide least like those chosen & embedding & PC \\ %
Coverage (FL)~\cite{nemhauser1978analysis} & greedy facility location: every pool slide close to a chosen one & embedding & PNC \\ %
Coverage within sources$^\dagger$ & the same, inside each source's share & embedding, source & PN \\ %
MMD-greedy$^\dagger$~\cite{chen2010herding} & greedy closest match of the pool's feature mix & embedding & PN \\ %
Tile-set coverage & facility location over tiles; adds the slide whose tiles add the most & tile embeddings & PC \\ %
TypiClust~\cite{hacohen2022typiclust} & the most typical slide of each embedding cluster & embedding & PC \\ %
ProbCover~\cite{yehuda2022probcover} & greedy coverage of embedding neighbourhoods & embedding & P \\ %
Label-stratified random & random within classes (reference only) & labels & NC \\ %
\midrule
\multicolumn{4}{@{}l}{\emph{Part II: validation slides}} \\ %
Exact random-sample audit & seeded shuffle, read the first $n$; exact cutoffs & $N$, limit, margin & NCS \\ %
\quad with early stopping & same order; stop once the rest cannot change the decision & same & NCS \\ %
Random + estimate & the same sample, with a model-assisted error estimate & $m$ & PNCS \\ %
Stratified random & random within source, confidence or FM groups & $m$, source, embedding & PNCS \\ %
Confidence-guided & draws favour slides where the model is unsure & $m$ & NCS \\ %
Random + betting test & uniform draws, the same test (ablation) & nothing & NCS \\ %
Covering set & facility location on slide embeddings & embedding & NCS \\ %
Diagnosis-by-source quotas & equal numbers per diagnosis and source, random within & reference diagnoses & NCS \\ %
Census & every slide & nothing & C \\ %
\bottomrule
\end{tabular}
\end{table}

\paragraph{Training experiments.}
PANDA~\cite{bulten2022panda} is used here as a binary task (cancer present or absent, ISUP grade above 0) on our own splits of the public development data, not the challenge's grading endpoint or test cohort; the training pool is 2{,}000 development slides drawn in proportion to grade and provider (Radboud, Karolinska), each replicate uses a random 80\% of it, and models are judged by AUROC on 874 separate test slides. %
In TCGA lung cancer each tissue source site holds one class only, so site quotas also fix the class counts. %
Embeddings come from 13 FMs on PANDA~\cite{chen2024uni,mahmoodlab2025uni2,lu2024conch,zimmermann2024virchow2,xu2024gigapath,filiot2023phikon,filiot2024phikonv2,saillard2024hoptimus0,bioptimus2025hoptimus1,nechaev2024hibou,karasikov2025midnight,zhou2024keep,kang2023benchmarking} and from CONCH v1.5 on NSCLC. %
On PANDA and NSCLC the classifier is the same simple model at every budget, logistic regression on the slide embeddings, with no tuning. %
We ran a benchmark at 25, 50, 100 and 200 slides (10 replicates) and then repeated the main comparisons on 40 new random subsets of the same pools and test slides. %
A separate exploratory CAMELYON16~\cite{ehteshami2017camelyon16} experiment used an attention-based model that combines tile features (gated ABMIL~\cite{ilse2018attention}) at 20 to 135 slides; our copy holds 129 of the 130 official test slides. %

\paragraph{Validation experiments.}
Each audited model was trained on separate development slides; the PANDA archive of 2{,}221 slides shares no slide with the training pool (data splits in \cref{sec:s_history}). %
Provider-shift archives mix the slides of the provider a classifier was trained on with 10, 20 or 30\% of slides from the other provider, or use the other provider alone. %
A setting is an archive with an error limit of 5, 10 or 15\%; apart from the six PANDA settings on which the confidence-guided rule was developed, there are 51 settings (3 TCGA, 18 CAMELYON16 and 30 provider-shift settings built from PANDA slides), each simulated 10{,}000 times per way. %
For each way we recorded how often it gave the correct, the wrong and an inconclusive decision, and how many slides it needed for an 80\% chance of the correct decision (definitions in \cref{sec:s_frozen}). %
The settings share archives and slides, so they are not 51 independent deployments. %

\paragraph{Analysis history.}
All results are exploratory, because these public archives had already informed method development. The repeat training analysis was planned before its new subsets were drawn, but after the benchmark results had been seen, and it reused the benchmark's pools and test slides (dated record in \cref{sec:s_history}).

\section{Part I: Which Slides to Train On}
\label{sec:part1}\label{sec:method}
This part asks whether choosing training slides by their FM image features gives a better model than choosing them at random.

\subsection{Coverage, and a check against random}
\label{sec:m_train}
Coverage selection chooses slides whose image features represent the whole pool.
Before any slide is labelled, one can check how closely a chosen set matches the pool's mix of features, using the maximum mean discrepancy (MMD)~\cite{gretton2012kernel}, and compare it with what a random set would give: for random sets, and for random sets drawn within sources, the expected match can be calculated exactly from the image features alone (\cref{sec:s_proofs}).
Our tested rule (the \emph{gate}) uses coverage within sources only when its feature match is at least 20\% better than that of the average random set within sources, and otherwise draws a random set within sources (\cref{sec:s_proofs}). %
This checks how well the image features are covered, not diagnostic performance; whether better coverage gives a better model was tested on separate test slides.

\subsection{Results}
\label{sec:res_train}

\begin{figure}[t]
  \centering
  \includegraphics[width=\linewidth]{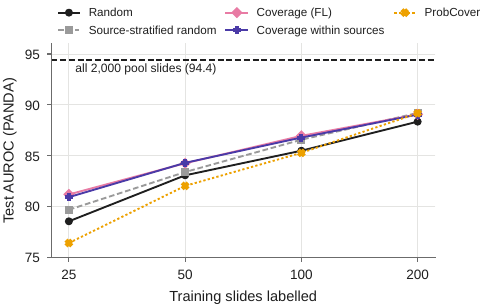}
  \caption{Labelling more slides mattered more than choosing them. PANDA test AUROC against the number of training slides, averaged over 13 FMs and 10 replicates, one simple classifier; the dashed line is the same classifier trained on all 2{,}000 pool slides. Gaps to random for every way: \cref{tab:train}.} %
  \label{fig:train}
\end{figure}

\begin{table}[t]
\centering
\scriptsize
\setlength{\tabcolsep}{2.6pt} %
\caption{Training benchmark: test AUROC gap to random selection in points (positive: better than random), one simple classifier. PANDA: mean over 13 FMs and 10 replicates at 25 to 200 slides; the FMs embed the same slides, so the 13 values are not independent replications. NSCLC: one FM, 25 slides. $^\dagger$Added after the benchmark results were seen. For no single FM did a gain at 25 or 50 slides hold up once the many comparisons were allowed for.} %
\label{tab:train}
\begin{tabular}{@{}l rrrr r@{}}
\toprule
 & \multicolumn{4}{c}{PANDA, training slides} & NSCLC \\ %
\cmidrule(lr){2-5}\cmidrule(l){6-6} %
Way of choosing & 25 & 50 & 100 & 200 & 25 \\ %
\midrule
Random (AUROC) & 78.6 & 83.1 & 85.5 & 88.4 & 92.5 \\ %
\midrule
Source-stratified random & +1.1 & +0.3 & +1.1 & +0.9 & $-$0.6 \\ %
$k$-means-stratified random & +0.2 & $-$0.3 & +0.6 & +0.6 & -- \\ %
$k$-center & +1.3 & +0.9 & +1.4 & +0.6 & -- \\ %
Coverage (FL) & +2.6 & +1.2 & +1.5 & +0.7 & $-$0.8 \\ %
Coverage within sources$^\dagger$ & +2.4 & +1.2 & +1.3 & +0.7 & +0.7 \\ %
MMD-greedy$^\dagger$ & +1.7 & +0.5 & +0.9 & +0.4 & $-$0.2 \\ %
Tile-set coverage & +0.6 & +0.1 & +0.9 & +0.2 & -- \\ %
TypiClust & +1.6 & +0.4 & +0.9 & +0.4 & -- \\ %
ProbCover & $-$2.1 & $-$1.0 & $-$0.2 & +0.8 & -- \\ %
Label-stratified random (needs labels) & -- & -- & -- & -- & +0.05 \\ %
\midrule
All 2{,}000 pool slides (AUROC) & \multicolumn{4}{c}{94.4} & -- \\ %
\bottomrule
\end{tabular}
\end{table}

\paragraph{Labelling more slides mattered more than choosing them.}
On PANDA, going from 25 to 50 random slides added 4.5 AUROC points, more than the best way of choosing 25 slides added (2.6); the same held at every doubling up to 200 slides, and no budget came within 1 point of training on all 2{,}000 pool slides (\cref{fig:train}). %

\paragraph{Coverage beat random slides on PANDA, modestly.}
Averaged over 13 FMs, coverage gained 2.6 AUROC points over random at 25 slides and less at larger budgets (0.7 at 200; \cref{tab:train}). %
In the repeat on 40 new random subsets, the gate beat random slides by about 2 points averaged over 25 and 50 slides, a difference unlikely to be chance even after correcting for the several comparisons made (\cref{tab:tests}). %
These are averages; individual FMs, budgets and archives showed larger gains and losses (\cref{sec:s_train}).

\paragraph{A gain of more than half a point over random slides drawn within sources was not established.}
Against random slides drawn within each source, the gate's average gain was about 1 point, and a gain larger than the 0.5-point margin, set before the repeat but after the benchmark, could not be established. %
Drawing within sources was itself not shown to improve on plain random slides. %

\paragraph{No gain was established on NSCLC or CAMELYON16.}
On NSCLC, where 25 random slides already reach 92.5 AUROC, no way of choosing was shown to gain more than the 0.5-point margin, and average gaps stayed below 1 point (\cref{tab:train}). %
There, our rounding of source shares gave too many slides to the largest sites (63\% of a 25-slide set from five sites holding 32\% of the pool); with a corrected rounding the conclusion did not change (\cref{sec:s_fresh}), and with many small sources a small budget cannot represent every source. %
On CAMELYON16, with the attention-based model and only 10 replicates, the experiment was too small for any gain to survive correction for its 48 comparisons; one way gained 7.4 points in one setting and TypiClust lost 38.5 in another (\cref{sec:s_train}); in 29\% of tumour slides, none of the tiles sampled to compute the slide features held more than 5\% tumour area, so a tile sample can miss small metastases. %

\paragraph{The coverage check did not tell when coverage helps.}
At 25 and 50 slides the gate chose coverage in 98.6\% of PANDA runs, so it almost always used coverage within sources, and a better feature match was not shown to predict a larger gain (\cref{sec:s_fresh}). %
The set that matched the pool best (MMD-greedy) did not gain most, and ProbCover, whose sets held too few Radboud and cancer slides, did worst. %

\paragraph{Take-away for training.}
Start with random slides. If keeping the recorded source mix matters, draw randomly within sources and check the rounded shares; this was not shown to improve accuracy over plain random selection. Coverage selection is an option to evaluate locally, but its average gains were modest and setting-dependent, and on PANDA labelling more random slides helped more. Judge every choice on separate test slides.
A good training selection is not a valid sample for an archive audit, which is the subject of Part II.

\section{Part II: Which Slides to Validate On}
\label{sec:part2}\label{sec:res_val}
This part asks how a laboratory should choose and read slides to decide whether a locked model meets an error limit on its archive.

\subsection{The exact random-sample audit}
\label{sec:m_val}
\paragraph{Before reading any slide.}
Fix the model with its image processing and threshold, the $N$ eligible slides of the archive, the reference procedure and the error limit.
The error limit and the margin below are clinical choices for the laboratory, not outputs of the method.
A slide is \emph{wrong} when the model's call differs from the reference label; make each reference diagnosis without seeing the model's call.
Decide now how an unreadable slide or an indeterminate diagnosis is counted: counting it as wrong keeps the pass guarantee.
We audit slides; if the clinical decision is made per case, define the unit as the case and sample cases.
The audit asks whether the share of wrong slides in the whole archive is at most the limit; it concerns agreement with this reference on these slides, not diagnostic truth or future cases.

\paragraph{Reading and deciding.}
Shuffle the list of eligible slides with a recorded random seed and read the first $n$ in that order.
With $x$ wrong slides among them, the audit \emph{passes} if $x\le a$, \emph{fails} if $x\ge r$, and is otherwise \emph{inconclusive}; \cref{tab:plan} gives $n$, $a$ and $r$ for common cases, and our planner for any other.
The cutoffs come from the hypergeometric distribution~\cite{wright1991exact}, the exact distribution of the number of wrong slides in a random sample drawn without replacement (\cref{sec:s_proofs}).
They guarantee that if the model truly misses the limit, at most 2.5\% of random samples would pass it, and if it truly meets the limit, at most 2.5\% would fail it~\cite{dodge1959sampling}. %
This is a property of the procedure over repeated random samples from this archive, not the chance that a model that passed is acceptable; an inconclusive result means the sample could not decide either way.

\paragraph{Planning the number of slides.}
The laboratory also chooses a margin: the planned $n$ gives at least an 80\% chance of the right decision whenever the true error is at least that far from the limit. %
For example, an archive of 2{,}221 slides with a 5\% limit and a 3-point margin needs 408 slides: pass if at most 12 are wrong, fail if at least 29 are (\cref{tab:plan}); a model with a true error of 2\% or less then passes, and one with 8\% or more fails, each with a chance of at least 80\%. %
A larger sample can need different cutoffs, so the cutoffs must be computed for the exact $n$ that will be read; if $n$ is close to $N$, reading every slide is simpler.

\begin{table}[t]
\centering
\scriptsize
\setlength{\tabcolsep}{2.3pt} %
\caption{How many random slides to read, and the cutoffs. For an archive of $N$ slides and an error limit, read $n$ slides in random order; pass if at most $a$ are wrong, fail if at least $r$ are, otherwise the result is inconclusive. The chance of a false pass and of a false fail is at most 2.5\% each, and the chance of the right decision is at least 80\% when the true error is at least the margin away from the limit: with a 5\% limit and a 3-point margin, a model with a true error of 2\% or less passes, and one with 8\% or more fails. $^{*}$At a 5\% limit a 5-point margin would be planned against an error-free model, so a good model with a few errors would often end inconclusive. Right: what 60 random slides can decide (none: a pass is impossible); 60 slides carry no 80\% guarantee. Other sizes and margins: our planner and \cref{tab:s_plan}.} %
\label{tab:plan}
\begin{tabular}{@{}rr ccc ccc cc@{}}
\toprule
 & & \multicolumn{3}{c}{3-point margin} & \multicolumn{3}{c}{5-point margin} & \multicolumn{2}{c}{60 slides} \\ %
\cmidrule(lr){3-5}\cmidrule(lr){6-8}\cmidrule(l){9-10} %
$N$ & Limit & $n$ & $a$ & $r$ & $n$ & $a$ & $r$ & $a$ & $r$ \\ %
\midrule
129 & 5\% & 91 & $\le2$ & $\ge7$ & \multicolumn{3}{c}{use 3-point$^{*}$} & $\le0$ & $\ge6$ \\ %
129 & 10\% & 117 & $\le9$ & $\ge13$ & 87 & $\le5$ & $\ge12$ & $\le2$ & $\ge10$ \\ %
545 & 5\% & 250 & $\le7$ & $\ge18$ & \multicolumn{3}{c}{use 3-point$^{*}$} & none & $\ge7$ \\ %
545 & 10\% & 321 & $\le25$ & $\ge39$ & 199 & $\le13$ & $\ge27$ & $\le1$ & $\ge11$ \\ %
2{,}221 & 5\% & 408 & $\le12$ & $\ge29$ & \multicolumn{3}{c}{use 3-point$^{*}$} & none & $\ge8$ \\ %
2{,}221 & 10\% & 619 & $\le49$ & $\ge75$ & 288 & $\le19$ & $\ge39$ & $\le1$ & $\ge12$ \\ %
5{,}000 & 5\% & 466 & $\le14$ & $\ge33$ & \multicolumn{3}{c}{use 3-point$^{*}$} & none & $\ge8$ \\ %
5{,}000 & 10\% & 744 & $\le59$ & $\ge90$ & 319 & $\le21$ & $\ge43$ & $\le1$ & $\ge12$ \\ %
\bottomrule
\end{tabular}
\end{table}

\paragraph{Stopping early.}
Stop as soon as every possible final count leads to the same decision: fail once $x\ge r$; pass once $x+u\le a$, where $u$ is the number of planned slides still unread; and stop as inconclusive once $x>a$ and $x+u<r$.
The decision is then always the one the full sample would have given, so the guarantee is unchanged (\cref{sec:s_proofs}).
Stopping once the decision is fixed is classical curtailed inspection~\cite{dodge1959sampling}; we implement the three outcomes, calculate the expected number of slides read and specify what to report.

\paragraph{Reporting.}
Report the model version, $N$, the error limit, the margin, the random seed, the planned $n$, the slides read, the number wrong, unreadable slides and how they were counted, the cutoffs and the decision.
If an error rate with an interval is also wanted, decide this before starting and read all $n$ planned slides, even after an early stop.
After a fail, do not use the model on this archive without changes; after an inconclusive result, keep it as inconclusive, or read more slides under a new plan with its own cutoffs, or read the whole archive.
Do not re-test with the same cutoffs as slides are added.
A set that is not a simple random sample of the whole archive, such as a hand-picked set or a set with equal numbers per diagnosis, cannot be judged by its raw share of wrong slides; without an analysis designed for how it was chosen, it can support a pass only if the model would still meet the limit with every unread slide counted as wrong, which in practice means reading almost the whole archive.

\paragraph{Alternatives compared.}
We also tested sampling guided by the model's predicted chance of error (the confidence-guided rule, developed on PANDA and fixed before it was run on the 51 settings), random sampling within source, confidence or FM groups, and selected sets (a coverage set and equal numbers per diagnosis and source) judged by their unadjusted error rate $x/n$, that is, without accounting for how the slides were chosen (\cref{tab:ways}; specifications in \cref{sec:s_methods}). %

\subsection{Results}

\begin{table}[t]
\centering
\scriptsize
\setlength{\tabcolsep}{2.2pt} %
\caption{Ways of checking a locked model, over 51 retrospective settings. Slides: slides needed for an 80\% chance of the correct decision, relative to the exact random-sample audit read to its full planned size (1 = the same; 1.27 = 27\% more); for early stopping, the slides actually read. Wrong: largest observed chance of a wrong decision (allowed 0.025), or, for selected sets judged by their unadjusted error rate $x/n$, how often the decision was wrong in the 30 provider-shift settings at 60 slides.} %
\label{tab:val}
\begin{tabular}{@{}>{\raggedright}p{2.9cm} c >{\raggedright\arraybackslash}p{3.1cm}@{}}
\toprule
Design and reading & Slides & Wrong decisions \\ %
\midrule
Exact random-sample audit & 1 & at most 0.025 \\ %
\quad with early stopping & 0.90 & same decisions \\ %
Confidence-guided sampling & 1.27 & at most 0.003 \\ %
Random sampling, betting test & 1.32 & at most 0.004 \\ %
Covering set, unadjusted & -- & wrong in 5 of 30 settings \\ %
Diagnosis-by-source quotas, unadjusted & -- & wrong with mean chance 0.23; mostly wrong in 6 of 30 \\ %
\bottomrule
\end{tabular}
\end{table}

\paragraph{Sixty random slides can expose a gross failure but rarely show that a low limit is met.}
With zero wrong slides in 60, a pass against a 5\% limit is impossible for any archive of 283 slides or more, and for the 2{,}221-slide archive the 60-slide audit stays inconclusive three times in four even when the true error is twice the limit. %
A clearly failing model, with an error three times the limit, is detected with an 80\% chance from 40 to 67 slides (\cref{tab:s_plan}). %

\paragraph{Early stopping kept every decision and read fewer slides, mostly when the model failed.}
Across the 51 settings, early stopping read about 10\% fewer slides than the full audit, with identical decisions: about 2\% fewer when the model met its limit and about 19\% fewer when it did not (\cref{tab:val}). %

\paragraph{The confidence-guided rule needed more slides.}
It needed about 27\% more slides than the exact audit for the same 80\% chance of the right decision, and fewer in only 4 of 51 settings, so it did not meet the success criterion fixed before its evaluation (\cref{sec:s_frozen}). %
Random sampling with the same betting test needed about 32\% more (\cref{tab:val}), so the extra slides come mainly from that test, which was conservative (its wrong-decision rates stayed far below the allowed 2.5\%), rather than from favouring uncertain slides. %
This does not show that every sampling rule guided by the model is inefficient.

\paragraph{Selected sets judged by their own error rate gave wrong decisions under provider shift.}
The coverage set gave the wrong decision in 5 of 30 provider-shift settings, and diagnosis-by-source quotas were wrong with a mean chance of 0.23 (\cref{tab:val}). %
These results concern the choice of slides and the unadjusted reading together; the effect of the choice alone was not isolated.
On CAMELYON16, at 60 slides and at the planned sizes, the unadjusted error rate met every tested limit and the true error did too, so those settings could not reveal a false pass. %

\paragraph{A more precise error estimate does not by itself give a reliable decision.}
Using the model's confidence made the error estimate more precise (60 slides worked like 67 to 76 plain random slides), and groups built from FM features were equivalent to groups built from confidence and source (\cref{sec:s_earlier}). %
But the common approximate confidence intervals we tested were too optimistic when errors were rare, while the exact audit was not. %
An overall audit can also miss a subgroup: pen-marked slides had a far higher false-positive rate than clean slides from the same provider (39\% against 11\%) even though adding them lowered the overall error. %

\paragraph{Take-away for validation.}
Before reading, fix the model, the eligible archive, the reference procedure and the error limit. Use \cref{tab:plan} or the planner to choose the number of slides and the cutoffs, record a random order and read the slides in that order. Stop only when the remaining planned slides cannot change the decision. Keep an inconclusive result as inconclusive; do not turn it into a pass by adding slides and re-testing. A pass concerns agreement with the chosen reference labels on this archive; subgroups and future cases need separate assessment.

\section{Discussion and Limitations}
\label{sec:compare}\label{sec:limitations}

\paragraph{The image features have two different roles.}
For training, slides may be chosen deliberately, because the model is judged afterwards on separate test slides; in our archives, choosing by FM features gave modest average gains that were not shown to exceed random slides drawn within sources by more than half a point.
For validation, a conclusion about the whole archive from a partial sample needs a recorded random sample and an analysis that fits how it was drawn; FM features may still define groups for sampling or improve an estimate, but a different sampling design needs a decision rule that accounts for that design.
Whether such a rule could reach a reliable decision with fewer slides than the exact audit remains open: we evaluated none for grouped samples or diagnosis quotas.

\paragraph{Limitations.}
\emph{One classifier.} The PANDA and NSCLC training results use one simple classifier at 25 to 200 slides; they do not show how selection behaves with other training recipes, attention-based models or fine-tuning, and the exploratory CAMELYON16 experiment does not resolve this. %
\emph{Reference labels.} The audit controls the chance of a wrong decision about disagreement with fixed reference labels; it does not account for errors in those labels, so a pass does not establish diagnostic correctness against an independent truth.
We used the public labels after our exclusions and did no new pathologist review; a mask-based check changed the labels of 9 PANDA slides (2 in the 2{,}221-slide archive), and such a disagreement does not show which diagnosis is correct. %
A slide-level error count also treats clinically unequal errors alike.
\emph{Reused data.} The archives are public and had already informed method development; the provider-shift archives re-mix PANDA slides, the repeat training analysis reused the benchmark's pools and test slides, and one dataset carries the training gain, so all tests are exploratory.
CAMELYON16 has few errors (2 or 3 per model), so its many settings add little independent evidence. %
Patient linkage was not available in the files used, so patient-level separation of training and test slides could not be verified, and we did not assess whether the FMs saw these public datasets during pretraining.
\emph{Scope.} The 2.5\% levels, the margins and the 80\% target are our choices, not clinical standards; we counted slides, not reader time or cost, and ran no laboratory workflow. %
An archive pass does not by itself establish performance in subgroups (pen marks, a scanner, rare diagnoses), at other sites or on future cases.

\paragraph{Reproducibility.}
Tables and figures are generated by scripts from result files, and the numbers in the source files point to the results or definitions they come from.
The audit planner (standard-library Python), the result tables and the generating scripts are available at \url{https://github.com/TurocratesAI/which-slides}.

\section{Conclusion}
\label{sec:conclusion}
The purpose of the labels decides how slides should be chosen.
\emph{To train a model}, random slides are a reasonable start; drawing them within recorded sources keeps the source mix, and coverage selection is an option to evaluate locally. Under the simple classifier studied here, average gains from choosing slides were modest, and on PANDA labelling more slides helped more.
\emph{To check a locked model}, define what counts as an error, fix the error limit and the reference procedure, and look up the number of slides and the pass and fail cutoffs (\cref{tab:plan}). Read a recorded random sample in order, stop when the remaining slides cannot change the result, and report an inconclusive result as inconclusive. Sixty slides can expose a gross failure but usually cannot show that a 5\% limit is met. %
Plan clinically important subgroups separately. These recommendations concern a fixed archive and its reference labels; they do not establish performance for future patients. \Cref{fig:checklist} gives both parts as a checklist.

{
    \small
    \bibliographystyle{ieeenat_fullname}
    \bibliography{main}

\begin{thebibliography}{61}
\providecommand{\natexlab}[1]{#1}
\providecommand{\url}[1]{\texttt{#1}}
\expandafter\ifx\csname urlstyle\endcsname\relax
  \providecommand{\doi}[1]{doi: #1}\else
  \providecommand{\doi}{doi: \begingroup \urlstyle{rm}\Url}\fi

\bibitem[{American Society for Quality}(2018)]{ansiz14}
{American Society for Quality}.
\newblock {ANSI/ASQ} {Z1.4-2003} ({R2018}): Sampling procedures and tables for
  inspection by attributes.
\newblock Milwaukee: ASQ Quality Press, 2018.

\bibitem[Angelopoulos et~al.(2023)Angelopoulos, Bates, Fannjiang, Jordan, and
  Zrnic]{angelopoulos2023ppi}
Anastasios~N. Angelopoulos, Stephen Bates, Clara Fannjiang, Michael~I. Jordan,
  and Tijana Zrnic.
\newblock Prediction-powered inference.
\newblock \emph{Science}, 382\penalty0 (6671):\penalty0 669--674, 2023.

\bibitem[Angelopoulos et~al.(2026)Angelopoulos, Duchi, and
  Zrnic]{angelopoulos2023ppipp}
Anastasios~N. Angelopoulos, John~C. Duchi, and Tijana Zrnic.
\newblock {PPI++}: Efficient prediction-powered inference.
\newblock \emph{The Annals of Applied Statistics}, 20\penalty0 (3):\penalty0
  2235--2252, 2026.

\bibitem[Bach et~al.(2012)Bach, Lacoste-Julien, and Obozinski]{bach2012herding}
Francis Bach, Simon Lacoste-Julien, and Guillaume Obozinski.
\newblock On the equivalence between herding and conditional gradient
  algorithms.
\newblock In \emph{Proceedings of the International Conference on Machine
  Learning (ICML)}, 2012.

\bibitem[Breidt and Opsomer(2017)]{breidt2017model}
F.~Jay Breidt and Jean~D. Opsomer.
\newblock Model-assisted survey estimation with modern prediction techniques.
\newblock \emph{Statistical Science}, 32\penalty0 (2):\penalty0 190--205, 2017.

\bibitem[Brown et~al.(2001)Brown, Cai, and DasGupta]{brown2001interval}
Lawrence~D. Brown, T.~Tony Cai, and Anirban DasGupta.
\newblock Interval estimation for a binomial proportion.
\newblock \emph{Statistical Science}, 16\penalty0 (2):\penalty0 101--133, 2001.

\bibitem[Bulten et~al.(2022)Bulten, Kartasalo, Chen, Str{\"o}m, Pinckaers,
  Nagpal, Cai, Steiner, {van Boven}, Vink, et~al.]{bulten2022panda}
Wouter Bulten, Kimmo Kartasalo, Po-Hsuan~Cameron Chen, Peter Str{\"o}m, Hans
  Pinckaers, Kunal Nagpal, Yuannan Cai, David~F. Steiner, Hester {van Boven},
  Robert Vink, et~al.
\newblock Artificial intelligence for diagnosis and {Gleason} grading of
  prostate cancer: The {PANDA} challenge.
\newblock \emph{Nature Medicine}, 28\penalty0 (1):\penalty0 154--163, 2022.

\bibitem[Chen et~al.(2024)Chen, Ding, Lu, Williamson, Jaume, Song, Chen, Zhang,
  Shao, Shaban, et~al.]{chen2024uni}
Richard~J. Chen, Tong Ding, Ming~Y. Lu, Drew F.~K. Williamson, Guillaume Jaume,
  Andrew~H. Song, Bowen Chen, Andrew Zhang, Daniel Shao, Muhammad Shaban,
  et~al.
\newblock Towards a general-purpose foundation model for computational
  pathology.
\newblock \emph{Nature Medicine}, 30\penalty0 (3):\penalty0 850--862, 2024.

\bibitem[Chen et~al.(2010)Chen, Welling, and Smola]{chen2010herding}
Yutian Chen, Max Welling, and Alex Smola.
\newblock Super-samples from kernel herding.
\newblock In \emph{Proceedings of the Conference on Uncertainty in Artificial
  Intelligence (UAI)}, 2010.

\bibitem[Clopper and Pearson(1934)]{clopper1934use}
C.~J. Clopper and E.~S. Pearson.
\newblock The use of confidence or fiducial limits illustrated in the case of
  the binomial.
\newblock \emph{Biometrika}, 26\penalty0 (4):\penalty0 404--413, 1934.

\bibitem[Cochran(1977)]{cochran1977sampling}
William~G. Cochran.
\newblock \emph{Sampling Techniques}.
\newblock John Wiley \& Sons, New York, 3rd edition, 1977.

\bibitem[de~Jong et~al.(2025)de~Jong, Marcus, and Teuwen]{dejong2025unrobust}
Edwin~D. de Jong, Eric Marcus, and Jonas Teuwen.
\newblock Current pathology foundation models are unrobust to medical center
  differences.
\newblock \emph{arXiv preprint arXiv:2501.18055}, 2025.

\bibitem[Dodge and Romig(1959)]{dodge1959sampling}
Harold~F. Dodge and Harry~G. Romig.
\newblock \emph{Sampling Inspection Tables: Single and Double Sampling}.
\newblock John Wiley \& Sons, New York, 2nd edition, 1959.

\bibitem[{Ehteshami Bejnordi} et~al.(2017){Ehteshami Bejnordi}, Veta, {van
  Diest}, {van Ginneken}, Karssemeijer, Litjens, {van der Laak}, and {the
  CAMELYON16 Consortium}]{ehteshami2017camelyon16}
Babak {Ehteshami Bejnordi}, Mitko Veta, Paul~Johannes {van Diest}, Bram {van
  Ginneken}, Nico Karssemeijer, Geert Litjens, Jeroen A. W.~M. {van der Laak},
  and {the CAMELYON16 Consortium}.
\newblock Diagnostic assessment of deep learning algorithms for detection of
  lymph node metastases in women with breast cancer.
\newblock \emph{JAMA}, 318\penalty0 (22):\penalty0 2199--2210, 2017.

\bibitem[Evans et~al.(2022)Evans, Brown, Bui, Chlipala, Lacchetti, Milner,
  Pantanowitz, Parwani, Reid, Riben, Reuter, Stephens, Stewart, and
  Thomas]{evans2022cap}
Andrew~J. Evans, Richard~W. Brown, Marilyn~M. Bui, Elizabeth~A. Chlipala,
  Christina Lacchetti, Danny~A. Milner, Liron Pantanowitz, Anil~V. Parwani,
  Kearin Reid, Michael~W. Riben, Victor~E. Reuter, Lisa Stephens, Rachel~L.
  Stewart, and Nicole~E. Thomas.
\newblock Validating whole slide imaging systems for diagnostic purposes in
  pathology: Guideline update from the {College of American Pathologists} in
  collaboration with the {American Society for Clinical Pathology} and the
  {Association for Pathology Informatics}.
\newblock \emph{Archives of Pathology \& Laboratory Medicine}, 146\penalty0
  (4):\penalty0 440--450, 2022.
\newblock Published online 2021.

\bibitem[Filiot et~al.(2023)Filiot, Ghermi, Olivier, Jacob, Fidon, Camara, {Mac
  Kain}, Saillard, and Schiratti]{filiot2023phikon}
Alexandre Filiot, Ridouane Ghermi, Antoine Olivier, Paul Jacob, Lucas Fidon,
  Axel Camara, Alice {Mac Kain}, Charlie Saillard, and Jean-Baptiste Schiratti.
\newblock Scaling self-supervised learning for histopathology with masked image
  modeling.
\newblock \emph{medRxiv preprint 2023.07.21.23292757}, 2023.

\bibitem[Filiot et~al.(2024)Filiot, Jacob, {Mac Kain}, and
  Saillard]{filiot2024phikonv2}
Alexandre Filiot, Paul Jacob, Alice {Mac Kain}, and Charlie Saillard.
\newblock {Phikon-v2}, a large and public feature extractor for biomarker
  prediction.
\newblock \emph{arXiv preprint arXiv:2409.09173}, 2024.

\bibitem[Fisch et~al.(2024)Fisch, Maynez, Hofer, Dhingra, Globerson, and
  Cohen]{fisch2024stratppi}
Adam Fisch, Joshua Maynez, R.~Alex Hofer, Bhuwan Dhingra, Amir Globerson, and
  William~W. Cohen.
\newblock Stratified prediction-powered inference for effective hybrid
  evaluation of language models.
\newblock In \emph{Advances in Neural Information Processing Systems
  (NeurIPS)}, 2024.

\bibitem[Fogliato et~al.(2024)Fogliato, Patil, Monfort, and
  Perona]{fogliato2024framework}
Riccardo Fogliato, Pratik Patil, Mathew Monfort, and Pietro Perona.
\newblock A framework for efficient model evaluation through stratification,
  sampling, and estimation.
\newblock In \emph{European Conference on Computer Vision (ECCV)}, 2024.

\bibitem[Gonzalez(1985)]{gonzalez1985clustering}
Teofilo~F. Gonzalez.
\newblock Clustering to minimize the maximum intercluster distance.
\newblock \emph{Theoretical Computer Science}, 38:\penalty0 293--306, 1985.

\bibitem[Gretton et~al.(2012)Gretton, Borgwardt, Rasch, Sch{\"o}lkopf, and
  Smola]{gretton2012kernel}
Arthur Gretton, Karsten~M. Borgwardt, Malte~J. Rasch, Bernhard Sch{\"o}lkopf,
  and Alexander Smola.
\newblock A kernel two-sample test.
\newblock \emph{Journal of Machine Learning Research}, 13\penalty0
  (25):\penalty0 723--773, 2012.

\bibitem[Hacohen and Weinshall(2023)]{hacohen2023selectal}
Guy Hacohen and Daphna Weinshall.
\newblock How to select which active learning strategy is best suited for your
  specific problem and budget.
\newblock In \emph{Advances in Neural Information Processing Systems
  (NeurIPS)}, 2023.

\bibitem[Hacohen et~al.(2022)Hacohen, Dekel, and
  Weinshall]{hacohen2022typiclust}
Guy Hacohen, Avihu Dekel, and Daphna Weinshall.
\newblock Active learning on a budget: Opposite strategies suit high and low
  budgets.
\newblock In \emph{International Conference on Machine Learning (ICML)}, pages
  8175--8195, 2022.

\bibitem[Homeyer et~al.(2022)Homeyer, Gei{\ss}ler, Schwen, Zakrzewski, Evans,
  Strohmenger, Westphal, B{\"u}low, Kargl, Karjauv,
  et~al.]{homeyer2022testsets}
Andr{\'e} Homeyer, Christian Gei{\ss}ler, Lars~Ole Schwen, Falk Zakrzewski,
  Theodore Evans, Klaus Strohmenger, Max Westphal, Roman~David B{\"u}low,
  Michaela Kargl, Aray Karjauv, et~al.
\newblock Recommendations on compiling test datasets for evaluating artificial
  intelligence solutions in pathology.
\newblock \emph{Modern Pathology}, 35\penalty0 (12):\penalty0 1759--1769, 2022.

\bibitem[Howard et~al.(2021)Howard, Dolezal, Kochanny, Schulte, Chen, Heij,
  Huo, Nanda, Olopade, Kather, Cipriani, Grossman, and Pearson]{howard2021site}
Frederick~M. Howard, James Dolezal, Sara Kochanny, Jefree Schulte, Heather
  Chen, Lara Heij, Dezheng Huo, Rita Nanda, Olufunmilayo~I. Olopade, Jakob~N.
  Kather, Nicole Cipriani, Robert~L. Grossman, and Alexander~T. Pearson.
\newblock The impact of site-specific digital histology signatures on deep
  learning model accuracy and bias.
\newblock \emph{Nature Communications}, 12\penalty0 (1):\penalty0 4423, 2021.

\bibitem[Ilse et~al.(2018)Ilse, Tomczak, and Welling]{ilse2018attention}
Maximilian Ilse, Jakub~M. Tomczak, and Max Welling.
\newblock Attention-based deep multiple instance learning.
\newblock In \emph{International Conference on Machine Learning (ICML)}, pages
  2127--2136, 2018.

\bibitem[{International Medical Device Regulators Forum}(2025)]{imdrf2025gmlp}
{International Medical Device Regulators Forum}.
\newblock Good machine learning practice for medical device development:
  Guiding principles ({IMDRF/AIML WG/N88 FINAL:2025}).
\newblock
  \url{https://www.imdrf.org/documents/good-machine-learning-practice-medical-device-development-guiding-principles},
  2025.

\bibitem[{International Organization for Standardization}(2026)]{iso2859part1}
{International Organization for Standardization}.
\newblock {ISO} 2859-1:2026, sampling procedures for inspection by attributes,
  part 1: Sampling schemes indexed by acceptance quality limit ({AQL}) for
  lot-by-lot inspection.
\newblock Geneva: ISO, 2026.

\bibitem[Kang et~al.(2023)Kang, Song, Park, Yoo, and
  Pereira]{kang2023benchmarking}
Mingu Kang, Heon Song, Seonwook Park, Donggeun Yoo, and S{\'e}rgio Pereira.
\newblock Benchmarking self-supervised learning on diverse pathology datasets.
\newblock In \emph{IEEE/CVF Conference on Computer Vision and Pattern
  Recognition (CVPR)}, pages 3344--3354, 2023.

\bibitem[Karasikov et~al.(2025)Karasikov, {van Doorn}, K{\"a}nzig, {Erdal
  Cesur}, Horlings, Berke, Tang, and Ot{\'a}lora]{karasikov2025midnight}
Mikhail Karasikov, Joost {van Doorn}, Nicolas K{\"a}nzig, Melis {Erdal Cesur},
  Hugo~Mark Horlings, Robert Berke, Fei Tang, and Sebastian Ot{\'a}lora.
\newblock Training state-of-the-art pathology foundation models with orders of
  magnitude less data.
\newblock In \emph{Medical Image Computing and Computer Assisted Intervention
  (MICCAI)}, pages 573--583, 2025.

\bibitem[Karlin and Rubin(1956)]{karlin1956theory}
Samuel Karlin and Herman Rubin.
\newblock The theory of decision procedures for distributions with monotone
  likelihood ratio.
\newblock \emph{The Annals of Mathematical Statistics}, 27\penalty0
  (2):\penalty0 272--299, 1956.

\bibitem[Kleppe et~al.(2021)Kleppe, Skrede, Raedt, Liest{\o}l, Kerr, and
  Danielsen]{kleppe2021designing}
Andreas Kleppe, Ole-Johan Skrede, Sepp~De Raedt, Knut Liest{\o}l, David~J.
  Kerr, and H{\aa}vard~E. Danielsen.
\newblock Designing deep learning studies in cancer diagnostics.
\newblock \emph{Nature Reviews Cancer}, 21\penalty0 (3):\penalty0 199--211,
  2021.

\bibitem[K{\"o}men et~al.(2024)K{\"o}men, Marienwald, Dippel, and
  Hense]{komen2024batch}
Jonah K{\"o}men, Hannah Marienwald, Jonas Dippel, and Julius Hense.
\newblock Do histopathological foundation models eliminate batch effects? {A}
  comparative study.
\newblock In \emph{NeurIPS 2024 Workshop on Advancements in Medical Foundation
  Models (AIM-FM)}, 2024.

\bibitem[Korn and Graubard(1998)]{korn1998confidence}
Edward~L. Korn and Barry~I. Graubard.
\newblock Confidence intervals for proportions with small expected number of
  positive counts estimated from survey data.
\newblock \emph{Survey Methodology}, 24\penalty0 (2):\penalty0 193--201, 1998.

\bibitem[Kossen et~al.(2021)Kossen, Farquhar, Gal, and
  Rainforth]{kossen2021active}
Jannik Kossen, Sebastian Farquhar, Yarin Gal, and Tom Rainforth.
\newblock Active testing: Sample-efficient model evaluation.
\newblock In \emph{International Conference on Machine Learning (ICML)}, pages
  5753--5763, 2021.

\bibitem[Kossen et~al.(2022)Kossen, Farquhar, Gal, and
  Rainforth]{kossen2022ase}
Jannik Kossen, Sebastian Farquhar, Yarin Gal, and Tom Rainforth.
\newblock Active surrogate estimators: An active learning approach to
  label-efficient model evaluation.
\newblock In \emph{Advances in Neural Information Processing Systems
  (NeurIPS)}, 2022.

\bibitem[Lu et~al.(2024)Lu, Chen, Williamson, Chen, Liang, Ding, Jaume,
  Odintsov, Le, Gerber, Parwani, Zhang, and Mahmood]{lu2024conch}
Ming~Y. Lu, Bowen Chen, Drew F.~K. Williamson, Richard~J. Chen, Ivy Liang, Tong
  Ding, Guillaume Jaume, Igor Odintsov, Long~Phi Le, Georg Gerber, Anil~V.
  Parwani, Andrew Zhang, and Faisal Mahmood.
\newblock A visual-language foundation model for computational pathology.
\newblock \emph{Nature Medicine}, 30\penalty0 (3):\penalty0 863--874, 2024.

\bibitem[{Mahmood Lab}(2025)]{mahmoodlab2025uni2}
{Mahmood Lab}.
\newblock {UNI2-h}: Model card.
\newblock \url{https://huggingface.co/MahmoodLab/UNI2-h}, 2025.
\newblock Hugging Face model card.

\bibitem[Nechaev et~al.(2024)Nechaev, Pchelnikov, and
  Ivanova]{nechaev2024hibou}
Dmitry Nechaev, Alexey Pchelnikov, and Ekaterina Ivanova.
\newblock Hibou: A family of foundational vision transformers for pathology.
\newblock \emph{arXiv preprint arXiv:2406.05074}, 2024.

\bibitem[Nemhauser et~al.(1978)Nemhauser, Wolsey, and
  Fisher]{nemhauser1978analysis}
George~L. Nemhauser, Laurence~A. Wolsey, and Marshall~L. Fisher.
\newblock An analysis of approximations for maximizing submodular set functions
  {I}.
\newblock \emph{Mathematical Programming}, 14\penalty0 (1):\penalty0 265--294,
  1978.

\bibitem[Neyman(1934)]{neyman1934representative}
Jerzy Neyman.
\newblock On the two different aspects of the representative method: The method
  of stratified sampling and the method of purposive selection.
\newblock \emph{Journal of the Royal Statistical Society}, 97\penalty0
  (4):\penalty0 558--625, 1934.

\bibitem[Pantanowitz et~al.(2013)Pantanowitz, Sinard, Henricks, Fatheree,
  Carter, Contis, Beckwith, Evans, Lal, and Parwani]{pantanowitz2013cap}
Liron Pantanowitz, John~H. Sinard, Walter~H. Henricks, Lisa~A. Fatheree,
  Alexis~B. Carter, Lydia Contis, Bruce~A. Beckwith, Andrew~J. Evans, Avtar
  Lal, and Anil~V. Parwani.
\newblock Validating whole slide imaging for diagnostic purposes in pathology:
  Guideline from the {College of American Pathologists} pathology and
  laboratory quality center.
\newblock \emph{Archives of Pathology \& Laboratory Medicine}, 137\penalty0
  (12):\penalty0 1710--1722, 2013.

\bibitem[Riley et~al.(2024)Riley, Snell, Archer, Ensor, Debray, Van~Calster,
  Van~Smeden, and Collins]{riley2024samplesize}
Richard~D. Riley, Kym I.~E. Snell, Lucinda Archer, Joie Ensor, Thomas P.~A.
  Debray, Ben Van~Calster, Maarten Van~Smeden, and Gary~S. Collins.
\newblock Evaluation of clinical prediction models (part 3): Calculating the
  sample size required for an external validation study.
\newblock \emph{BMJ}, 384:\penalty0 e074821, 2024.

\bibitem[Saillard et~al.(2024)Saillard, Jenatton, Llinares-L{\'o}pez, Mariet,
  Cahan{\'e}, Durand, and Vert]{saillard2024hoptimus0}
Charlie Saillard, Rodolphe Jenatton, Felipe Llinares-L{\'o}pez, Zelda Mariet,
  David Cahan{\'e}, Eric Durand, and Jean-Philippe Vert.
\newblock {H-optimus-0}.
\newblock
  \url{https://github.com/bioptimus/releases/tree/main/models/h-optimus/v0},
  2024.

\bibitem[S{\"a}rndal et~al.(1992)S{\"a}rndal, Swensson, and
  Wretman]{sarndal1992model}
Carl-Erik S{\"a}rndal, Bengt Swensson, and Jan Wretman.
\newblock \emph{Model Assisted Survey Sampling}.
\newblock Springer, New York, 1992.

\bibitem[Sawade et~al.(2010)Sawade, Landwehr, Bickel, and
  Scheffer]{sawade2010active}
Christoph Sawade, Niels Landwehr, Steffen Bickel, and Tobias Scheffer.
\newblock Active risk estimation.
\newblock In \emph{International Conference on Machine Learning (ICML)}, pages
  951--958, 2010.

\bibitem[Scalbert et~al.(2026)Scalbert, Saillard, Peeters, Gonzalez, Valter,
  Llinares-L{\'o}pez, Mariet, and Jenatton]{bioptimus2025hoptimus1}
Marin Scalbert, Charlie Saillard, Thomas Peeters, Liam Gonzalez, Dasha Valter,
  Felipe Llinares-L{\'o}pez, Zelda~E. Mariet, and Rodolphe Jenatton.
\newblock {H-optimus-1}: A foundation model for computational histopathology.
\newblock \emph{Cancer Research}, 86\penalty0 (8\_Supplement):\penalty0 LB174,
  2026.
\newblock AACR Annual Meeting 2026, Abstract LB174. Model:
  \url{https://huggingface.co/bioptimus/H-optimus-1}.

\bibitem[Sener and Savarese(2018)]{sener2018coreset}
Ozan Sener and Silvio Savarese.
\newblock Active learning for convolutional neural networks: A core-set
  approach.
\newblock In \emph{International Conference on Learning Representations
  (ICLR)}, 2018.

\bibitem[Shekhar et~al.(2023)Shekhar, Xu, Lipton, Liang, and
  Ramdas]{shekhar2023risk}
Shubhanshu Shekhar, Ziyu Xu, Zachary Lipton, Pierre Liang, and Aaditya Ramdas.
\newblock Risk-limiting financial audits via weighted sampling without
  replacement.
\newblock In \emph{Proceedings of the Thirty-Ninth Conference on Uncertainty in
  Artificial Intelligence (UAI)}, pages 1932--1941, 2023.

\bibitem[Sorscher et~al.(2022)Sorscher, Geirhos, Shekhar, Ganguli, and
  Morcos]{sorscher2022beyond}
Ben Sorscher, Robert Geirhos, Shashank Shekhar, Surya Ganguli, and Ari~S.
  Morcos.
\newblock Beyond neural scaling laws: Beating power law scaling via data
  pruning.
\newblock In \emph{Advances in Neural Information Processing Systems
  (NeurIPS)}, 2022.

\bibitem[{U.S. Food and Drug Administration}(2025)]{fda2025aidraft}
{U.S. Food and Drug Administration}.
\newblock Artificial intelligence-enabled device software functions: Lifecycle
  management and marketing submission recommendations. {Draft} guidance for
  industry and {FDA} staff.
\newblock \url{https://www.fda.gov/media/184856/download}, 2025.
\newblock Docket FDA-2024-D-4488, January 2025. Draft, nonbinding.

\bibitem[{U.S. Food and Drug Administration} et~al.(2021){U.S. Food and Drug
  Administration}, {Health Canada}, and {Medicines and Healthcare products
  Regulatory Agency}]{fda2021gmlp}
{U.S. Food and Drug Administration}, {Health Canada}, and {Medicines and
  Healthcare products Regulatory Agency}.
\newblock Good machine learning practice for medical device development:
  Guiding principles.
\newblock \url{https://www.fda.gov/media/153486/download}, 2021.

\bibitem[Waudby-Smith and Ramdas(2020)]{waudbysmith2020cswor}
Ian Waudby-Smith and Aaditya Ramdas.
\newblock Confidence sequences for sampling without replacement.
\newblock In \emph{Advances in Neural Information Processing Systems
  (NeurIPS)}, 2020.

\bibitem[Waudby-Smith and Ramdas(2024)]{waudbysmith2024betting}
Ian Waudby-Smith and Aaditya Ramdas.
\newblock Estimating means of bounded random variables by betting.
\newblock \emph{Journal of the Royal Statistical Society Series B: Statistical
  Methodology}, 86\penalty0 (1):\penalty0 1--27, 2024.

\bibitem[Wei et~al.(2015)Wei, Iyer, and Bilmes]{wei2015submodularity}
Kai Wei, Rishabh Iyer, and Jeff Bilmes.
\newblock Submodularity in data subset selection and active learning.
\newblock In \emph{International Conference on Machine Learning (ICML)}, pages
  1954--1963, 2015.

\bibitem[Wright(1991)]{wright1991exact}
Tommy Wright.
\newblock \emph{Exact Confidence Bounds when Sampling from Small Finite
  Universes: An Easy Reference Based on the Hypergeometric Distribution}.
\newblock Springer, New York, 1991.

\bibitem[Xu et~al.(2024)Xu, Usuyama, Bagga, Zhang, Rao, Naumann, Wong, Gero,
  Gonz{\'a}lez, Gu, et~al.]{xu2024gigapath}
Hanwen Xu, Naoto Usuyama, Jaspreet Bagga, Sheng Zhang, Rajesh Rao, Tristan
  Naumann, Cliff Wong, Zelalem Gero, Javier Gonz{\'a}lez, Yu Gu, et~al.
\newblock A whole-slide foundation model for digital pathology from real-world
  data.
\newblock \emph{Nature}, 630\penalty0 (8015):\penalty0 181--188, 2024.

\bibitem[Yehuda et~al.(2022)Yehuda, Dekel, Hacohen, and
  Weinshall]{yehuda2022probcover}
Ofer Yehuda, Avihu Dekel, Guy Hacohen, and Daphna Weinshall.
\newblock Active learning through a covering lens.
\newblock In \emph{Advances in Neural Information Processing Systems
  (NeurIPS)}, 2022.

\bibitem[Zhou et~al.(2026)Zhou, Sun, He, Guan, Wang, Wang, Wang, Yuan, Sun,
  Zhang, Sun, Wang, and Xie]{zhou2024keep}
Xiao Zhou, Luoyi Sun, Dexuan He, Wenbin Guan, Ge Wang, Ruifen Wang, Lifeng
  Wang, Xiaojun Yuan, Xin Sun, Ya Zhang, Kun Sun, Yanfeng Wang, and Weidi Xie.
\newblock Knowledge-enhanced pretraining for vision-language pathology
  foundation model on cancer diagnosis.
\newblock \emph{Cancer Cell}, 44\penalty0 (4):\penalty0 777--791.e7, 2026.

\bibitem[Zimmermann et~al.(2024)Zimmermann, Vorontsov, Viret, Casson,
  Zelechowski, Shaikovski, Tenenholtz, Hall, Klimstra, Yousfi, Fuchs, Fusi,
  Liu, and Severson]{zimmermann2024virchow2}
Eric Zimmermann, Eugene Vorontsov, Julian Viret, Adam Casson, Michal
  Zelechowski, George Shaikovski, Neil Tenenholtz, James Hall, David Klimstra,
  Razik Yousfi, Thomas Fuchs, Nicolo Fusi, Siqi Liu, and Kristen Severson.
\newblock {Virchow2}: Scaling self-supervised mixed magnification models in
  pathology.
\newblock \emph{arXiv preprint arXiv:2408.00738}, 2024.

\bibitem[Zrnic and Cand{\`e}s(2024)]{zrnic2024active}
Tijana Zrnic and Emmanuel~J. Cand{\`e}s.
\newblock Active statistical inference.
\newblock In \emph{International Conference on Machine Learning (ICML)}, pages
  62993--63010, 2024.

\end{thebibliography}
}

\clearpage
\maketitlesupplementary
\setcounter{section}{0}\setcounter{table}{0}\setcounter{figure}{0}\setcounter{equation}{0}
\renewcommand{\thesection}{S\arabic{section}}
\renewcommand{\thetable}{S\arabic{table}}
\renewcommand{\thefigure}{S\arabic{figure}}
\renewcommand{\theequation}{S\arabic{equation}}
\renewcommand{\theHsection}{S\arabic{section}}
\renewcommand{\theHtable}{S\arabic{table}}
\renewcommand{\theHfigure}{S\arabic{figure}}
\renewcommand{\theHequation}{S\arabic{equation}}

\noindent Section, table and figure numbers without an S, and all citation numbers, refer to the main paper and its reference list.

\section{Propositions and proofs}
\label{sec:s_proofs}
\Cref{tab:s_notation} lists every symbol of the paper and this supplement. Two kinds of average appear and must not be confused: $E_{\mathcal P}g=\frac1N\sum_{i\in\mathcal P}g(z_i)$ and $E_Sg=\frac1k\sum_{j\in S}g(z_j)$ are plain averages of a function $g$ over the pool and over one chosen set (nothing is random), while $\mathbb E[\cdot]$ averages over the random draw of slides. %

\begin{table}[t]
\centering
\scriptsize
\setlength{\tabcolsep}{2.0pt} %
\caption{Notation.} %
\label{tab:s_notation}
\begin{tabular}{@{}>{\raggedright}p{1.9cm}>{\raggedright\arraybackslash}p{5.95cm}@{}}
\toprule
Symbol & Meaning \\ %
\midrule
\multicolumn{2}{@{}l}{\emph{Part I: training slides}} \\ %
$\mathcal P$, $N$ & pool of slides and its size \\ %
$z_i$ & FM embedding of slide $i$ used for selection (mean of tile features, 64-dimensional PCA, unit length) \\ %
$S$, $k$ & chosen set and its size \\ %
$s$; $N_s$, $k_s$, $a_s$ & source (provider or site); its size, its quota, $a_s=k_s/k$ \\ %
$\kappa$, $\phi$, $\mathcal H$ & kernel (Gaussian, median pairwise distance as bandwidth); its feature map, $\kappa(z,z')=\langle\phi(z),\phi(z')\rangle_{\mathcal H}$; its reproducing kernel Hilbert space \\ %
$\mu_{\mathcal P}$, $\mu_S$, $\mu_s$ & mean of $\phi$ over the pool, the chosen set, source $s$ \\ %
$D(S)$ & maximum mean discrepancy $\lVert\mu_{\mathcal P}-\mu_S\rVert_{\mathcal H}$ \\ %
$v$, $v_s$ & spread of the pool, of source $s$, in $\mathcal H$: mean of $\kappa(z,z)$ minus mean of $\kappa$ over all pairs \\ %
$B_{\mathrm{SRS}}(k)$, $B_Q(k)$ & $\mathbb E[D^2(S)]$ for random and for source-stratified random sets (\pref{prop:t3}) \\ %
$q_Q$ & $1-D^2(C)/B_Q(k)$ for a chosen set $C$; $q_{\mathrm{SRS}}$ uses $B_{\mathrm{SRS}}$ \\ %
$c$ & gate constant (0.20) \\ %
$h$, $f_h$ & classifier; its loss on a slide, in $[0,1]$ \\ %
$R_{\mathcal P}(h)$, $R_S(h)$ & $E_{\mathcal P}f_h$ and $E_Sf_h$, mean loss on pool and chosen set \\ %
A1; $B$, $\varepsilon$, $\eta$ & condition of \pref{prop:t1}; its norm bound, approximation error and optimisation slack \\ %
$d$, $L$, $T(S)$, $\delta(S)$ & embedding distance; Lipschitz constant; mean and largest distance to the nearest chosen slide (\pref{prop:t2}) \\ %
\midrule
\multicolumn{2}{@{}l}{\emph{Part II: validation slides}} \\ %
$\ell_i$ & 1 if the model's call on slide $i$ differs from the reference label, else 0 \\ %
$K$, $R$ & wrong slides in the archive, $R=K/N$ \\ %
$R_0$, $K_0$ & error limit; $K_0=\lfloor NR_0\rfloor$, the largest acceptable $K$ \\ %
$n$, $X$, $x$ & sample size; random and observed number of wrong slides, $X\sim\mathrm{HG}(N,K,n)$ under SRS \\ %
$P_K$ & probability when the archive has $K$ wrong slides \\ %
$\alpha_A$, $\alpha_D$ & allowed chances of a false pass and of a false fail (0.025 each) \\ %
$a_n$, $r_n$ & pass and fail cutoffs at sample size $n$ (\cref{eq:cutoffs}) \\ %
$\Delta$ & planning margin: the 80\% power holds at $R_0\pm\Delta$ \\ %
$t$, $x_t$ & labels read so far and wrong slides among them (early stopping) \\ %
$m_i$ & predicted chance that slide $i$ is wrong (isotonic fit of error on confidence, development predictions) \\ %
E1, E2 ($\hat R_2$) & plain (stratum-weighted) error estimate; model-assisted estimate $\frac1N\sum_i m_i+$ weighted mean of $\ell-m$ \\ %
$W_h$, $N_h$, $n_h$ & stratum share $N_h/N$, stratum size, labels in stratum $h$ \\ %
KG; HG-W & Korn-Graubard interval; exact stratified hypergeometric bound with levels $\propto W_h$ (\cref{sec:s_hg}) \\ %
Eq.\ $n$ & SRS sample size with the same mean squared error as a design \\ %
F1 to F5 & injected failures: Karolinska slides; largest FM cluster; random 15\%; confident half; errors drawn $\propto1-$confidence \\ %
$n_{80}$, $G$ & smallest $n$ with at least 80\% chance of the correct decision; \cref{eq:G} \\ %
\bottomrule
\end{tabular}
\end{table}

\setprop{T1}
\begin{prop}[standard~\cite{gretton2012kernel}]\label{prop:t1}
Assume (A1) that for every $h$ in the class there is $g_h\in\mathcal H$ with $\lVert g_h\rVert_{\mathcal H}\le B$ and $\max_i|f_h(z_i)-g_h(z_i)|\le\varepsilon$. Then $|R_{\mathcal P}(h)-R_S(h)|\le B\,D(S)+2\varepsilon$ for every $h$, and a minimiser $h_S$ of $R_S$ within $\eta$ has $R_{\mathcal P}(h_S)-\min_hR_{\mathcal P}(h)\le2B\,D(S)+4\varepsilon+\eta$. %
\end{prop}
\noindent In words: if the loss of every classifier can be approximated by a smooth function of the embedding (A1), a chosen set with small discrepancy has nearly the pool's risk for every classifier, and so does the classifier fitted on it.

\noindent\emph{Proof.} Two facts about $\mathcal H$ are used~\cite{gretton2012kernel}. The \emph{reproducing property}: every $g\in\mathcal H$ satisfies $g(z)=\langle g,\phi(z)\rangle_{\mathcal H}$, so evaluating $g$ at a slide is an inner product with that slide's feature vector; averaging over slides gives $E_{\mathcal P}g=\langle g,\mu_{\mathcal P}\rangle$ and $E_Sg=\langle g,\mu_S\rangle$. The \emph{Cauchy-Schwarz inequality}: $|\langle g,u\rangle|\le\lVert g\rVert\,\lVert u\rVert$ for any two elements of $\mathcal H$. Now write $R_{\mathcal P}(h)-R_S(h)=(E_{\mathcal P}f_h-E_{\mathcal P}g_h)+(E_{\mathcal P}g_h-E_Sg_h)+(E_Sg_h-E_Sf_h)$. The first and third terms are averages of $f_h-g_h$, so each is at most $\varepsilon$ in absolute value by A1. By the reproducing property the middle term is $\langle g_h,\mu_{\mathcal P}-\mu_S\rangle$, and by Cauchy-Schwarz its absolute value is at most $\lVert g_h\rVert\,\lVert\mu_{\mathcal P}-\mu_S\rVert\le B\,D(S)$. For the second claim, with $h^*$ a minimiser of $R_{\mathcal P}$: $R_{\mathcal P}(h_S)\le R_S(h_S)+BD+2\varepsilon\le R_S(h^*)+\eta+BD+2\varepsilon\le R_{\mathcal P}(h^*)+2BD+4\varepsilon+\eta$. $\square$ %
Limits: A1 is not established for the benchmark learner (standardisation fitted on the chosen rows changes the hypothesis with $S$, and no common bounded class is shown); a finite-pool interpolant can make $B$ so large that the bound is void; it bounds pool risk, not test AUROC; and subtracting two upper bounds does not order two actual risks. %

\setprop{T2}
\begin{prop}[transport form, after~\cite{sener2018coreset}]\label{prop:t2}
Assume (A2) that $z\mapsto f_h(z)$ is $L$-Lipschitz in the embedding distance $d$. Let $\pi(i)$ be the chosen slide nearest to pool slide $i$ and $w_j=|\{i:\pi(i)=j\}|/N$. Then $|R_{\mathcal P}(h)-\sum_{j\in S}w_jf_h(z_j)|\le L\,T(S)$ with $T(S)=\frac1N\sum_id(z_i,z_{\pi(i)})$, and $|R_{\mathcal P}(h)-R_S(h)|\le L\,T(S)+\frac12\sum_{j\in S}|w_j-1/k|$. Replacing $T(S)$ by $\delta(S)\ge T(S)$ gives $L\,\delta(S)$ for the Voronoi-weighted risk (the unweighted bound keeps the density term), $\delta(S)=\max_id(z_i,z_{\pi(i)})$, and greedy farthest-point selection is within a factor of two of the smallest $\delta$~\cite{gonzalez1985clustering}. %
\end{prop}
\noindent\emph{Proof.} $|f_h(z_i)-f_h(z_{\pi(i)})|\le L\,d(z_i,z_{\pi(i)})$; average over $i$ and group by $\pi(i)$. For the unweighted risk, $\sum_j(w_j-1/k)f_h(z_j)$ has $\sum_j(w_j-1/k)=0$ and $f_h\in[0,1]$, so its absolute value is at most half of $\sum_j|w_j-1/k|$. $\square$ %
In words: if every pool slide has a chosen slide nearby in feature space, the chosen set weighted by how many pool slides each one stands for mimics the pool; trained without those weights, a covering set can still give the wrong proportions of slide types. The density term explains why a learner trained without weights on a covering set need not behave like one trained on a random sample.

\paragraph{Facility location.} Our facility-location implementation uses $\mathrm{sim}=\max(0,\cos)$ on unit vectors, and $\cos=1-d^2/2$, so the objective is $F(S)/N=1-\frac1N\sum_i\min\{1,d(z_i,S)^2/2\}$: a clipped squared distance, not the mean distance $T$ and not the MMD. $F$ is monotone submodular for nonnegative similarities, so exact greedy reaches at least $(1-1/e)$ of the optimum under $|S|=k$~\cite{nemhauser1978analysis,wei2015submodularity}; the implementation compares floating-point gains with a tolerance. Coverage within sources maximises the sum of within-source objectives, which separates across sources, so it reaches $(1-1/e)$ of the optimum of that sum under the fixed quotas, not of the global objective. The clipped cosine is not in general a positive semidefinite kernel, so no statement in an RKHS uses it. %

\paragraph{Discrepancy.} With the Gaussian kernel $\kappa$ (median pairwise distance as bandwidth), its feature map $\phi$ and the mean feature vectors $\mu_{\mathcal P}$ and $\mu_S$, the discrepancy of a chosen set is the maximum mean discrepancy~\cite{gretton2012kernel} %
\begin{equation}
D(S)=\lVert\mu_{\mathcal P}-\mu_S\rVert_{\mathcal H}, \label{eq:mmd} %
\end{equation}
which is 0 when the chosen slides reproduce the pool's feature distribution as seen through $\kappa$; $D^2(S)$ is a sum of kernel values and needs no labels.

\setprop{T3}
\begin{prop}[exact random reference]\label{prop:t3}
(i) For $k$ slides drawn at random without replacement, $B_{\mathrm{SRS}}(k):=\mathbb E[D^2(S)]=\frac{N-k}{k(N-1)}\,v$. %
(ii) For $k_s$ slides drawn at random within each source ($a_s=k_s/k$),
\begin{align}
B_Q(k):=\mathbb E[D^2(S)]&=\Big\lVert\textstyle\sum_s a_s\mu_s-\mu_{\mathcal P}\Big\rVert^2_{\mathcal H}\nonumber\\ %
&\quad+\textstyle\sum_{s:\,k_s>0,\,N_s>1}a_s^2\,\frac{N_s-k_s}{k_s(N_s-1)}\,v_s . \label{eq:bq} %
\end{align}
\end{prop}
\noindent In words: a random set's expected mismatch is the mismatch caused by quotas that do not follow the pool's source shares, plus the ordinary sampling variation of an average, which shrinks as more slides are drawn. For a chosen set $C$, $q_Q=1-D^2(C)/B_Q(k)$ is positive when $C$ matches the pool better than source-stratified random sets do on average; it is not a probability or a predicted accuracy gain.

\paragraph{Proof of \pref{prop:t3}.} Let $S_s$ be an SRS of $k_s$ of the $N_s$ slides of source $s$, independent across sources, and $\hat\mu_s$ the mean of $\phi$ over $S_s$. Then $\mu_S=\sum_sa_s\hat\mu_s$ with $a_s=k_s/k$, and $E\hat\mu_s=\mu_s$. For SRS without replacement the second-order inclusion probability is $k_s(k_s-1)/\{N_s(N_s-1)\}$, which gives $E\lVert\hat\mu_s-\mu_s\rVert^2=\frac{N_s-k_s}{k_s(N_s-1)}v_s$ with $v_s=\frac1{N_s}\sum_{i\in s}\kappa(z_i,z_i)-\frac1{N_s^2}\sum_{i,j\in s}\kappa(z_i,z_j)$, the finite-population variance of a sample mean~\cite{cochran1977sampling} in $\mathcal H$. By independence, $E\lVert\mu_S-\mu_{\mathcal P}\rVert^2=\lVert\sum_sa_s\mu_s-\mu_{\mathcal P}\rVert^2+\sum_sa_s^2E\lVert\hat\mu_s-\mu_s\rVert^2$. A census source ($k_s=N_s$) and a singleton contribute no variance; a source with $k_s=0$ has $a_s=0$. With one source the bias term is zero and (i) follows. $\square$ %
The unit tests enumerate every subset of small pools with unequal quotas, a zero quota, a singleton and a census source and match \cref{eq:bq} to $10^{-12}$ (23 tests); a second implementation sharing no code computed $B_Q$ from second-order inclusion probabilities and matched the main code on 400 fresh sets to a relative $1.5\times10^{-12}$. %

\setprop{T4}
\begin{prop}[gate with a safeguard]\label{prop:t4}
Let $C$ be the set chosen by facility location inside each source quota (coverage within sources) and fix $0\le c\le1$. Label $C$ if $q_Q\ge c$, otherwise a fresh source-stratified random set with the same quotas. Then $\mathbb E[D^2(S)]\le B_Q(k)$, and $D^2(S)\le(1-c)\,B_Q(k)$ whenever $C$ is used. %
\end{prop}
\noindent In words: the gate never gives a set that matches the pool worse on average, in this kernel, than source-stratified random selection; this is a guarantee about image features, not accuracy. We use $c=0.20$, set after the benchmark. %

\paragraph{Proof of \pref{prop:t4}.} Coverage within sources breaks ties by index and has no random component, so given the pool the gate outcome is fixed. If it passes, $S=C$ and $D^2(C)=(1-q_Q)B_Q\le(1-c)B_Q$. If it fails, $S$ is a fresh source-stratified random set drawn from a stream used by nothing else, and $E[D^2(S)]=B_Q$ by \pref{prop:t3}(ii). In either case $E[D^2(S)]\le B_Q$. If $B_Q=0$ the fallback is used and $q_Q$ is undefined. $\square$ The guarantee is relative to source-stratified random selection, not to SRS: $B_Q$ can exceed $B_{\mathrm{SRS}}$ through the rounding bias, and on PANDA it was on average 0.69 times $B_{\mathrm{SRS}}$ (NSCLC 0.91 to 0.95). %

\paragraph{The exact audit.} Slide $i$ has $\ell_i=1$ if the model's call differs from the reference label, else 0; $K=\sum_i\ell_i$; the model meets the limit if $K\le K_0=\lfloor NR_0\rfloor$. Under SRS of $n<N$ slides the number wrong is $X\sim\mathrm{HG}(N,K,n)$. With $\alpha_A=\alpha_D=0.025$, %
\begin{align}
a_n&=\max\{x:P_{K_0+1}(X\le x)\le\alpha_A\},\nonumber\\ %
r_n&=\min\{x:P_{K_0}(X\ge x)\le\alpha_D\}, \label{eq:cutoffs} %
\end{align}
with $a_n=-1$ or $r_n=n+1$ if no count qualifies; the audit passes if $x\le a_n$, fails if $x\ge r_n$, and is otherwise inconclusive; at census $K$ is compared with $K_0$. For a margin $\Delta$, the planned $n$ is the smallest with power 0.80 at both $K_-=\lfloor N(R_0-\Delta)\rfloor$ and $K_+=\lceil N(R_0+\Delta)\rceil$; the stable $n$ is the smallest from which every larger $n$ also qualifies (power is not monotone in $n$; \cref{tab:s_plan}). %

\setprop{V1}
\begin{prop}[exact rule, standard~\cite{dodge1959sampling,wright1991exact}]\label{prop:v1}
For every archive, $P_K(\text{pass})\le\alpha_A$ if $K>K_0$ and $P_K(\text{fail})\le\alpha_D$ if $K\le K_0$, and the pass and fail sets are disjoint, so the probability of a wrong decision is at most 0.025. %
\end{prop}

\paragraph{Proof of \pref{prop:v1}.} $A_n=\{x\le a_n\}$ is a lower set, and $P_K(X\le a)$ decreases in $K$: in a coupled draw, turning one correct slide into an error raises $X$ by at most one. Hence $\sup_{K>K_0}P_K(X\le a_n)$ is attained at $K_0+1$, where it is at most $\alpha_A$ by \cref{eq:cutoffs}; the fail side is symmetric. If $x\ge r_n$, the coupling gives $P_{K_0+1}(X\le x)\ge1-P_{K_0}(X\ge x)\ge1-\alpha_D$, so $x>a_n$ and the sets are disjoint. A fixed archive admits only one of the two errors, so the wrong-decision probability is at most $\max(\alpha_A,\alpha_D)=0.025$. $\square$ For $N=2{,}221$, $R_0=10\%$ and $n=619$ the largest wrong-decision probability over $K$ is 0.0245. The hypergeometric family has monotone likelihood ratio in $K$, so with boundary randomization the one-sided test on the count is uniformly most powerful among level-$\alpha$ tests based on the count~\cite{karlin1956theory}; the nonrandomized test loses size only through discreteness. Probabilities within $10^{-9}$ of a threshold are re-decided in rational arithmetic. %

\setprop{V2}
\begin{prop}[exact early stopping]\label{prop:v2}
Read the planned $n$ slides in their random order. After $t$ labels with $x_t$ wrong, stop and fail once $x_t\ge r_n$, stop and pass once $x_t+n-t\le a_n$, and stop as inconclusive once $a_n<x_t$ and $x_t+n-t<r_n$. Each stop gives the decision that all $n$ labels would give, so \pref{prop:v1} and the power are unchanged.
\end{prop}

\paragraph{Proof of \pref{prop:v2}.} After $t$ labels with $x_t$ errors the final count satisfies $x_t\le X_n\le x_t+n-t$. If $x_t\ge r_n$ every completion fails; if $x_t+n-t\le a_n$ every completion passes; if $a_n<x_t$ and $x_t+n-t<r_n$, no completion can reach either set. The stopped decision therefore equals the fixed-$n$ decision on every path, and all decision probabilities are those of the fixed plan. $\square$ \emph{Expected labels.} For an archive with $K$ wrong slides, let $\pi_t(x)$ be the probability of having read $t$ slides with $x$ wrong and not yet stopped ($\pi_0(0)=1$). The next slide is wrong with probability $(K-x)/(N-t)$, so $\pi_{t+1}(x+1)$ gains $\pi_t(x)(K-x)/(N-t)$ and $\pi_{t+1}(x)$ gains $\pi_t(x)(N-t-K+x)/(N-t)$, except that mass in a stopping state of \pref{prop:v2} is removed. The expected number of labels is $\sum_{t\ge0}\sum_x\pi_t(x)$ over states not yet stopped, which is $n$ minus the expected number of slides saved. This computes the workload at an assumed $K$ for planning (\cref{tab:plan}); the stopping rule itself needs no knowledge of $K$. Our planner implements this recursion; exact enumeration tests agree, a second implementation sharing no code reproduced 67 planning and worked rows to $3.6\times10^{-8}$ labels, and the planner refuses an interval request on a stopped prefix. Reporting: (mode 1) planned $n$, labels used, errors, original cutoffs and decision; (mode 2) complete all $n$ labels for the fixed-sample estimate and interval. Never compute an ordinary interval, a prefix estimate or new cutoffs at the stopping time. %

\section{Specifications of the compared ways}
\label{sec:s_methods}
\paragraph{Training selectors.} All selectors see no labels except the label-stratified reference, work on the selection embeddings $z_i$ of the replicate pool (64-dimensional PCA of the slide means fitted on the 2{,}000 development slides, unit length) and return whole slides; ties go to the lower index. %
\emph{Random}: uniform without replacement, one seeded draw per replicate and budget.
\emph{Source-stratified random}: quotas $\lfloor kN_s/N\rfloor$ per source, leftover slides re-split in proportion to source size (so they go to the largest sources; \cref{sec:s_fresh} gives a largest-remainder sensitivity analysis), random within each source.
\emph{$k$-means-stratified random}: $k$-means into $\min(k,50)$ groups, proportional quotas, random within groups.
\emph{$k$-center}: start from a random slide and repeatedly add the slide farthest from the chosen ones~\cite{gonzalez1985clustering,sener2018coreset}.
\emph{Coverage (FL)}: lazy greedy maximisation of $F(S)=\sum_i\max_{j\in S}\max\{0,\cos(z_i,z_j)\}$ over the dense similarity matrix (see \cref{sec:s_proofs} for its guarantee).
\emph{Coverage within sources}: the same, run inside each source with the source quotas.
\emph{MMD-greedy}: add, one distinct slide at a time, the slide that most reduces $D^2(S)$ under the Gaussian kernel of \cref{sec:m_train}; the size-$k$ set is the first $k$ slides of this order.
\emph{Tile-set coverage}: facility location over the pooled tiles (at most 64 per slide, 64-dimensional PCA of the tiles, clipped cosine), adding at each step the slide whose tiles together give the largest gain.
\emph{TypiClust}~\cite{hacohen2022typiclust}: $k$-means into $\min(k,500)$ clusters; repeatedly take the cluster with the fewest chosen slides (ties to the larger cluster; clusters under 5 slides only once the others are exhausted) and add its most typical slide. Typicality is the inverse of the mean squared distance to the slide's nearest neighbours in its cluster ($\min(20,\lfloor m/2\rfloor)$ of them for a cluster of $m$ slides, plus $10^{-5}$).
\emph{ProbCover}~\cite{yehuda2022probcover}: radius $\delta$ = the largest radius at which at least 95\% of $\delta$-balls are pure with respect to $k$-means pseudo-labels ($\max\{2,\min(k,N/2)\}$ clusters; the original uses the number of classes, which would use labels); then repeatedly add the slide whose ball covers the most uncovered slides; if every slide is covered early, the rest are drawn at random.
\emph{Label-stratified random} (reference; uses labels): proportional quotas per class with at least one slide per class. %

\paragraph{Validation designs.} The exact random-sample audit and early stopping are specified in \cref{sec:m_val}. The model-assisted estimate and the stratified designs are specified in \cref{sec:s_strata,sec:s_kg}. Every challenger below uses the same archives, limits, integer hypotheses ($K_0=\lfloor NR_0\rfloor$; pass means evidence for $K\le K_0$), budgets and levels as the exact audit.

\paragraph{The confidence-guided rule (fixed before its evaluation).} In plain words, it spends more labels on slides where the model is unsure, corrects for that with inverse-probability weights, and decides when the accumulated evidence, a running product of bets, exceeds $40=1/0.025$. %
\emph{Sampling.} At step $t$ the $M_t=N-t+1$ unread slides form $U_t$, and slide $i$ is drawn with probability $q_t(i)=\max\{\rho/M_t,\,c_t\sqrt{m_i(1-m_i)}\}$, where $c_t$ makes the probabilities sum to 1 and $\rho=0.5$ (0.75 in a sensitivity analysis); the draw is uniform if every $m_i(1-m_i)=0$. The probabilities never depend on labels. %
\emph{Observation.} With $S_{t-1}$ the wrong slides among the first $t-1$ and $A_t=S_{t-1}+\sum_{i\in U_t}m_i$, the drawn slide $I$ gives $X_t=\{A_t+(\ell_I-m_I)/q_t(I)\}/N$, whose conditional mean is $R$ for every fixed archive, with bounds $a_t\le X_t\le b_t$ known before the draw: $a_t=\{A_t-\max_{i\in U_t}m_i/q_t(i)\}/N$ and $b_t=\{A_t+\max_{i\in U_t}(1-m_i)/q_t(i)\}/N$. %
\emph{Bets.} With $r_A=(K_0+1)/N$, $r_D=K_0/N$, a running mean $\hat\mu_s=\mathrm{clip}_{[0,1]}\{(R_0+\sum_{j\le s}X_j)/(s+1)\}$, a running spread $\hat v_{t-1}=\{v_0+\sum_{s<t}(X_s-\hat\mu_{s-1})^2\}/t$ with $v_0=\max\{R_0(1-R_0),10^{-6}\}$, and $g_t=\sqrt{2\log40/(H\hat v_{t-1})}$ for the planned budget $H$: $\lambda^A_t=\min\{g_t,0.5/(b_t-r_A)\}$ if $b_t>r_A$ (else $g_t$), $\lambda^D_t=\min\{g_t,0.5/(r_D-a_t)\}$ if $r_D>a_t$ (else $g_t$), and the evidence is $E^A_t=\prod_{s\le t}\{1+\lambda^A_s(r_A-X_s)\}$ for a pass and $E^D_t=\prod_{s\le t}\{1+\lambda^D_s(X_s-r_D)\}$ for a fail~\cite{waudbysmith2024betting}. %
\emph{Decision at the planned budget $H$}, in this order: a census decides exactly; the deterministic range passes if $S_H+N-H\le K_0$ and fails if $S_H>K_0$; then pass if $E^A_H\ge40$ and $E^D_H<40$, fail if $E^D_H\ge40$ and $E^A_H<40$; otherwise inconclusive. %
\emph{Guarantee.} Each factor is nonnegative and has conditional mean at most 1 under its null, so by Markov's inequality $P(\text{pass}\mid K>K_0)\le0.025$ and $P(\text{fail}\mid K\le K_0)\le0.025$ for every archive, every $m$ and every $H$; it is not an unequal-probability version of the hypergeometric test. A sequential version checks after every 5 labels and at $H$, with the same bounds by Ville's inequality. %
\emph{Ablations.} Random draws with betting ($q_t$ uniform, $m=0$), uniform draws with betting on $\ell-m$ ($q_t$ uniform), and $\rho=0.75$. %
\emph{Development.} $\rho$ and the rule were developed on the PANDA archives (\cref{tab:frozen}); an earlier version with approximate Kelly bets was replaced before the evaluation (\cref{sec:s_history}). %

\paragraph{Sets read at face value.} \emph{Covering set}: facility location (dense clipped cosine) on slide embeddings: CONCH v1.5 slide means with a PCA fitted on the 507 development slides (TCGA), the audited model's encoder with a PCA fitted on the 270 development slides (CAMELYON16), and Virchow2 slide means with a PCA fitted on the source provider's training slides (provider shift). \emph{Diagnosis-by-source quotas}: $n$ slides split equally over reference-diagnosis $\times$ source cells (TCGA: LUAD or LUSC $\times$ 11 site groups; CAMELYON16: tumour or normal; provider shift: ISUP grade $\times$ provider), random within cells, 10{,}000 draws. Both are read by the plug-in rule $x/n\le R_0$ and by the deterministic range $[x/N,(x+N-n)/N]$. %

\section{Repeat analysis of the gate (exploratory)}
\label{sec:s_fresh}
\paragraph{Design.} For each of 40 replicates ($r=100,\ldots,139$) a new 80\% subset of the PANDA pool (1{,}600 of 2{,}000 slides) and of the NSCLC development pool (406 of 507) was drawn with seeds not used in the benchmark (new seeds; the subsets are distinct from, but overlap with, the benchmark subsets of the same pools). Four arms were fitted at budgets 25, 50, 100 and 200 for 13 FMs (PANDA) and CONCH v1.5 (NSCLC): SRS, source-stratified random (provider or tissue source site), coverage (FL) and coverage within sources; SRS and source-stratified random use separate fresh random streams, FL arms are deterministic given the pool, and the learner has no random component. 8{,}320 PANDA and 640 NSCLC fits completed, with no failure, retry or single-class training set. %
H1 to H4 test $\theta>0.5$ AUROC points, where $\theta$ averages the policy minus comparator over FMs and the budgets 25 and 50 (FMs are views of the same slides, so they are averaged, not counted as units); H5 tests a positive slope $\beta$ in a weighted least-squares fit of the gain of coverage within sources over source-stratified random selection on $q_Q$ with (dataset, FM, budget) fixed effects and equal total weight per dataset. Inference resamples whole replicate vectors (9{,}999 bootstrap-$t$ draws, delete-one-replicate jackknife standard errors), and Holm's procedure controls the familywise error over the five tests at 0.05. %
The interpretation of each possible outcome was fixed before the run; only H1 was rejected, and the fallback was used in 15 of the 1{,}040 primary PANDA cells. %
\paragraph{Results.} \Cref{tab:s_fresh} gives the five tests and a sensitivity analysis, and \cref{tab:s_fresh_contrasts} the descriptive contrasts. The gate passed in 98.6\% of PANDA cells (100\% at 25 slides, 97.1\% at 50) and 71.3\% of NSCLC cells (85.0\% and 57.5\%); at $c=0.10$ and 0.35 the PANDA pass rates were 99.1\% and 96.0\%, the NSCLC rates 87.5\% and 28.8\%. In PANDA cells where the gate passed, coverage within sources gained 1.07 points over source-stratified random selection on average, against $-1.25$ in the 15 cells where it failed; on NSCLC the gains were 0.85 and 0.36, and at $c=0.35$ they reversed (0.66 against 0.73). %
Per FM, the policy exceeded SRS on average for 12 of 13 FMs (Midnight $-0.31$) and source-stratified random selection for 11 of 13 (Midnight $-1.31$, Phikon-v2 $-0.74$). Dataset-specific slopes were $+1.98$ (PANDA, standard error 1.71) and $+0.58$ (NSCLC, 1.40). %
On NSCLC the policy had a lower error at the 0.5 threshold than SRS ($-1.03$ points at 25 and 50 slides); AUROC on test slides from sites absent from the training set is computed on different slides per arm and is not a matched contrast. %

\begin{figure}[t]
  \centering
  \includegraphics[width=\linewidth]{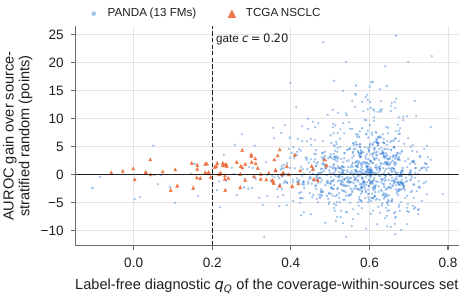}
  \caption{Repeat analysis: gain of coverage within sources over source-stratified random selection against the label-free diagnostic $q_Q$ of the chosen set, one point per (FM, replicate, budget 25 or 50); dashed line: the gate $c=0.20$. H5 tests the slope within (dataset, FM, budget) cells, which this pooled plot does not show directly.} %
  \label{fig:s_gate}
\end{figure}
\begin{table}[t]
\centering
\scriptsize
\setlength{\tabcolsep}{2.4pt} %
\caption{Repeat analysis on 40 new random subsets of the same pools (exploratory). Policy: coverage within sources when $q_Q\ge0.20$, else source-stratified random. H1 to H4: mean AUROC difference over FMs and the 25- and 50-slide budgets, in points, tested against a 0.5-point margin; H5: points per unit $q_Q$, tested against 0. Intervals: bootstrap-$t$ over replicates; $p$: Holm-adjusted over the five tests. Last column: the same estimate with largest-remainder quotas (post hoc sensitivity analysis).} %
\label{tab:tests}
\begin{tabular}{@{}ll r c r r@{}}
\toprule
 & Comparison & Estimate & 95\% interval & Holm $p$ & Sens. \\ %
\midrule
H1 & PANDA: policy vs random & +1.98 & [+1.10, +3.22] & 0.0015 & +1.98 \\ %
H2 & PANDA: policy vs source-strat. & +1.06 & [+0.28, +2.04] & 0.35 & +1.22 \\ %
H3 & NSCLC: policy vs random & +0.11 & [$-$0.33, +0.78] & 0.89 & +0.59 \\ %
H4 & NSCLC: policy vs source-strat. & +0.61 & [+0.26, +0.97] & 0.53 & +0.56 \\ %
H5 & Slope of the gain on $q_Q$ & +1.04 & [$-$1.02, +3.26] & 0.48 & $-$3.03 \\ %
\bottomrule
\end{tabular}
\end{table}

\begin{table*}[t]
\centering
\scriptsize
\setlength{\tabcolsep}{3pt} %
\caption{Repeat-analysis tests (40 replicates; estimates in AUROC points, H5 in points per unit $q_Q$; approximate 95\% bootstrap-$t$ intervals; one-sided $p$ against a 0.5-point margin, H5 against 0; Holm over the five tests). Left: the primary run (quotas with leftover units to the largest strata). Right: largest-remainder quotas, a post hoc sensitivity analysis. Sec.\ $p$: test of $\theta>0$, outside the family.} %
\label{tab:s_fresh}
\begin{tabular}{@{}ll lrrr lrrr@{}}
\toprule
 & & \multicolumn{4}{c}{Primary run} & \multicolumn{4}{c}{Largest-remainder quotas} \\ \cmidrule(lr){3-6}\cmidrule(l){7-10} %
Test & Comparison & Estimate [95\%] & $p$ & Holm $p$ & Sec.\ $p$ & Estimate [95\%] & $p$ & Holm $p$ & Sec.\ $p$ \\ %
\midrule
H1 & PANDA, vs SRS & +1.98 [+1.10, +3.22] & 0.0003 & 0.0015 & 0.0001 & +1.98 [+1.09, +3.21] & 0.0004 & 0.0020 & 0.0001 \\ %
H2 & PANDA, vs source-strat. & +1.06 [+0.28, +2.04] & 0.0887 & 0.3548 & 0.0047 & +1.22 [+0.45, +2.14] & 0.0333 & 0.1332 & 0.0013 \\ %
H3 & NSCLC, vs SRS & +0.11 [$-$0.33, +0.78] & 0.8855 & 0.8855 & 0.3160 & +0.59 [+0.13, +1.19] & 0.3466 & 1.0000 & 0.0061 \\ %
H4 & NSCLC, vs site-strat. & +0.61 [+0.26, +0.97] & 0.2674 & 0.5348 & 0.0007 & +0.56 [+0.23, +0.87] & 0.3732 & 1.0000 & 0.0009 \\ %
H5 & slope on $q_Q$ (both) & +1.04 [$-$1.02, +3.26] & 0.1616 & 0.4848 &  & $-$3.03 [$-$6.98, $-$0.02] & 0.9752 & 1.0000 &  \\ %
\bottomrule
\end{tabular}
\end{table*}

\begin{table*}[t]
\centering
\scriptsize
\setlength{\tabcolsep}{3pt} %
\caption{Descriptive repeat-analysis contrasts (points; mean over FMs and 40 replicates; intervals: percentile bootstrap over replicates). No significance claim is attached to any entry.} %
\label{tab:s_fresh_contrasts}
\begin{tabular}{@{}l lllll@{}}
\toprule
Contrast & 25 & 50 & 100 & 200 & 25 and 50 \\ %
\midrule
PANDA AUROC, policy $-$ SRS & +2.78 [+1.46, +4.47] & +1.18 & +0.62 & +0.08 & +1.98 [+1.10, +2.94] \\ %
PANDA AUROC, coverage within sources $-$ source-strat. & +1.79 [+0.46, +3.28] & +0.29 & +0.42 & +0.48 & +1.04 [+0.24, +1.94] \\ %
PANDA AUROC, source-strat. $-$ SRS & +0.99 [$-$0.44, +2.45] & +0.86 & +0.31 & $-$0.10 & +0.92 [$-$0.16, +1.99] \\ %
PANDA AUROC, coverage (FL) $-$ coverage within sources & $-$0.10 [$-$0.33, +0.12] & +0.04 & $-$0.04 & $-$0.00 & $-$0.03 [$-$0.16, +0.11] \\ %
PANDA AUROC set-aside slides, policy $-$ SRS & +2.34 [+1.13, +3.70] & +1.13 & +0.40 & $-$0.17 & +1.74 [+0.81, +2.70] \\ %
PANDA 6-class QWK, policy $-$ SRS & +0.02 [$-$2.03, +2.20] & $-$0.65 & +0.10 & +0.05 & $-$0.32 [$-$1.70, +1.24] \\ %
NSCLC AUROC, policy $-$ SRS & +0.70 [$-$0.08, +1.58] & $-$0.48 & $-$0.27 & $-$0.21 & +0.11 [$-$0.35, +0.59] \\ %
NSCLC AUROC, site-strat. $-$ SRS & $-$0.23 [$-$1.12, +0.79] & $-$0.75 & $-$0.27 & $-$0.20 & $-$0.49 [$-$1.03, +0.14] \\ %
NSCLC error at 0.5, policy $-$ SRS & $-$2.11 [$-$3.22, $-$0.94] & +0.05 & $-$0.06 & $-$0.05 & $-$1.03 [$-$1.73, $-$0.33] \\ %
\bottomrule
\end{tabular}
\end{table*}

\paragraph{The quota function and a sensitivity analysis.} The quota function of the primary run floors $kN_s/N$ and then re-splits the leftover units in proportion to stratum size, so they go to the largest strata; it is not the largest-remainder rule. With two PANDA providers this moves at most one slide; on NSCLC a 25-slide set filled on average 12.4 of 56.5 sites and put 63\% of the slides in the five largest sites (32\% of the pool; largest-remainder quotas 21.4 sites and 34\%). As a post hoc sensitivity analysis we refitted the two quota arms with largest-remainder quotas (4{,}480 refits; the 2{,}886 cells with unchanged quotas reproduced identical sets and AUROC). Site-stratified random selection then moved from 0.49 points below SRS to 0.04 above it on NSCLC, H3 rose from $+0.11$ to $+0.59$ (a gain above the margin still not established), H5 changed sign ($-3.03$), and the Holm decisions were unchanged (only H1 rejected). %
\paragraph{Implementation notes.} The random arms use one seeded draw per (replicate, budget); the PCA was fitted on the 2{,}000 PANDA slides and the kernels computed on the 1{,}600-slide replicate pool; solver convergence was not recorded, and NSCLC per-slide predictions were not stored. %
\paragraph{Reproducibility at near-ties.} FL sets are deterministic for our float32 implementation; a float64 reimplementation matched 1{,}665 of 2{,}080 PANDA global-FL sets and 1{,}986 of 2{,}600 quota-FL sets, differing by a median of 2 slides with objectives within $2\times10^{-4}$ relative, and refits agreed to 0.06 AUROC points. %

\section{Geometry of the chosen sets}
\label{sec:s_geom}
\Cref{tab:s_geom} gives the label-free geometry of every arm at 25 PANDA slides. Coverage within sources sets had $q_Q=0.59$ on average and passed the gate in every 25-slide cell; source-stratified random sets had $q_Q$ near 0 and SRS sets $-0.43$, because $B_Q$ is smaller than $B_{\mathrm{SRS}}$; MMD-greedy had the largest $q_Q$ (0.84). ProbCover sets were further from the pool than random ($q_{\mathrm{SRS}}=-3.40$) and short of Radboud and positive slides. The benchmark gap correlated weakly with $q_{\mathrm{SRS}}$ across sets (Spearman 0.18, 0.11, 0.06, 0.01 on PANDA at 25 to 200 slides; $-0.09$ to $+0.02$ on CAMELYON16; $-0.16$ to $+0.42$ over 30 NSCLC sets per budget). Informational Monte Carlo checks of \pref{prop:t3} on the fresh random sets gave a mean $D^2/B$ of 1.000 for PANDA SRS and 0.992 for source-stratified random sets, pooled over budgets (each budget has 40 distinct draws). %

\begin{table}[t]
\centering
\scriptsize
\setlength{\tabcolsep}{2pt} %
\caption{Label-free geometry of 25-slide PANDA sets (mean over sets and FMs). $q_{\mathrm{SRS}}=1-D^2/B_{\mathrm{SRS}}$ and $q_Q=1-D^2/B_Q$ (RBF kernel, median bandwidth; positive means closer to the pool than random on average); $T/E[T_{\mathrm{rand}}]$: mean distance to the nearest chosen slide relative to random; TV: total variation distance of the provider mix from the pool; Radboud and ISUP${}>0$ shares (pool 0.486 and 0.71).} %
\label{tab:s_geom}
\begin{tabular}{@{}l rrrrrrr@{}}
\toprule
Set & $q_{\mathrm{SRS}}$ & $q_Q$ & $T$ ratio & TV & Radb. & ISUP${}>0$ & sets \\ %
\midrule
Random (repeat) & +0.03 & $-$0.43 & 0.995 & 0.081 & 0.52 & 0.72 & 520 \\ %
Source-strat. (repeat) & +0.35 & +0.05 & 0.996 & 0.011 & 0.47 & 0.71 & 520 \\ %
Coverage (FL) (repeat) & +0.56 & +0.33 & 0.877 & 0.044 & 0.52 & 0.70 & 520 \\ %
Cov. within sources (repeat) & +0.72 & +0.59 & 0.878 & 0.011 & 0.47 & 0.69 & 520 \\ %
Random (benchmark) & +0.08 & $-$0.35 & 0.996 & 0.089 & 0.42 & 0.71 & 130 \\ %
Source-strat. random & +0.30 & $-$0.02 & 0.998 & 0.011 & 0.48 & 0.72 & 130 \\ %
$k$-means strat. random & $-$0.34 & $-$1.05 & 1.001 & 0.107 & 0.42 & 0.72 & 130 \\ %
$k$-center & $-$0.08 & $-$0.64 & 1.074 & 0.065 & 0.52 & 0.68 & 130 \\ %
Coverage (FL) & +0.55 & +0.31 & 0.877 & 0.046 & 0.52 & 0.69 & 130 \\ %
Tile-set coverage & +0.56 & +0.35 & 0.932 & 0.029 & 0.51 & 0.81 & 130 \\ %
TypiClust & +0.49 & +0.23 & 0.885 & 0.047 & 0.51 & 0.65 & 130 \\ %
ProbCover & $-$3.40 & $-$5.49 & 1.037 & 0.204 & 0.28 & 0.62 & 130 \\ %
Label-strat. random & +0.22 & $-$0.14 & 1.001 & 0.053 & 0.52 & 0.72 & 130 \\ %
MMD-greedy (added) & +0.89 & +0.84 & 0.962 & 0.011 & 0.48 & 0.73 & 130 \\ %
\bottomrule
\end{tabular}
\end{table}

\section{Training: further results}
\label{sec:s_train}
\paragraph{Per-FM benchmark results.} At 25 slides the FL gap ranged over FMs from $-1.45$ (Hibou-L) to $+5.63$ (Lunit-DINO), and the smallest Holm $p$ for FL was 0.44; the only Holm-significant gaps were losses of tile-set FL (Hibou-L, QWK on the set-aside slides, $-29.5$ at 25 and $-24.0$ at 50; CONCH, AUROC on the set-aside slides, $-4.5$ at 50). %
\paragraph{Additional random draws (post hoc).} The 10 benchmark random draws at 25 slides held fewer Radboud slides than the pool (0.42 against 0.486; 40 further draws 0.46); against 50 random draws, FL gained $+2.1$ [$+1.0$, $+3.1$] points at 25 slides and was Holm-significant (Welch, treating overlapping data as independent) for 3 of 13 FMs. This is a sensitivity analysis and does not replace the primary analysis. %
\paragraph{Random-equivalent budgets.} Inverting the interpolated random curve, FL at 25 slides matched random at a median of 1.54 times the budget (one FM below random at 25, censored) and 1.26 times at 50; the random curve is not monotone between 50 and 100, so these ratios are descriptive. %
\paragraph{Ablations (learner with cross-validated regularisation).} Using an RBF similarity instead of the clipped cosine in FL changed AUROC by $-0.5$ to $+0.9$ points; choosing slides with one FM and training with another gave $+2.3$ points over random at 25 slides against $+3.1$ when the two FMs matched. %
On PANDA, cross-validated regularisation gave an FL gain of $+2.2$ points at 50 slides, against $+1.2$ with the fixed learner used in the main text. %
\paragraph{CAMELYON16.} With gated ABMIL, slide-mean FL never beat random by a Wilcoxon test in 8 settings (7 ties, 1 loss); tile-set FL on UNI at 45 slides gained 7.4 points (uncorrected $p=0.006$), which does not survive correction over 48 tests (3 uncorrected wins, 39 ties, 6 losses), and TypiClust lost 38.5 points there. %
Random selection reached 91.0 and 99.1 AUROC at 45 and 90 slides; with a fixed 4{,}000 steps the random reference was 90.6 and 99.1, tile-set FL gained $+7.6$ (8 of 10 replicates positive) and $+0.6$, and slide-mean FL $-1.7$ and $-0.1$, close to the 50-epoch values ($+7.4$, $+0.6$, $-1.6$, $-0.2$); the check covers UNI at two budgets only. Equal tumour counts were checked for all 560 re-derived sets and full identity for 12 cached sets. %

\section{Decision evaluation: every setting and every outcome}
\label{sec:s_frozen}
\paragraph{Summary measure.} For a way of choosing and reading slides and a setting $c$ (archive, $R_0$), $n_{80,c}$ is the smallest sample size on the grid $5,10,\ldots$ (and $N$) giving at least an 80\% chance of the correct decision; it uses the archive truth and is a retrospective summary, not a plan. With the three groups $b$ of settings (TCGA, CAMELYON16, provider shift), each holding settings $C_b$, %
\begin{equation}
G=\exp\Big[\tfrac13\textstyle\sum_{b}\tfrac{1}{|C_b|}\sum_{c\in C_b}\log\big(n_{80,c}^{\mathrm{rule}}/n_{80,c}^{\mathrm{exact}}\big)\Big], \label{eq:G} %
\end{equation}
the geometric mean ratio of labels against the exact audit at a fixed size, each group weighted equally. The confidence-guided rule was to count as a success if the upper 95\% bound of $G$ was at most 0.85 and no provider-shift setting lost more than 0.05 in the chance of a correct decision at the planned $n$; bounds come from simultaneous Clopper-Pearson bands over 9{,}844 (setting, budget) pairs with 10{,}000 draws per method and archive. Early stopping is summarised in the same way with its expected labels in place of $n_{80}$; its mean ratios within the settings whose truth is a pass or a fail are plain means, not components of $G$. %

\paragraph{Tables.} \Cref{tab:frozen} summarizes the decision evaluation, including early stopping; \cref{tab:s_n80} lists every cell with the planned SRS budget, $n_{80}$ for the exact audit and the four betting rules, and the ratio $z$ for the confidence-guided rule; \cref{tab:s_ops} gives the operational outcomes at the planned $n$ and at 60 slides. The six PANDA development cells, on which $\rho=0.5$ was chosen, are listed descriptively and never enter the criterion; on them the confidence-guided rule gives $G=1.226$ [1.217, 1.242]. %
No double crossing (both betting processes above 40) occurred in any cell for any method. %
\paragraph{Early stopping, worked example and comparison.} For $N=2{,}221$, $R_0=5\%$ and $n=408$, a model with no errors is passed only after 396 labels, while at a true error of 10\% or 20\% the check stops after 289 or 145 labels on average. %
The confidence-guided rule's fixed $n_{80}$ was 1.41 times the expected labels of exact audit with early stopping (its sequential version was not part of this comparison). %
For small archives the planned $n$ is a large share of $N$: at $N=129$ and $R_0=10\%$ it is 117 slides, and a census is then worth considering. %
\paragraph{Validity monitor.} Over 9{,}844 (cell, budget) pairs per method, the largest fixed-budget wrong-decision rate on the evaluation archives was 0.0031 (confidence-guided rule), 0.0031 ($\rho=0.75$), 0.0043 (SRS betting), 0.0036 (uniform residual) and 0.0249 (the exact audit, computed exactly); over 219 pairs the sequential versions reached 0.0051, 0.0099, 0.0140 and 0.0105. No pair exceeded 0.025. These are observed maxima on these archives, not worst-case sizes. %
\paragraph{Second requirement, per cell.} The 10 provider-shift cells whose lower bound of the difference in $P(\text{correct})$ at the planned $n$ fell below $-0.05$ include six in which exact audit itself is correct with probability below 0.30 at the planned $n$ (true error within 1.5 points of $R_0$); the largest point loss, $-0.286$, is the 20\% Radboud mixture at $R_0=10\%$ (0.601 against 0.887). %

\begin{table*}[t]
\centering
\scriptsize
\setlength{\tabcolsep}{2.6pt} %
\caption{Decision evaluation (51 settings, protocol fixed before evaluation; provider-shift archives re-mix PANDA slides). $G$ (\cref{eq:G}) with 95\% simultaneous bounds; cells: fewer / same / more labels than the exact audit; max $P$(wrong): largest observed fixed-budget rate (allowed 0.025). Provider shift at the planned $n$ (mean 501 slides): $P$(correct); early-stopping or sequential $P$(correct) and mean labels; settings whose lower bound of the difference fell below $-0.05$ (confidence-guided rule: smallest difference $-0.286$, bound $-0.308$). $^{e}$Expected labels over the fixed $n_{80}$, same decisions, added after the evaluation. The criterion ($G$ bound $\le0.85$, no such setting) was not met.} %
\label{tab:frozen}
\begin{tabular}{@{}lll l rrr c c ccc@{}}
\toprule
 & & & & \multicolumn{3}{c}{$G$ by block} & & & \multicolumn{3}{c}{Provider shift, planned $n$} \\ %
\cmidrule(lr){5-7}\cmidrule(l){10-12} %
Inference & Sampling & Role & $G$ [95\% MC bounds] & TCGA & C16 & Shift & Cells & Max $P$(wrong) & $P$(correct) & Sequential & NI fail \\ %
\midrule
Exact HG, fixed $n$ & Uniform & reference & 1 (ref.) & 1 & 1 & 1 & -- & 0.0249 & 0.750 & -- & -- \\ %
Exact HG, early stop & Uniform & added & 0.902$^{e}$ & 0.87 & 0.98 & 0.86 & -- & 0.0249 & 0.750 & 0.750, 394.9 & -- \\ %
Betting & Uniform & ablation & 1.320 [1.302, 1.347] & 1.30 & 1.30 & 1.36 & 0 / 3 / 48 & 0.0043 & 0.693 & 0.704, 289.9 & 13 of 30 \\ %
Betting on $l-m$ & Uniform & ablation & 1.304 [1.295, 1.330] & 1.25 & 1.30 & 1.36 & 0 / 3 / 48 & 0.0036 & 0.703 & 0.714, 284.1 & 12 of 30 \\ %
Betting on $l-m$ & $\propto\sqrt{m(1-m)}$, floor $\rho/M_t$ & criterion & 1.269 [1.258, 1.291] & 1.10 & 1.45 & 1.28 & 4 / 2 / 45 & 0.0031 & 0.708 & 0.714, 292.9 & 10 of 30 \\ %
Betting on $l-m$ & same, $\rho=0.75$ & sensitivity & 1.245 [1.233, 1.264] & 1.13 & 1.38 & 1.24 & 2 / 3 / 46 & 0.0031 & 0.717 & 0.725, 278.5 & 8 of 30 \\ %
\bottomrule
\end{tabular}
\end{table*}

\begin{table*}[t]
\centering
\scriptsize
\setlength{\tabcolsep}{3.0pt} %
\caption{Planning the exact random-sample audit (2.5\% chance of a false pass and of a false fail; 80\% chance of the right decision when the true error is $R_0-\Delta$ or $R_0+\Delta$). Left: slides needed, minimum / stable (every larger $n$ also qualifies); $^{f}$planned for detecting failure only (the lower planning target $R_0-\Delta$ is below zero). For the 3-point margin: the cutoffs (pass if $x\le a$, fail if $x\ge r$) and the expected number of labels with early stopping when the true error is $R_0-\Delta$ / $R_0+\Delta$. Right: what 60 random slides can decide (none: a pass is impossible). At $N=2{,}221$, 0 wrong in 60 gives an exact 97.5\% upper bound of 5.85\%.} %
\label{tab:s_plan}
\begin{tabular}{@{}rr rrrr cc@{}}
\toprule
 & & \multicolumn{4}{c}{Planned $n$ (minimum / stable) at margin $\Delta$} & \multicolumn{2}{c}{3-pt plan} \\ %
\cmidrule(lr){3-6}\cmidrule(l){7-8} %
$N$ & $R_0$ (\%) & 2 pt & 3 pt & 5 pt & 10 pt & $a$ / $r$ & early stop \\ %
\midrule
129 & 5 & 105 / 105 & 91 / 91 & 69 / 79 & 40 / 40$^{f}$ & 2 / 7 & 90 / 74 \\ %
129 & 10 & 122 / 122 & 117 / 117 & 87 / 87 & 52 / 52 & 9 / 13 & 116 / 94 \\ %
545 & 5 & 335 / 349 & 250 / 263 & 140 / 161 & 58 / 66$^{f}$ & 7 / 18 & 247 / 214 \\ %
545 & 10 & 407 / 415 & 321 / 336 & 199 / 213 & 82 / 87 & 25 / 39 & 317 / 292 \\ %
2{,}221 & 5 & 716 / 760 & 408 / 448 & 188 / 210 & 67 / 74$^{f}$ & 12 / 29 & 403 / 352 \\ %
2{,}221 & 10 & 1{,}006 / 1{,}040 & 619 / 651 & 288 / 309 & 94 / 105 & 49 / 75 & 610 / 568 \\ %
5{,}000 & 5 & 891 / 950 & 466 / 505 & 201 / 223 & 67 / 74$^{f}$ & 14 / 33 & 461 / 403 \\ %
\bottomrule
\end{tabular}
\hspace{1.0em}
\begin{tabular}{@{}r cc cc cc@{}}
\toprule
 & \multicolumn{6}{c}{$n=60$: accept if $x$ / reject if $x$} \\ %
\cmidrule(l){2-7} %
 & \multicolumn{2}{c}{$R_0=5\%$} & \multicolumn{2}{c}{$R_0=10\%$} & \multicolumn{2}{c}{$R_0=15\%$} \\ %
$N$ & acc. & rej. & acc. & rej. & acc. & rej. \\ %
\midrule
129 & $\le 0$ & $\ge 6$ & $\le 2$ & $\ge 10$ & $\le 4$ & $\ge 14$ \\ %
545 & none & $\ge 7$ & $\le 1$ & $\ge 11$ & $\le 3$ & $\ge 15$ \\ %
2{,}221 & none & $\ge 8$ & $\le 1$ & $\ge 12$ & $\le 3$ & $\ge 16$ \\ %
\bottomrule
\end{tabular}
\end{table*}

\begin{table*}[p]
\centering
\scriptsize
\setlength{\tabcolsep}{3.2pt} %
\caption{Decision evaluation, every setting. K-fit / R-fit: probe fitted on Karolinska / Radboud; foreign: share of the other provider's slides in the archive. $n_{\mathrm{plan}}$: planned SRS budget (minimum $n$, 3-point margins). $n_{80}$: smallest budget on the grid with $P(\text{correct})\ge0.80$ (uses the archive truth; a retrospective efficiency summary). Conf.-guided: confidence-guided rule with bounds from the simultaneous band. $z$: weighted $n_{80}$ over the exact audit $n_{80}$. 10{,}000 draws per method and archive; exact audit exact.} %
\label{tab:s_n80}
\begin{tabular}{@{}l r l rrr r r rrr r@{}}
\toprule
 & & & & & & \multicolumn{5}{c}{$n_{80}$} & \\ \cmidrule(lr){7-11} %
Archive & $R_0$ (\%) & Truth & $N$ & $K$ & $n_{\mathrm{plan}}$ & exact audit & Conf.-guided [bounds] & $\rho=0.75$ & SRS bet & Unif.\ resid. & $z$ \\ %
\midrule
\multicolumn{12}{@{}l}{\emph{TCGA}} \\ %
NSCLC probe & 5 & reject & 545 & 75 & 250 & 75 & 85 [85, 90] & 90 & 115 & 110 & 1.13 \\ %
NSCLC probe & 10 & reject & 545 & 75 & 321 & 285 & 320 [315, 330] & 330 & 390 & 365 & 1.12 \\ %
NSCLC probe & 15 & accept & 545 & 75 & 355 & 515 & 540 [540, 540] & 540 & 540 & 540 & 1.05 \\ %
\multicolumn{12}{@{}l}{\emph{CAMELYON16}} \\ %
UNI, seed 0 & 5 & accept & 129 & 2 & 91 & 95 & 110 [110, 110] & 110 & 110 & 110 & 1.16 \\ %
UNI, seed 0 & 10 & accept & 129 & 2 & 117 & 45 & 85 [85, 85] & 80 & 70 & 70 & 1.89 \\ %
UNI, seed 0 & 15 & accept & 129 & 2 & 113 & 35 & 70 [70, 70] & 55 & 45 & 45 & 2.00 \\ %
UNI, seed 1 & 5 & accept & 129 & 3 & 91 & 105 & 115 [115, 115] & 120 & 129 & 125 & 1.10 \\ %
UNI, seed 1 & 10 & accept & 129 & 3 & 117 & 60 & 85 [85, 85] & 85 & 75 & 75 & 1.42 \\ %
UNI, seed 1 & 15 & accept & 129 & 3 & 113 & 35 & 60 [60, 60] & 60 & 50 & 50 & 1.71 \\ %
UNI, seed 2 & 5 & accept & 129 & 3 & 91 & 105 & 120 [120, 120] & 125 & 129 & 129 & 1.14 \\ %
UNI, seed 2 & 10 & accept & 129 & 3 & 117 & 60 & 95 [95, 95] & 85 & 75 & 75 & 1.58 \\ %
UNI, seed 2 & 15 & accept & 129 & 3 & 113 & 35 & 75 [75, 75] & 60 & 50 & 50 & 2.14 \\ %
Virchow2, seed 0 & 5 & accept & 129 & 3 & 91 & 105 & 115 [115, 115] & 115 & 129 & 125 & 1.10 \\ %
Virchow2, seed 0 & 10 & accept & 129 & 3 & 117 & 60 & 75 [75, 75] & 75 & 75 & 75 & 1.25 \\ %
Virchow2, seed 0 & 15 & accept & 129 & 3 & 113 & 35 & 50 [50, 50] & 50 & 50 & 50 & 1.43 \\ %
Virchow2, seed 1 & 5 & accept & 129 & 3 & 91 & 105 & 120 [120, 120] & 125 & 129 & 125 & 1.14 \\ %
Virchow2, seed 1 & 10 & accept & 129 & 3 & 117 & 60 & 100 [95, 100] & 85 & 75 & 75 & 1.67 \\ %
Virchow2, seed 1 & 15 & accept & 129 & 3 & 113 & 35 & 75 [75, 75] & 60 & 50 & 50 & 2.14 \\ %
Virchow2, seed 2 & 5 & accept & 129 & 3 & 91 & 105 & 129 [129, 129] & 129 & 129 & 129 & 1.23 \\ %
Virchow2, seed 2 & 10 & accept & 129 & 3 & 117 & 60 & 75 [75, 80] & 75 & 75 & 75 & 1.25 \\ %
Virchow2, seed 2 & 15 & accept & 129 & 3 & 113 & 35 & 50 [50, 50] & 50 & 50 & 50 & 1.43 \\ %
\multicolumn{12}{@{}l}{\emph{provider shift}} \\ %
K-fit, 10\% foreign & 5 & reject & 1{,}658 & 150 & 380 & 260 & 245 [240, 255] & 270 & 395 & 360 & 0.94 \\ %
K-fit, 10\% foreign & 10 & accept & 1{,}658 & 150 & 553 & 1{,}385 & 1{,}645 [1{,}645, 1{,}645] & 1{,}645 & 1{,}645 & 1{,}645 & 1.19 \\ %
K-fit, 10\% foreign & 15 & accept & 1{,}658 & 150 & 671 & 220 & 325 [320, 330] & 260 & 340 & 270 & 1.48 \\ %
K-fit, 20\% foreign & 5 & reject & 1{,}865 & 185 & 393 & 190 & 220 [210, 225] & 230 & 310 & 290 & 1.16 \\ %
K-fit, 20\% foreign & 10 & accept & 1{,}865 & 185 & 577 & 1{,}865 & 1{,}865 [1{,}865, 1{,}865] & 1{,}865 & 1{,}865 & 1{,}865 & 1.00 \\ %
K-fit, 20\% foreign & 15 & accept & 1{,}865 & 185 & 707 & 295 & 450 [440, 465] & 375 & 460 & 400 & 1.53 \\ %
K-fit, 30\% foreign & 5 & reject & 2{,}131 & 222 & 408 & 160 & 210 [200, 215] & 210 & 270 & 255 & 1.31 \\ %
K-fit, 30\% foreign & 10 & reject & 2{,}131 & 222 & 609 & 2{,}030 & 1{,}855 [1{,}850, 1{,}860] & 1{,}970 & 2{,}070 & 2{,}070 & 0.91 \\ %
K-fit, 30\% foreign & 15 & accept & 2{,}131 & 222 & 748 & 355 & 570 [555, 585] & 515 & 555 & 495 & 1.61 \\ %
R-fit, 10\% foreign & 5 & reject & 810 & 81 & 295 & 165 & 175 [170, 180] & 190 & 255 & 240 & 1.06 \\ %
R-fit, 10\% foreign & 10 & accept & 810 & 81 & 410 & 810 & 810 [810, 810] & 810 & 810 & 810 & 1.00 \\ %
R-fit, 10\% foreign & 15 & accept & 810 & 81 & 472 & 250 & 365 [360, 370] & 305 & 365 & 325 & 1.46 \\ %
R-fit, 20\% foreign & 5 & reject & 911 & 123 & 310 & 85 & 115 [110, 120] & 110 & 125 & 135 & 1.35 \\ %
R-fit, 20\% foreign & 10 & reject & 911 & 123 & 435 & 385 & 530 [520, 540] & 500 & 540 & 530 & 1.38 \\ %
R-fit, 20\% foreign & 15 & accept & 911 & 123 & 502 & 765 & 900 [900, 900] & 900 & 900 & 900 & 1.18 \\ %
R-fit, 30\% foreign & 5 & reject & 1{,}041 & 145 & 335 & 80 & 110 [110, 115] & 105 & 120 & 130 & 1.38 \\ %
R-fit, 30\% foreign & 10 & reject & 1{,}041 & 145 & 460 & 360 & 505 [495, 515] & 465 & 505 & 490 & 1.40 \\ %
R-fit, 30\% foreign & 15 & accept & 1{,}041 & 145 & 542 & 930 & 1{,}030 [1{,}030, 1{,}030] & 1{,}030 & 1{,}030 & 1{,}030 & 1.11 \\ %
K-fit, Radboud only & 5 & reject & 729 & 112 & 279 & 60 & 70 [65, 70] & 80 & 95 & 95 & 1.17 \\ %
K-fit, Radboud only & 10 & reject & 729 & 112 & 379 & 205 & 235 [230, 240] & 255 & 300 & 285 & 1.15 \\ %
K-fit, Radboud only & 15 & reject & 729 & 112 & 430 & 720 & 700 [700, 700] & 700 & 720 & 720 & 0.97 \\ %
K-fit, full archive & 5 & reject & 2{,}221 & 235 & 408 & 170 & 210 [205, 220] & 210 & 265 & 255 & 1.24 \\ %
K-fit, full archive & 10 & reject & 2{,}221 & 235 & 619 & 2{,}005 & 1{,}800 [1{,}795, 1{,}805] & 2{,}005 & 2{,}130 & 2{,}130 & 0.90 \\ %
K-fit, full archive & 15 & accept & 2{,}221 & 235 & 765 & 385 & 635 [615, 650] & 550 & 585 & 530 & 1.65 \\ %
R-fit, Karolinska only & 5 & reject & 1{,}492 & 497 & 365 & 20 & 25 [25, 25] & 25 & 25 & 35 & 1.25 \\ %
R-fit, Karolinska only & 10 & reject & 1{,}492 & 497 & 545 & 30 & 45 [45, 45] & 40 & 40 & 50 & 1.50 \\ %
R-fit, Karolinska only & 15 & reject & 1{,}492 & 497 & 642 & 50 & 80 [80, 85] & 70 & 65 & 70 & 1.60 \\ %
R-fit, full archive & 5 & reject & 2{,}221 & 547 & 408 & 30 & 45 [45, 45] & 45 & 40 & 55 & 1.50 \\ %
R-fit, full archive & 10 & reject & 2{,}221 & 547 & 619 & 50 & 100 [95, 105] & 85 & 80 & 90 & 2.00 \\ %
R-fit, full archive & 15 & reject & 2{,}221 & 547 & 765 & 130 & 255 [250, 265] & 205 & 190 & 200 & 1.96 \\ %
\multicolumn{12}{@{}l}{\emph{PANDA development (development, not in the criterion)}} \\ %
ABMIL, seed 0 & 5 & accept & 2{,}221 & 111 & 408 & 2{,}221 & 2{,}221 [2{,}221, 2{,}221] & 2{,}221 & 2{,}221 & 2{,}221 & 1.00 \\ %
ABMIL, seed 0 & 10 & accept & 2{,}221 & 111 & 619 & 215 & 330 [330, 335] & 255 & 320 & 255 & 1.53 \\ %
ABMIL, seed 0 & 15 & accept & 2{,}221 & 111 & 765 & 75 & 160 [160, 160] & 115 & 110 & 100 & 2.13 \\ %
Virchow2 probe & 5 & reject & 2{,}221 & 174 & 408 & 460 & 335 [325, 345] & 405 & 695 & 595 & 0.73 \\ %
Virchow2 probe & 10 & accept & 2{,}221 & 174 & 619 & 870 & 790 [780, 800] & 770 & 1{,}230 & 1{,}020 & 0.91 \\ %
Virchow2 probe & 15 & accept & 2{,}221 & 174 & 765 & 150 & 235 [235, 240] & 185 & 245 & 180 & 1.57 \\ %
\bottomrule
\end{tabular}
\end{table*}

\begin{table*}[t]
\centering
\scriptsize
\setlength{\tabcolsep}{3.2pt} %
\caption{Decision evaluation, operational outcomes: mean over cells of $P$(correct), $P$(wrong) and mean labels (the remainder of $P$ is inconclusive). Plug-in: accept if $x/n\le R_0$ (always decides). Naive CP: one-sided Clopper-Pearson at 0.025 as if the set were random (no guarantee). Valid range: the only guaranteed statement of a deterministic set, $[x/N,(x+N-n)/N]$. Sequential: checks every 5 labels, horizon fixed. Budgets of 120 to 400 labels are not shown.} %
\label{tab:s_ops}
\begin{tabular}{@{}l rrr rrr rrr@{}}
\toprule
 & \multicolumn{3}{c}{TCGA (3 cells)} & \multicolumn{3}{c}{CAMELYON16 (18)} & \multicolumn{3}{c}{Provider shift (30)} \\ %
\cmidrule(lr){2-4}\cmidrule(lr){5-7}\cmidrule(l){8-10} %
Method & Correct & Wrong & Labels & Correct & Wrong & Labels & Correct & Wrong & Labels \\ %
\midrule
\multicolumn{10}{@{}l}{\emph{At the planned $n$}} \\ %
Exact audit & 0.705 & 0.000 & 309 & 0.903 & 0.000 & 107 & 0.750 & 0.003 & 501 \\ %
Weighted, fixed budget & 0.612 & 0.000 & 309 & 0.669 & 0.000 & 107 & 0.708 & 0.000 & 501 \\ %
Weighted, sequential & 0.616 & 0.000 & 228 & 0.669 & 0.000 & 78 & 0.714 & 0.000 & 293 \\ %
random + betting, fixed budget & 0.546 & 0.000 & 309 & 0.687 & 0.000 & 107 & 0.693 & 0.000 & 501 \\ %
random + betting, sequential & 0.559 & 0.000 & 238 & 0.688 & 0.000 & 68 & 0.704 & 0.001 & 290 \\ %
Uniform residual, fixed budget & 0.574 & 0.000 & 309 & 0.686 & 0.000 & 107 & 0.703 & 0.000 & 501 \\ %
Uniform residual, sequential & 0.586 & 0.000 & 234 & 0.688 & 0.000 & 68 & 0.714 & 0.001 & 284 \\ %
Covering set, plug-in & 1.000 & 0.000 & 309 & 1.000 & 0.000 & 107 & 0.833 & 0.167 & 501 \\ %
Covering set, naive CP & 0.667 & 0.000 & 309 & 0.667 & 0.000 & 107 & 0.700 & 0.067 & 501 \\ %
Covering set, valid range & 0.333 & 0.000 & 309 & 0.333 & 0.000 & 107 & 0.100 & 0.000 & 501 \\ %
Diagnosis-by-source quotas, plug-in & 0.989 & 0.012 & 309 & 1.000 & 0.000 & 107 & 0.853 & 0.147 & 501 \\ %
Diagnosis-by-source quotas, naive CP & 0.561 & 0.000 & 309 & 0.667 & 0.000 & 107 & 0.633 & 0.045 & 501 \\ %
Diagnosis-by-source quotas, valid range & 0.332 & 0.000 & 309 & 0.333 & 0.000 & 107 & 0.077 & 0.000 & 501 \\ %
\multicolumn{10}{@{}l}{\emph{At $n=60$}} \\ %
Exact audit & 0.319 & 0.004 & 60 & 0.697 & 0.000 & 60 & 0.331 & 0.003 & 60 \\ %
Weighted, fixed budget & 0.205 & 0.000 & 60 & 0.171 & 0.000 & 60 & 0.223 & 0.000 & 60 \\ %
Weighted, sequential & 0.219 & 0.000 & 57 & 0.171 & 0.000 & 58 & 0.232 & 0.000 & 55 \\ %
random + betting, fixed budget & 0.148 & 0.000 & 60 & 0.402 & 0.000 & 60 & 0.222 & 0.000 & 60 \\ %
random + betting, sequential & 0.164 & 0.001 & 58 & 0.403 & 0.000 & 55 & 0.237 & 0.001 & 55 \\ %
Uniform residual, fixed budget & 0.112 & 0.000 & 60 & 0.415 & 0.000 & 60 & 0.179 & 0.000 & 60 \\ %
Uniform residual, sequential & 0.121 & 0.000 & 59 & 0.421 & 0.000 & 55 & 0.187 & 0.000 & 56 \\ %
Covering set, plug-in & 0.667 & 0.333 & 60 & 1.000 & 0.000 & 60 & 0.833 & 0.167 & 60 \\ %
Covering set, naive CP & 0.333 & 0.000 & 60 & 0.556 & 0.000 & 60 & 0.367 & 0.000 & 60 \\ %
Covering set, valid range & 0.000 & 0.000 & 60 & 0.000 & 0.000 & 60 & 0.000 & 0.000 & 60 \\ %
Diagnosis-by-source quotas, plug-in & 0.822 & 0.178 & 60 & 1.000 & 0.000 & 60 & 0.767 & 0.233 & 60 \\ %
Diagnosis-by-source quotas, naive CP & 0.236 & 0.001 & 60 & 0.460 & 0.000 & 60 & 0.166 & 0.002 & 60 \\ %
Diagnosis-by-source quotas, valid range & 0.000 & 0.000 & 60 & 0.000 & 0.000 & 60 & 0.000 & 0.000 & 60 \\ %
\bottomrule
\end{tabular}
\end{table*}

\clearpage

\section{Verification}
\label{sec:s_verify}
\label{sec:s_frozendev}\label{sec:s_devcomp}\label{sec:s_frozenrule} %
A second implementation sharing no code with the evaluated one enumerated every loss vector and draw sequence at $N=8$ with fixed and adversarial predicted errors (348{,}840 settings; largest false accept 0, largest false reject 0.0012) and simulated 2{,}640 settings at $N=300$ with errors placed near the threshold (largest wrong-decision rate 0.0137; 50{,}000 replicates per setting). The implementation passed 9{,}157 unit checks, including the exact size of exact audit on 756 settings and the planned $n$ of all 33 (archive size, $R_0$) pairs of the evaluation in integer arithmetic. %
Our planner (standard-library Python only) reproduces all 33 rows of the evaluation's planning table and every planning number of the main text; its 53 tests include brute-force enumeration of the decision sets, their size and early stopping on small archives. %

\section{Study history, deviations and data splits}
\label{sec:s_history}
\paragraph{History.} All archives are public, and all had been analysed during method development; no archive was untouched when any rule below was fixed. The steps were, in order (dates and times UTC; the plan files are not registered with an independent registry, and their digests identify the files without dating them): %
\begin{enumerate}[leftmargin=*,itemsep=0pt,topsep=1pt]
\item 28 Sep to 1 Oct 2026: method development, first estimation results on PANDA and CAMELYON16, and the first CAMELYON16 training runs. %
\item 2 Oct, 21:13: an analysis plan for the estimation analyses (including the FM-strata equivalence test and its $[0.9,1.1]$ margin) and the training benchmark's Holm family, written after the first PANDA results (SHA-256 prefix 6ed3b4e3). The fixed-learner training benchmark and the TCGA runs followed the same evening; the TCGA equivalence test and the CAMELYON16 locked-model audit were added later (dated amendment of 6 Oct). %
\item 7 Oct, 02:17:51: the confidence-guided rule (developed on PANDA, where $\rho$ was chosen), its comparators, the 51 settings and its success criterion fixed (prefix f884734e); a crash fix in the covering-set comparator before the run; evaluation 09:47 to 10:28. Verdict: criterion not met. %
\item 8 Oct: early stopping analysed after that evaluation and outside its fixed protocol. %
\item 8 Oct, 04:01:47: the repeat-analysis plan (prefix 4fcf8669), written after every benchmark training outcome had been inspected; looks before it were label-free identity checks and correlations of set composition and coverage with the benchmark gaps; the gate constant $c=0.20$, the 0.5-point margin and the 40 replicates were chosen then. Seed manifest 04:08:27, before any new fit. %
\item After the repeat analysis (post hoc): the largest-remainder quota sensitivity analysis, the CAMELYON16 fixed-step check and the added arms (coverage within sources and MMD-greedy on the benchmark replicates). %
\end{enumerate}
\paragraph{Deviations.} Repeat analysis: the quota function re-split leftover slides in proportion to source size rather than by largest remainder (\cref{sec:s_fresh}); the PCA was fitted on the 2{,}000 PANDA slides and the kernels computed on the 1{,}600-slide replicate pool; solver convergence was not recorded; NSCLC per-slide predictions were not stored; CAMELYON16 sets were re-derived rather than read from a complete cache (tumour counts checked for all 560, full identity for 12). Benchmark: budgets 400 and 800 were not rerun with the fixed learner; the ProbCover radius uses a label-free purity rule. Confidence-guided evaluation: replicate and implementation details only (no change to the fixed protocol). Estimation analyses: the deviations listed under ``Implementation details'' in \cref{sec:s_repro}. %

\paragraph{Data splits (PANDA).} After the exclusions of \cref{sec:s_repro}, 9{,}921 slides were split into development, validation and test sets with near-duplicate groups kept within one split, and 500 Karolinska slides were set aside. %
\begin{center}
\scriptsize
\setlength{\tabcolsep}{2.0pt} %
\begin{tabular}{@{}>{\raggedright}p{2.5cm}>{\raggedright\arraybackslash}p{5.6cm}@{}}
\toprule
Slides & Used for \\ %
\midrule
Development (7{,}700) & fitting and calibrating the audited Virchow2 probe ($m$ from out-of-fold predictions; threshold 0.5 fixed); ABMIL on the 3{,}410 with tile features; the 2{,}000-slide training pool (stratified by ISUP grade and provider); strata PCA \\ %
Test (874) & primary training endpoint (test AUROC); part of the validation archive \\ %
Karolinska set aside (500) & secondary training endpoint; part of the validation archive \\ %
Validation (847) & part of the validation archive \\ %
Validation archive (2{,}221) & every PANDA audit; shares no slide with the training pool; 303 slides have a development slide above cosine 0.98 (sensitivity analysis in \cref{sec:s_repro}) \\ %
\bottomrule
\end{tabular}
\end{center}
The training benchmark therefore judges models on slides that are also in the validation archive; the two parts answer separate questions and no result of one is used to fit or tune the other.

\section{Estimation, source shift and certification}
\label{sec:s_earlier}
\begin{figure*}[t]
  \centering
  \includegraphics[width=0.84\linewidth]{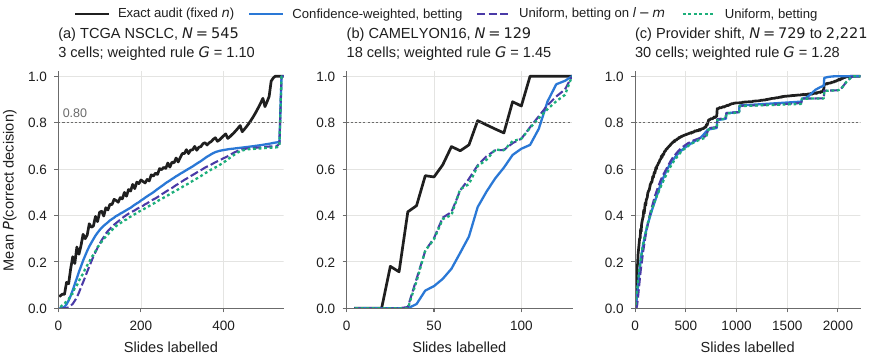}
  \caption{Mean probability of a correct decision against the number of slides labelled, per block of the decision evaluation, for the exact audit at fixed $n$ and the three fixed-budget betting rules (10{,}000 draws per setting; a budget at or above a setting's $N$ is a census). Each budget is a separately planned check. The 0.80 crossing of a mean curve is not $G$, which averages per-setting label ratios (\cref{tab:frozen}, \cref{tab:s_n80}).} %
  \label{fig:decision}
\end{figure*}

This section gives the estimation results that the main text summarizes in \cref{sec:res_val}; \cref{tab:precision} condenses them and \cref{fig:decision} shows the decision curves. Precision is reported as Eq.\ $n$, the plain-SRS budget with the same MSE; one-sided bounds in this section are at 0.95, unlike the 0.025-per-direction decision rule of the main text. %

\begin{table*}[t]
\centering
\scriptsize
\setlength{\tabcolsep}{3.4pt} %
\caption{Estimation precision at $n=60$ random slides with the model-assisted estimator E2: equivalent number of slides analysed without the model (Eq.\ $n$; 60 means no gain). Conf.: strata by model confidence (within source where sources are known). FM: $k$-means strata on foundation-model embeddings. PANDA rows exact, TCGA Monte Carlo, CAMELYON16 range over six locked models (FM columns: also over three strata embeddings). Equivalent: FM-strata rows that met the equivalence test against confidence strata (margin [0.9, 1.1], set after the first PANDA estimates): PANDA probe, planned, $n=60$, FM alone and Conf.+FM over 13 FMs; ABMIL, planned, $n\in\{60,120\}$, 3 FMs; $^{\dagger}$TCGA, same test added later, CONCH v1.5 only, E1 and E2, $n=30$ to 240; CAMELYON16, fixed protocol, sup.: superior. Mixture rows (mean over five draws of the added slides, so $R$ can differ from the single draw used in the decision evaluation): confidence strata within provider, FM on Virchow2; equivalence by the same test, not planned in advance; precision only, no decision is made from E2.} %
\label{tab:precision}
\begin{tabular}{@{}l rr rrrr l@{}}
\toprule
 & & & \multicolumn{4}{c}{Eq.\ $n$ at $n=60$, E2} & \\ %
\cmidrule(lr){4-7} %
Archive & $N$ & $R$ (\%) & SRS & Conf. & FM & Conf.+FM & FM strata equivalent \\ %
\midrule
PANDA, linear probe & 2{,}221 & 7.83 & 75.7 & 76.5 & 76.3 & 76.6 & 13/13, 12/13 \\ %
PANDA, ABMIL (seed 0) & 2{,}221 & 5.00 & 73.1 & 72.9 & 72.8 & 70.8 & 12/12 (seed 0); 59/60 (5 seeds) \\ %
TCGA NSCLC, linear probe & 545 & 13.76 & 67.1 & 68.1 & 67.0 & 64.6 & 12/16$^{\dagger}$ \\ %
CAMELYON16, 6 ABMIL models & 129 & 1.6--2.3 & 60.0--69.5 & 56.8--67.7 & 60.5--71.4 & 61.7--71.8 & 15/36 (9 sup.) \\ %
PANDA Radboud-fitted + 30\% other provider & 1{,}041 & 14.95 & 62.9 & 74.7 & -- & 78.7 & 12/12 this design; 67/72 all designs \\ %
PANDA Karolinska-fitted + 30\% other provider & 2{,}131 & 10.39 & 65.9 & 72.5 & -- & 73.8 &  \\ %
\bottomrule
\end{tabular}
\end{table*}

\begin{figure*}[t]
  \centering
  \includegraphics[width=\linewidth]{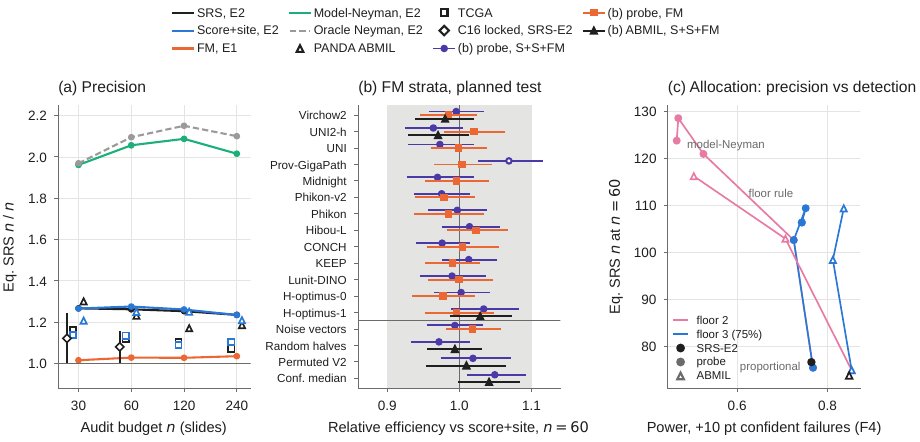}
  \caption{(a)~Precision: Eq.\ $n/n$ for the PANDA probe from exact design variances (lines; FM averaged over 5 $k$-means seeds), with MC values for ABMIL (triangles) and TCGA (squares), and exact SRS-E2 values for the six CAMELYON16 locked models (diamond: mean, line: range); oracle Neyman (dashed) uses true within-stratum SDs and is a reference only. (b)~Relative efficiency of FM strata (planned equivalence test) against score+site at $n=60$, E2, with 90\% intervals (bootstrap over 5 $k$-means seeds $\times$ 2{,}000 draws); grey band: equivalence margin $[0.9,1.1]$; open markers: inconclusive. ABMIL: training seed 0; per-FM values and $n=120$ in Tab.~\ref{tab:equiv}. (c)~Allocation over score+site strata at $n=60$ (E2) from proportional ($\lambda=0$) to model-Neyman ($\lambda=1$) with a floor of 2 or 3 labels per stratum, against size-adjusted power for a +10\,pt failure among confident slides (F4). %
  }
  \label{fig:main}
\end{figure*}

\begin{table*}[t]
\centering
\scriptsize
\setlength{\tabcolsep}{3.2pt} %
\caption{Precision of three audited models at $n=60$ slides. Eq.\ $n$: SRS-E1 budget with the same MSE; exact (closed-form design variance; FM rows averaged over 5 $k$-means seeds; ABMIL training seed 0) for PANDA, Monte Carlo with MC SE in brackets for TCGA and for $^{\ast}$. Cov.: coverage of the 95\% Korn-Graubard (KG) interval (2{,}000 draws, MC SE 0.002 to 0.004). Width: mean interval width (pt). Pow.: power of the one-sided KG test after a +10\,pt injected failure, mean over three failure groups, $R_0=R$ (MC SE about 0.01). $^{a}$Allocation by predicted error on the score+site strata, at least 2 labels per stratum. $^{b}$Model-Neyman shrunk halfway to proportional, at least 3 labels per stratum.} %
\label{tab:audit}
\begin{tabular}{@{}ll rrrr rrrr rrrr@{}}
\toprule
 & & \multicolumn{4}{c}{PANDA, linear probe} & \multicolumn{4}{c}{PANDA, ABMIL} & \multicolumn{4}{c}{TCGA NSCLC, linear probe} \\ %
 & & \multicolumn{4}{c}{$N=2{,}221$, $R=7.83\%$} & \multicolumn{4}{c}{$N=2{,}221$, $R=5.00\%$} & \multicolumn{4}{c}{$N=545$, $R=13.76\%$} \\ %
\cmidrule(lr){3-6}\cmidrule(lr){7-10}\cmidrule(l){11-14} %
Design & Est. & Eq.\ $n$ & Cov. & Width & Pow. & Eq.\ $n$ & Cov. & Width & Pow. & Eq.\ $n$ & Cov. & Width & Pow. \\
\midrule
SRS & E1 & 60.0 & 0.976 & 14.8 & 0.76 & 60.0 & 0.988 & 12.4 & 0.82 & 60.7 (1.9) & 0.961 & 17.7 & 0.58 \\ %
SRS & E2 & 75.7 & 0.976 & 13.2 & 0.78 & 73.1 & 0.962 & 11.4 & 0.84 & 67.1 (2.1) & 0.975 & 16.6 & 0.67 \\ %
Score+site & E1 & 74.9 & 0.976 & 15.4 & 0.77 & 69.9 & 0.984 & 14.9 & 0.83 & 67.5 (2.1) & 0.987 & 18.2 & 0.67 \\ %
Score+site & E2 & 76.5 & 0.976 & 15.1 & 0.77 & 72.9 & 0.970 & 14.5 & 0.83 & 68.1 (2.2) & 0.982 & 18.1 & 0.68 \\ %
FM ($k$-means) & E2 & 76.3 & 0.977 & 14.5 & 0.78 & 72.8 & 0.971 & 14.0 & 0.84 & 67.0 (2.1) & 0.981 & 17.1 & 0.68 \\ %
Score+site+FM & E2 & 76.6 & 0.974 & 15.1 & 0.77 & 70.8 & 0.962 & 15.3 & 0.82 & 64.6 (2.0) & 0.977 & 18.0 & 0.67 \\ %
Model-Neyman$^{a}$ & E2 & 123.4 & 0.974 & 12.3 & 0.60 & 120.3 & 0.979 & 9.8 & 0.71 & -- & -- & -- & -- \\ %
Floor rule$^{b}$ & E2 & 109.5 (3.7)$^{\ast}$ & 0.982 & 11.5 & 0.79 & 98.5 (2.7)$^{\ast}$ & 0.983 & 10.5 & 0.84 & -- & -- & -- & -- \\ %
\bottomrule
\end{tabular}
\end{table*}

\subsection{How precise is a confidence-assisted sample, and do FM strata add to it?}
\label{sec:res_audit}
\emph{Confidence.} At $n=60$, E2 under SRS reaches the precision of 75.7 random slides for the PANDA probe, 68.4 to 73.1 for the five ABMIL seeds (exact) and 67.1 on TCGA (MC; \cref{tab:audit}, \cref{fig:main}a). %
Score+site strata add little to E2 (76.5 and 72.9 for probe and ABMIL), and with the plain estimator E1 they reach 74.9 and 69.9: strata and E2 draw on the same confidence information. %
Point precision and interval width rank designs differently. From 1 to 15 strata the probe's E2 precision stays within 75.5 to 78.9, but the mean KG width grows from 13.2 to 15.3\,pt, because 15 strata leave about 9 Satterthwaite degrees of freedom instead of 59 (Tab.~\ref{tab:s_gran}). %
Without a development set, $m=1-c$ costs nothing for the probe but 12\% of the MSE efficiency for ABMIL, and a 20-slide pilot for $m$ charged to the budget costs 22 to 43\% (Sec.~\ref{sec:s_e2var}). %

\emph{FM strata.} In the planned equivalence test, score+site+FM and FM strata of the probe are each equivalent to score+site in 25 of 26 FM-by-budget comparisons and superior or inferior in none (\cref{fig:main}b); the unresolved rows are Prov-GigaPath score+site+FM at $n=60$, 1.07 [1.03, 1.12], and H-optimus-0 FM at $n=120$, 0.95 [0.90, 1.01]. %
For ABMIL (training seed 0), 12 of 12 E2 FM rows are equivalent on the full archive and 11 of 12 outside the validation split, where UNI2-h score+site+FM at $n=120$ is unresolved on the favourable side (1.050 [1.003, 1.101]); over all five training seeds (0 to 4) the totals are 59 of 60 (full archive) and 57 of 60 (outside validation), none superior or inferior. %
The planned 13-FM ABMIL ablation, run with single-partition 95\% intervals, puts 0 of 104 rows above 1 and 32 below, all with E1 (Tab.~\ref{tab:s_abmil13}). %
Equivalence leaves room for small effects inside the margin: exact variances put the probe's 104 score+site+FM rows at 0.92 to 1.08, and at a margin of $[0.95,1.05]$ two of them are superior (1.05, 1.08); the margin was set after the first point estimates were known (other margins and interval types in Sec.~\ref{sec:s_tost}). %
Verdict counts span correlated rows (encoders, budgets, seeds) and are not independent replications.

\emph{Residual-targeted partitions.} The two tested residual predictors achieved little out-of-fold predictive accuracy on the evaluated representations (cross-validated $R^2\le0.013$, ABMIL's attention-pooled vector included), and the partitions built on them were equivalent to score+site in 189 of 192 E2 rows, with 3 unresolved and none superior or inferior. The most precise design at $n=60$ is the FM-free confidence-median split (78.7 and 72.2 against 76.5 and 70.3 for score+site, ABMIL averaged over seeds), consistent with residual structure that remains along confidence within cells (Sec.~\ref{sec:s_resid}). %
Adding FM features to the error model $m$ did not help either (probe relative efficiency 0.97 to 1.02; ABMIL 0.93 to 1.00). %

\emph{TCGA, failures in FM clusters and CAMELYON16.} On TCGA, with strata from the probe's own encoder, 12 of 16 FM rows are equivalent, 4 unresolved and none superior. FM strata improved detection when injected failures were concentrated in an FM cluster (F2): power 0.84 against 0.79 for the probe and 0.78 against 0.66 on TCGA. %
On the CAMELYON16 locked models, every design reaches an exact Eq.\ $n$ of 56.8 to 71.8 at $n=60$. With 2 or 3 errors in 129 slides, design comparisons are set by where those errors fall: of 36 FM rows, 11 are inferior and none superior at $n=30$, and 9 superior and none inferior at $n=60$; FM-free control splits swing the same way (3 inferior at $n=30$, 5 superior at $n=60$, of 42), driven by a few shared errors, so the evidence for an FM-specific mechanism is limited (Sec.~\ref{sec:s_c16}). %
A deterministic covering set has no design-based interval, and its error on archive subsamples ranged from below to above that of SRS (Sec.~\ref{sec:s_fl}). %

\begin{table}[t]
\centering
\scriptsize
\setlength{\tabcolsep}{2.1pt} %
\caption{Source information under provider shift (not in the analysis plan). Probe and $m$ fitted on one provider; archive = its own archive slides plus a share of the other provider's (Foreign, \%; 10, 30: mean of 5 random mixtures; 67, 33: full archive; 0, 100: one source). $R$, $\bar m$: archive error and mean $m$ (\%). Exact Eq.\ $n$ at $n=60$, E2, proportional allocation unless stated. Source: strata = provider only; Conf: 15 confidence strata ignoring provider; C-in-S: confidence strata within provider (score+site); +FM: C-in-S cells split by Virchow2 2-means (the fixed FM comparator, chosen after the per-FM values were known; other FMs in Tab.~\ref{tab:s_shift_fm}); MN: model-Neyman; Floor: floor rule. With one source, Source equals SRS and C-in-S equals Conf.} %
\label{tab:shift}
\begin{tabular}{@{}rrrrrrrrrr@{}}
\toprule
Foreign & $R$ & $\bar m$ & SRS & Source & Conf & C-in-S & +FM & MN & Floor \\ %
\midrule
\multicolumn{10}{@{}l}{\emph{Probe and $m$ fitted on Radboud}} \\ %
0 & 6.9 & 7.8 & 72.6 & 72.6 & 73.7 & 73.7 & 68.4 & 138.2 & 110.4 \\ %
10 & 9.7 & 7.5 & 66.4 & 73.9 & 67.7 & 78.0 & 75.1 & 106.4 & 96.7 \\ %
30 & 14.9 & 6.7 & 62.9 & 74.1 & 64.3 & 74.7 & 78.7 & 66.1 & 79.4 \\ %
67 & 24.6 & 5.2 & 61.1 & 68.2 & 66.4 & 79.0 & 79.1 & 54.8 & 73.8 \\ %
100 & 33.3 & 3.9 & 61.8 & 61.8 & 72.7 & 72.7 & 74.7 & 47.0 & 65.1 \\ %
\multicolumn{10}{@{}l}{\emph{Probe and $m$ fitted on Karolinska}} \\ %
0 & 8.2 & 9.0 & 73.3 & 73.3 & 72.9 & 72.9 & 77.2 & 115.5 & 98.8 \\ %
10 & 8.9 & 8.2 & 70.1 & 71.8 & 70.0 & 78.7 & 75.2 & 98.7 & 95.9 \\ %
30 & 10.4 & 6.7 & 65.9 & 69.4 & 67.5 & 72.5 & 73.8 & 77.2 & 82.8 \\ %
33 & 10.6 & 6.5 & 65.3 & 69.2 & 67.5 & 74.9 & 75.3 & 78.7 & 86.0 \\ %
100 & 15.4 & 1.4 & 62.6 & 62.6 & 73.7 & 73.7 & 74.8 & 52.1 & 71.5 \\ %
\bottomrule
\end{tabular}
\end{table}

\subsection{What changes when the archive mixes sources?}
\label{sec:res_shift}
Fitted on one provider, the probe's $m$ is badly miscalibrated on the other: errors of 33.3\% and 15.4\% against a mean $m$ of 3.9\% and 1.4\% (\cref{tab:shift}, 100\% foreign). %
With 10 to 30\% foreign slides, SRS-E2 loses a growing share of its gain, from 72.6 to 62.9 (Radboud-fitted) and from 73.3 to 65.9 (Karolinska-fitted). %
The benefit of stratifying depends on the recorded source. At $n=60$, source-only strata are 1.12 to 1.19 times as efficient as SRS (Karolinska-fitted 1.03 to 1.06), confidence strata that ignore the source 1.00 to 1.03; adding source to confidence strata gives 1.17 to 1.22 (1.08 to 1.13), and adding confidence to source strata 1.01 to 1.06 (1.05 to 1.10). %
Of the variance of the residual $\ell-m$, the between-source share is 0.11 to 0.16 against 0.05 to 0.07 for confidence within source (Radboud-fitted); for the Karolinska-fitted model the two are similar (0.03 to 0.05 and 0.03 to 0.07), and 76 to 95\% stays within confidence-within-source strata. %
When the whole archive is foreign, so that the source cannot help, confidence strata alone recover 1.19 to 1.20 over SRS; this is a separate confidence benefit from the mixture result. %
Scanner mixtures within Karolinska change precision little in either direction; at 30\% foreign one of them makes confidence-within-source strata less efficient than source-only (0.95, interval below 1). %
FM strata stay equivalent to score+site in 67 of 72 provider-mixture rows (5 unresolved on the lower side, about 0.90) and in 72 of 72 scanner-mixture rows, none superior or inferior ($t$ intervals over 5 mixtures); the fixed comparator of \cref{tab:shift} is at 0.92 to 1.07 of score+site with intervals on both sides of 1. %
The variance ranking does not carry over to interval width: at $n=60$, the 15-stratum confidence-within-source design gives a wider mean KG interval than source-only strata in 21 of 24 archives and wider than SRS in 18, because its degrees of freedom are low. With proportional allocation, KG coverage on these archives (E1 and E2) is 0.952 to 0.989 at $n=60$ and 0.947 to 0.981 at $n=120$, with one-sided misses at most 0.030; under model-Neyman allocation it falls to 0.882 (Sec.~\ref{sec:s_shift}). %

\begin{table}[t]
\centering
\scriptsize
\setlength{\tabcolsep}{2.4pt} %
\caption{Certification and detection with 60 slides (PANDA, E2 strata and allocation as in \cref{tab:audit}). KG-E2: Korn-Graubard interval on E2 (no guarantee); HG: exact finite-population bound (hypergeometric inversion; with strata, per-stratum bounds combined by a union bound, error budget split by stratum size; guaranteed); CP-Kish: Clopper-Pearson on E1 with the Kish effective size (no guarantee for strata). (H): number of strata. Miss: rate of true error above the one-sided 95\% upper bound / below the lower bound (nominal 0.05 each). Width: median two-sided 95\% width (pt). Cert.: probability that the upper bound lies below $R+5$\,pt when nothing fails. Pow.: probability that the lower bound exceeds $R_0$ after a +10\,pt injected failure (F1 to F3), $R_0=R$ or the development error (dev). HG miss, Cert.\ and Pow.\ ($R_0=R$) are exact; other cells, including Pow.\ ($R_0=$ dev), 5{,}000 draws.} %
\label{tab:cert}
\begin{tabular}{@{}llrrrrr@{}}
\toprule
 & & & & & \multicolumn{2}{c}{Pow., $R_0=$} \\ \cmidrule(l){6-7} %
Design (H) & Bound & Miss & Width & Cert. & $R$ & dev \\ %
\midrule
\multicolumn{7}{@{}l}{\emph{PANDA probe, $R=7.83\%$}} \\ %
SRS & KG-E2 & .012/.039 & 13.3 & 0.29 & 0.78 & 0.81 \\ %
SRS & HG & .044/.041 & 15.4 & 0.30 & 0.77 & 0.77 \\ %
Provider (2) & HG & .000/.003 & 23.2 & 0.01 & 0.49 & 0.57 \\ %
S+S (15) & KG-E2 & .004/.036 & 15.2 & 0.16 & 0.77 & 0.79 \\ %
S+S (15) & HG & .000/.000 & 81.3 & 0.00 & 0.00 & 0.00 \\ %
Floor rule (15) & KG-E2 & .018/.034 & 11.3 & 0.42 & 0.79 & 0.82 \\ %
Floor rule (15) & CP-Kish & .002/.005 & 16.0 & 0.10 & 0.73 & 0.76 \\ %
\multicolumn{7}{@{}l}{\emph{PANDA ABMIL, $R=5.00\%$}} \\ %
SRS & KG-E2 & .035/.033 & 11.4 & 0.32 & 0.84 & 0.83 \\ %
SRS & HG & .044/.028 & 12.7 & 0.41 & 0.82 & 0.82 \\ %
Provider (2) & HG & .000/.005 & 20.3 & 0.00 & 0.67 & 0.65 \\ %
S+S (15) & KG-E2 & .019/.032 & 14.5 & 0.08 & 0.83 & 0.81 \\ %
S+S (15) & HG & .000/.000 & 80.5 & 0.00 & 0.00 & 0.00 \\ %
\bottomrule
\end{tabular}
\end{table}

\subsection{What can a small audit detect and certify?}
\label{sec:res_n}
\emph{Allocation.} Model-Neyman allocation raises Eq.\ $n$ at $n=60$ from 76.5 to 123.4 (probe) and from 72.9 to 120.3 (ABMIL) but lowers power against +10\,pt failures from 0.77 to 0.60 and from 0.83 to 0.71 (\cref{tab:audit}): confident failures (F4) are sampled at half the proportional rate (0.50 and 0.52), and size-adjusted power against them falls from 0.77 to 0.47 (\cref{fig:main}c). %
A floor of 3 labels per stratum restores F4 inclusion to 0.75 and keeps 48 to 83\% of the precision gain, but its largest F4 power loss, 0.042 for ABMIL at $n=60$, exceeds the 0.02 tolerance used to pick it; it is a tested trade, not a safeguard. Under gross provider shift model-Neyman falls below proportional allocation in 3 of 4 configurations (\cref{tab:shift}). %

\emph{Certification under random sampling.} The exact finite-population bound is usable with an SRS of 60 slides (\cref{tab:cert}). For the probe its interval is 15.4\,pt wide against 13.3 for KG-E2, it certifies an error below $R+5$\,pt with probability 0.30 (KG-E2 0.29), and it detects a +10\,pt failure with power 0.77 (0.78); for ABMIL the values are 12.7 against 11.4\,pt, 0.41 (0.32) and 0.82 (0.84). %
With the development error as $R_0$ instead of the true error (0.33\,pt below the probe's archive error, 0.16\,pt above ABMIL's), KG-E2 power and certification change by at most 0.04 in either direction in every design at $n=60$; the SRS bound's decisions do not change, but with provider strata its power moves from 0.49 to 0.57 (probe) and from 0.67 to 0.65 (ABMIL) (\cref{tab:cert}, Tab.~\ref{tab:s_devr0}). %

\emph{Certification with strata.} Under the stratified designs the guaranteed bound is too wide to use: with the score+site strata (15 at $n=60$) it is about 81\,pt wide, certifies with probability 0 and detects with probability below 0.003 at every $n$ from 30 to 240, and even two provider strata widen it to 20 to 23\,pt and lower detection power (probe 0.49 against 0.77, ABMIL 0.67 against 0.82). Changing how the error budget is split across strata does not help, and we did not try a tighter valid stratified bound. The strata that help point estimation do not help certification with this bound. %

\emph{Interval stress tests.} On PANDA populations thinned to 1 to 3\% error, the worst-case coverage of KG-E2 at $n=60$ was 0.775 to 0.854 under SRS and proportional confidence strata (probe and ABMIL), the truth lying above the interval. The candidate rules were fixed before they were tested on TCGA, cross-fitted CAMELYON16 and the CAMELYON16 locked models (10{,}000 draws per cell at $n=60$; Tab.~\ref{tab:s_stress}). A cell has an upper-bound violation when the true error lies above the one-sided 95\% upper bound in more than $0.05+2$ MC SE of draws, which can produce false certification, and a lower-bound violation when it lies below the lower bound that often, which is conservative for acceptance but can produce false alarms when the lower bound is used for detection. %
The HG bound had no observed or exact nominal coverage violation (largest exact upper-bound miss 0.048). CP-Kish had no upper-bound violation in 15{,}759 cells but 14 lower-bound violations at $n=30$ with allocation by $m$; it has no guarantee. A guard derived from the PANDA stress test (the E1 interval when no error is sampled) had upper-bound violations in 46 of 303 SRS cells at $n=60$ on cross-fitted CAMELYON16 (worst 0.086) and lower-bound violations in 175, so we do not recommend it. KG-E2 had violations of both bounds in multiple tested low-error settings, in every archive group. %
The failure also appears without constructed populations: on the unmodified archives of the three locked UNI models (error 1.6 to 2.3\%), the true error lies above the one-sided KG-E2 bound in 0.107 to 0.149 of SRS samples of 60 slides, two to three times the nominal 0.05 (below the lower bound in 0.000 to 0.012), and outside the HG bounds in none. Every model's test error exceeds its development error, so any certification against the development error is false; KG-E2 gives one in up to 17\% of audits at $n=60$ (any design), HG in none at $n\le60$. %

\emph{False-negative rate.} The probe misses 107 of 1{,}544 positive slides (FNR 6.93\%); a random 60-slide sample holds on average 2.9 of these false negatives (none in 5\% of samples), its median SRS-E2 FNR interval is 14.8\,pt wide, and a median width of 10\,pt needs about 117 slides (Sec.~\ref{sec:s_fnr}). %

\emph{A pen-marked subgroup.} Pen-marked slides (471 of 472 from Radboud, 93\% positive) have a false-positive rate of 39\% (12 of 31; 95\% interval 22 to 58\%) against 11.2\% (17 of 152) for clean Radboud archive slides and 9.9\% for the whole clean archive, but an error of 4.4\%, so adding all 472 lowers the archive error by 0.59\,pt. %
The observed difference from clean Radboud archive slides is $+27.5$\,pt [10.1, 45.6] unmatched and [10.1, 45.7] standardized for grade, $+25.9$ [6.1, 44.0] also matched on confidence and $+20.7$ [$-0.7$, 40.0] with nearest-neighbour matching; matching does not establish that pen marks cause it, and pen marks may themselves move confidence. An increase test for overall error does not target this failure: adding the pen-marked slides lowers overall error while raising the false-positive rate. They raise the archive false-positive rate by 1.26\,pt, and a one-sided test of that rate (one-sided Korn-Graubard lower bound of the ratio estimator above the rate without pen slides) has low power under the tested designs and budgets: it rejects in 0.04 to 0.11 of samples of 60 to 240 slides (0.03 to 0.06 without the pen slides). %

\clearpage
\section{Reproducibility details}
\label{sec:s_repro}
\paragraph{PANDA exclusion chain.}\label{sec:s_excl}
10{,}616 public slides; 10{,}604 after removing 12 without features or with fewer than 16 tiles; 9{,}947 after removing 657 slides on the community list (667 reason rows: 475 pen marks, 84 ISUP${}>0$ without cancer, 99 without mask, 9 blank; 10 slides carry two reasons); 9{,}921 after a mask-based label audit (26 removed, 9 relabelled); 175 slides moved so that no group of slides with raw Virchow2 slide-mean cosine above 0.99 spans splits; archive 2{,}221 (847 validation, 874 test, 500 Karolinska slides set aside). %
303 archive slides have a development slide above cosine 0.98; removing them leaves $R$ at 7.77\% (from 7.83\%) and SRS-E2 Eq.\ $n$ at 74.3 (from 76.7, MC) at $n=60$. %

\paragraph{Models.}
PANDA ABMIL: at most 256 UNI2-h tiles per slide (mean 246), Linear(1536,128), ReLU, dropout 0.25, gated attention 128, linear head; Adam, learning rate $10^{-4}$, weight decay $10^{-4}$, gradient clip 1.0, one slide per step, 20 epochs, last epoch; development out-of-fold error 0.0516, AUROC 0.974; archive mean $m$ 0.057 against error 0.050. %
CAMELYON16 locked ABMIL: recipe of our CAMELYON16 training benchmark (hidden 128, dropout 0.25, Adam $10^{-4}$, weight decay $10^{-4}$, 50 epochs, last epoch, all tiles of each slide), UNI v1 (1024-d) or Virchow2 (1280-d) tile features; each model's 129 test probabilities are bit-identical to the benchmark run with the same seed. %

\paragraph{Foundation models.}
The 13 FMs are UNI, UNI2-h, CONCH, Virchow2, Prov-GigaPath, Phikon, Phikon-v2, H-optimus-0, H-optimus-1, Hibou-L, Midnight, KEEP and Lunit-DINO, each on the same at most 256 tiles per slide ($224^2$ pixels, 0.5\,$\mu$m/pixel), slide mean, PCA-64. %

\paragraph{Implementation details.}\label{sec:s_dev}\label{sec:s_plan} %
ABMIL strata from H-optimus-1 and UNI2-h use a PCA fitted on 2{,}000 development slides; Virchow2 strata use the main PCA on 7{,}700. %
F2 is the largest $k$-means(8) cluster of each strata embedding's own development geometry. %
For the subset outside the validation split, strata, failure groups and injections were rebuilt on its 1{,}374 slides, with $R_0$ the subset error. %
Exact-variance intervals over $k$-means and training seeds for ABMIL are an added analysis. %
E2 variants without a development set were run for SRS and score+site with failures F1 to F3 only. %
TCGA: $k$-means seeds 1 to 4 reuse the seed-0 draws; site strata are label strata; sites below 3\% of the archive are pooled. %
Training benchmark: Holm with a paired $t$ test, one family per metric and budget; budgets 400 and 800 were not run with the fixed learner; the ProbCover radius comes from a label-free purity rule. %
The CAMELYON16 locked-model audit did not run the HG-m split; the mixture contrasts average over $k$-means seeds by the geometric mean; the fixed FM comparator of Tab.~\ref{tab:shift} was chosen after the per-FM values were known. %

\section{Strata construction}
\label{sec:s_strata}
The target number of strata is $H^{*}=\lfloor n/4\rfloor$. Strata smaller than $\lceil 2N/n\rceil$ slides are merged into the stratum with the nearest centroid; labels are allocated proportionally by largest remainder with $n_h\ge2$. %
Score+site uses $H^{*}$ equal-count confidence bins within sites, with bins per site proportional to site size. Score+site+FM takes $\mathrm{round}(H^{*}/2)$ score+site cells and splits each by 2-means on $z$; a split that leaves a part below the minimum size is undone. %
The four controls split the same parent cells at random, by 2-means on row-permuted $z$, by 2-means on i.i.d.\ Gaussian 64-d vectors, or at the confidence median. %

\section{Estimators, exact variance and the KG interval}
\label{sec:s_kg}
For a fixed partition and allocation, E1 and E2 are design-unbiased and $\mathrm{Var}(\hat R)=\sum_h W_h^2(1-n_h/N_h)S_h^2/n_h$, with $S_h^2$ the finite-population variance (divisor $N_h-1$) of $u=\ell$ (E1) or $u=\ell-m$ (E2). The exact equivalent SRS budget is $n_{\mathrm{eq}}=Np(1-p)/\{(N-1)\mathrm{Var}+p(1-p)\}$ with $p=R$. %
Seed-0 partitions reproduce the Monte Carlo RMSE of 2{,}000 draws to at most $2.8\times10^{-10}$ in 264 rows when the original draw seeds are used. %
The KG interval sets $\hat V=\sum_h v_h$ with $v_h=W_h^2(1-n_h/N_h)s_h^2/n_h$, $\nu=\hat V^2/\sum_h v_h^2/(n_h-1)$ clipped to $[1,n-H]$, $n_{\mathrm{eff}}=\hat p(1-\hat p)/\hat V$, $n^{*}=n_{\mathrm{eff}}(t_{0.975,n-1}/t_{0.975,\nu})^2$ and $x=\hat p n^{*}$, and returns $[B_{0.025}(x,n^{*}-x+1),B_{0.975}(x+1,n^{*}-x)]$; if $\hat V=0$ or $\hat p\in\{0,1\}$, $n_{\mathrm{eff}}=n$. For E2 this is a heuristic extension. %

\section{The finite-population certification bound}
\label{sec:s_hg}
\paragraph{Definition.} With $K$ archive errors and $X$ errors in an SRS of $n$, $K_U(x)=\max\{K:P(X\le x\mid N,K,n)>\alpha\}$ and $K_L(x)=\min\{K:P(X\ge x\mid N,K,n)>\alpha\}$; $U=K_U/N$, $L=K_L/N$. For stratified SRS with allocation fixed before labelling, per-stratum bounds at $\alpha_h$, $\sum_h\alpha_h=\alpha$, give $U=\sum_hK_{hU}/N$ and $L=\sum_hK_{hL}/N$; censused strata are exact with $\alpha_h=0$. Since $R>U$ requires $K_h>K_{hU}$ for some stratum, $P(R>U)\le\sum_h\alpha_h=\alpha$ for every error configuration. The primary split is $\alpha_h\propto W_h$ (HG-W); equal splits (HG-eq) and splits proportional to $W_h\{\bar m_h(1-\bar m_h)/n_h\}^{1/2}$ (HG-m) are sensitivity analyses. All three were fixed before any archive evaluation. %
\paragraph{Verification.} Bound tables equal exact integer inversion for every $N\le40$ and every $n$ at four levels (3{,}276 cells; 27 exact ties resolved toward the wider bound) and sit on the inversion boundary at the archive sizes (3{,}632 values); exact SRS coverage over every $K$ for $N$ from 10 to 300 never falls below nominal (132 cells); literal enumeration of every labelling and sample ($2^{12}$ to $2^{14}$ labellings, 36 cells) and exact coverage over every error-count vector for 8 stratified designs (48 cells) leave slack of at least 0.0046 and 0.0165. %
On PANDA the KG cells of this grid reproduce a separately computed KG grid exactly (160 rows, largest difference $1.1\times10^{-16}$), and exact HG values agree with the Monte Carlo grid within MC error. %
\paragraph{PANDA results beyond Tab.~\ref{tab:cert}.} At $n=120$ and 240 the SRS bound certifies an error below $R+5$\,pt with probability 0.53 and 0.83 (KG-E2 0.61 and 0.91) and detects +10\,pt with power 0.96 and 1.00; at $n=30$ it certifies only when the sample holds no error (probe 0.085, ABMIL 0.21). With score+site at $n/10$ (6 strata) HG-W is 47 to 50\,pt wide. For the probe, CP-Kish and KG-E1 make the same decisions as the SRS bound at $n=60$; for ABMIL they certify less often (0.19 against 0.42), because Clopper-Pearson is binomial while the hypergeometric bound uses the finite archive. %

\begin{table}[t]
\centering
\scriptsize
\setlength{\tabcolsep}{2.2pt} %
\caption{Development-error acceptance limit beside the oracle: $R_0=R$ / development error with the archive as is / archive moved to the development error (probe: 7 errors relabelled correct; ABMIL: 4 correct slides relabelled errors; 5 seeds). Power after a +10\,pt injected failure; certification at $R_0+5$\,pt; false alarm with no failure. 5{,}000 draws. The development error is a fixed comparator, not a clinically established acceptance threshold.} %
\label{tab:s_devr0}
\begin{tabular}{@{}lllllll@{}}
\toprule
Model & Design & $n$ & Bound & Power & Certify & False alarm \\ %
\midrule
Probe & SRS & 60 & KG-E2 & 0.78/0.81/0.79 & 0.29/0.25/0.27 & 0.04/0.05/0.04 \\ %
Probe & SRS & 60 & HG & 0.77/0.77/0.75 & 0.30/0.30/0.33 & 0.04/0.04/0.03 \\ %
Probe & S+S & 60 & KG-E2 & 0.77/0.79/0.77 & 0.16/0.13/0.15 & 0.04/0.05/0.04 \\ %
Probe & MN+3 & 60 & KG-E2 & 0.78/0.81/0.78 & 0.43/0.39/0.42 & 0.03/0.04/0.03 \\ %
Probe & SRS & 120 & KG-E2 & 0.97/0.98/0.97 & 0.60/0.55/0.60 & 0.04/0.06/0.04 \\ %
Probe & SRS & 120 & HG & 0.96/0.96/0.95 & 0.52/0.39/0.44 & 0.05/0.05/0.03 \\ %
ABMIL & SRS & 60 & KG-E2 & 0.84/0.83/0.84 & 0.32/0.34/0.31 & 0.03/0.03/0.03 \\ %
ABMIL & SRS & 60 & HG & 0.82/0.82/0.83 & 0.41/0.41/0.39 & 0.03/0.03/0.03 \\ %
ABMIL & SRS & 120 & KG-E2 & 0.98/0.98/0.98 & 0.71/0.73/0.69 & 0.04/0.03/0.04 \\ %
ABMIL & SRS & 120 & HG & 0.98/0.98/0.98 & 0.60/0.60/0.57 & 0.03/0.03/0.04 \\ %
\bottomrule
\end{tabular}
\end{table}

\section{Planned equivalence test: all rows, margins and interval variants}
\label{sec:s_tost}
Counts over 208 probe FM rows (13 FMs $\times$ two designs $\times$ E1/E2 $\times$ $n\in\{60,120\}$ $\times$ two PCA fits): 145 equivalent, 52 inferior (all FM-only with E1, which drops the confidence information, as SRS-E1 does at 0.80), 11 inconclusive, 0 superior; intervals above 1 in 3 rows against 10.4 expected by chance if every true value were 1. %
Primary rows: intervals lie entirely below 1 in 2 (score+site+FM) and 3 (FM) rows and above 1 in 1 and 0. Secondary rows (PCA fitted on the archive): score+site+FM 25 equivalent and 1 inconclusive (H-optimus-1 at $n=60$, 1.10 [1.06, 1.15]; exact 1.080), FM 26 of 26. The mean FM effect over noise strata is 1.010 [0.992, 1.029] at $n=60$ and 0.998 [0.990, 1.006] at $n=120$. %
\paragraph{Archive bootstrap.} Over 1{,}000 bootstrap archives, all 28 probe E2 FM rows stay equivalent at $n=60$ with percentile intervals; basic intervals leave Prov-GigaPath and H-optimus-1 score+site+FM inconclusive on the upper side and put 5 intervals below and 4 above 1. The six ABMIL E2 FM rows stay equivalent (basic: 2 below, 1 above). %
\paragraph{Exact variances for ABMIL (added analysis).} Every ABMIL E2 FM row is equivalent for each of the five training seeds on both archives (60 of 60 each); pooled over seeds, 4 of 12 full-archive intervals lie below 1 (by 0.7 to 2.3\%), none above; outside validation 1 and 1. FM strata with E1 are inferior or inconclusive (0.81 to 0.91). With the planned interval, intervals lie below 1 in 1 and 2 rows and above 1 in 2 and 4 (full, outside validation, seeds 0 to 4). %
\paragraph{Other margins.} At $[0.8,1.25]$ every E2 FM row is equivalent under every interval type. At $[0.95,1.05]$ exact intervals stay equivalent (probe 102 of 108, 2 superior at 1.05 and 1.08; ABMIL 116 of 120), while the planned intervals, about $\pm4.5\%$ wide, mostly become inconclusive (17 of 56 and 20 of 120 equivalent). No E2 FM row is inferior at any margin. %

\begin{table}[t]
\centering
\scriptsize
\setlength{\tabcolsep}{1.2pt} %
\caption{Relative efficiency $\mathrm{MSE}(\text{score+site})/\mathrm{MSE}(\text{design})$ of FM strata, E2, planned equivalence test (90\% interval, bootstrap over 5 $k$-means seeds $\times$ 2{,}000 draws, margin $[0.9,1.1]$, set after the first PANDA estimates); $^{\circ}$inconclusive, otherwise equivalent. Probe (strata PCA on 2{,}000 slides): 25 and 25 of 26 equivalent, superior 0, inferior 0, below / above 1: 2 / 1 and 3 / 0. ABMIL (seed 0): 12 of 12 FM rows equivalent on the full archive, 11 of 12 outside the validation split, superior 0, inferior 0.} %
\label{tab:equiv}
\begin{tabular}{@{}lllll@{}}
\toprule
 & \multicolumn{3}{c}{Linear probe} & ABMIL \\ \cmidrule(lr){2-4}\cmidrule(l){5-5} %
Strata from & S+S+FM, 60 & S+S+FM, 120 & FM, 60 & S+S+FM, 60 \\ %
\midrule
Virchow2 & 1.00 (.96, 1.03) & 1.00 (.96, 1.04) & 0.98 (.95, 1.02) & 0.98 (.94, 1.02) \\ %
UNI2-h & 0.96 (.92, 1.00) & 0.97 (.94, 1.01) & 1.02 (.98, 1.06) & 0.97 (.93, 1.01) \\ %
UNI & 0.97 (.93, 1.02) & 1.00 (.96, 1.04) & 1.00 (.96, 1.04) & -- \\ %
Prov-GigaPath & 1.07 (1.03, 1.12)$^{\circ}$ & 1.00 (.96, 1.04) & 1.00 (.97, 1.05) & -- \\ %
Midnight & 0.97 (.93, 1.02) & 0.97 (.94, 1.00) & 1.00 (.95, 1.04) & -- \\ %
Phikon-v2 & 0.98 (.94, 1.01) & 0.97 (.93, 1.00) & 0.98 (.94, 1.02) & -- \\ %
Phikon & 1.00 (.96, 1.04) & 0.96 (.92, 1.00) & 0.99 (.94, 1.03) & -- \\ %
Hibou-L & 1.01 (.98, 1.06) & 0.99 (.95, 1.03) & 1.02 (.98, 1.07) & -- \\ %
CONCH & 0.98 (.94, 1.01) & 0.96 (.92, .99) & 1.00 (.96, 1.05) & -- \\ %
KEEP & 1.01 (.98, 1.05) & 1.02 (.98, 1.06) & 0.99 (.95, 1.03) & -- \\ %
Lunit-DINO & 0.99 (.94, 1.04) & 0.96 (.92, 1.00) & 1.00 (.96, 1.05) & -- \\ %
H-optimus-0 & 1.00 (.96, 1.04) & 0.97 (.93, 1.03) & 0.98 (.93, 1.02) & -- \\ %
H-optimus-1 & 1.03 (.99, 1.08) & 1.02 (.98, 1.06) & 1.00 (.95, 1.05) & 1.03 (.99, 1.07) \\ %
\midrule
Noise vectors & 0.99 (.96, 1.03) & 0.99 (.95, 1.03) & 1.02 (.98, 1.06) & -- \\ %
Random halves & 0.97 (.93, 1.01) & 0.98 (.94, 1.02) & -- & 0.99 (.96, 1.03) \\ %
Permuted V2 & 1.02 (.97, 1.07) & 0.98 (.94, 1.02) & -- & 1.01 (.95, 1.06) \\ %
Conf. median & 1.05 (1.01, 1.09) & 0.97 (.93, 1.01) & -- & 1.04 (1.00, 1.08) \\ %
\bottomrule
\end{tabular}
\end{table}

\section{ABMIL audit details and the planned 13-FM ablation} %
\label{sec:s_abmil}
Full archive, E2, $n=60$, Eq.\ $n$ of score+site+FM with Virchow2, H-optimus-1 and UNI2-h strata: 68.5, 71.9 and 70.0 (score+site 75.0); FM: 73.3, 73.3, 70.6 (2{,}000 draws, single partition). Outside the validation split (1{,}374 slides, error 0.0546): score+site+FM 72.9, 71.5, 71.4 against 71.3. Power at +10\,pt, mean F1 to F3, $n=60$: 0.77 to 0.85 for every non-oracle probability design and strata embedding on both archives. %
The analysis plan named the 12 other FMs as an ablation. It was run with single-partition 2{,}000-draw 95\% intervals, and \cref{tab:s_abmil13} reports it with that method: with the 2{,}000-slide PCA, no FM row has its interval above 1, and the 32 rows below 1 are all E1 (26 FM-only, 6 score+site+FM); E2 rows lie at 0.92 to 1.05. With 2{,}000 draws these intervals resolve MSE differences of about 10\%; the ablation detected no FM gain statistically under this analysis, which neither excludes gains of that size nor establishes equivalence. %

\begin{table}[t]
\centering
\scriptsize
\setlength{\tabcolsep}{3pt} %
\caption{Planned 13-FM ablation for the ABMIL audit model (training seed 0, named in the analysis plan): relative efficiency MSE(score+site)/MSE(design), single $k$-means partition, 2{,}000 draws, 95\% bootstrap interval (not the planned TOST interval). 13 FMs $\times$ $n\in\{60,120\}$ per row. Above / Below: rows whose interval lies entirely above / below 1. PCA fit: strata PCA fitted on 2{,}000 development slides or on the archive.} %
\label{tab:s_abmil13}
\begin{tabular}{@{}lllrrrl@{}}
\toprule
PCA fit & Design & Est. & Rows & Above & Below & RE range \\ %
\midrule
2{,}000 dev. & FM & E1 & 26 & 0 & 26 & 0.795 to 0.889 \\ %
2{,}000 dev. & FM & E2 & 26 & 0 & 0 & 0.922 to 1.028 \\ %
2{,}000 dev. & S+S+FM & E1 & 26 & 0 & 6 & 0.884 to 1.012 \\ %
2{,}000 dev. & S+S+FM & E2 & 26 & 0 & 0 & 0.920 to 1.049 \\ %
archive & FM & E1 & 26 & 0 & 26 & 0.760 to 0.900 \\ %
archive & FM & E2 & 26 & 0 & 2 & 0.881 to 1.019 \\ %
archive & S+S+FM & E1 & 26 & 0 & 9 & 0.856 to 1.011 \\ %
archive & S+S+FM & E2 & 26 & 0 & 4 & 0.896 to 1.043 \\ %
\bottomrule
\end{tabular}
\end{table}

\section{Residual-targeted strata and FM error predictors}
\label{sec:s_resid}
Over the probe and five ABMIL seeds, residual-targeted E2 rows have 90\% intervals above 1 in 4 rows (1.04 to 1.06) and below 1 in 9; designs on the ABMIL attention-pooled vector give 70 of 72 equivalent; with E1, all 40 inferior rows are site-level residual strata. %
FM error predictor: a logistic model of error on margin $|\mathrm{logit}\,p|$, logit, site and a PCA-16 of $z$, fitted on development predictions only, changes the development log-loss of the probe's error model by $-0.0008$ [$-0.0025$, $+0.0010$]; in the audit its relative efficiency is 0.97 to 1.02 (8 of 26 intervals below 1, 1 above; boosting 0.93 to 1.01, 15 below, none above). For ABMIL it is worse: 0.93 to 1.00, 13 of 14 intervals below 1 (boosting 14 of 14), none above. %
Within score+site cells, $k$-means splits of any FM at $K\in\{8,15,30\}$ explain at most 1.9\% of the variance of $\ell-m$ beyond a permutation null, about a relative efficiency of 1.02 in a large-stratum approximation; this is not a bound on arbitrary partitions. %

\section{Stratum granularity}
\label{sec:s_gran}
\begin{table*}[t]
\centering
\scriptsize
\setlength{\tabcolsep}{3pt} %
\caption{Stratum granularity at $n=60$ on the in-distribution PANDA archive (no design selected). Source: provider (only 2 exist); Conf: equal-count confidence strata; C-in-S: confidence strata within provider. Eq.\ $n$ exact; KG width (pt), mean Satterthwaite df (5th percentile) and two-sided coverage from 4{,}000 draws. ABMIL: range over training seeds 0 to 4.} %
\label{tab:s_gran}
\begin{tabular}{@{}lrrrrrrll@{}}
\toprule
 & & \multicolumn{5}{c}{Linear probe} & \multicolumn{2}{c}{ABMIL, E2} \\ \cmidrule(lr){3-7}\cmidrule(l){8-9} %
Design & $H$ & E1 Eq.\ $n$ & E2 Eq.\ $n$ & E2 width & df (5\%) & Cov. & Eq.\ $n$ & Width \\ %
\midrule
SRS & 1 & 60.0 & 75.7 & 13.2 & 59.0 (59.0) & .975 & 68.4 to 73.1 & 11.5 to 12.0 \\ %
Source & 2 & 60.0 & 75.7 & 13.3 & 51.0 (39.7) & .973 & 68.3 to 73.0 & 11.6 to 12.1 \\ %
Conf & 4 & 70.3 & 75.6 & 13.8 & 20.3 (14.1) & .976 & 68.3 to 73.0 & 12.0 to 12.6 \\ %
C-in-S & 4 & 67.7 & 77.8 & 13.4 & 25.8 (14.0) & .974 & 69.8 to 75.1 & 11.6 to 12.2 \\ %
Conf & 8 & 76.7 & 78.9 & 13.8 & 15.7 (7.2) & .977 & 71.2 to 76.7 & 12.3 to 12.9 \\ %
C-in-S & 8 & 72.2 & 76.6 & 14.0 & 15.5 (7.8) & .977 & 68.9 to 74.1 & 12.5 to 13.0 \\ %
Conf & 15 & 75.2 & 75.5 & 15.3 & 9.4 (3.2) & .980 & 68.1 to 73.0 & 14.7 to 15.2 \\ %
C-in-S & 15 & 74.9 & 76.5 & 15.2 & 9.3 (3.7) & .979 & 68.0 to 72.9 & 14.5 to 14.9 \\ %
\bottomrule
\end{tabular}
\end{table*}

With E2, Eq.\ $n$ moves little with granularity; with E1, confidence strata with 8 or more strata reach 66 to 77 against 60. At 15 strata the Satterthwaite degrees of freedom average 7 to 9.5 with a 5th percentile near 3, so the interval widens although the variance falls. The largest lower-side miss is SRS-E2 on ABMIL (0.032, above the nominal 0.025). No design was selected using archive labels. %

\section{Provider shift details}
\label{sec:s_shift}
\paragraph{Gross shift.} FM clusters explain 4 to 22\% of the variance of $\ell-m$ beyond a permutation null (at most 0.6\% in distribution), but within score+site cells only $-0.5$ to $+5.3\%$. Over 144 FM rows (4 configurations, E1 and E2, $n\in\{30,60,120\}$), 83 are equivalent, 47 inconclusive, 14 inferior (8 at $n=30$, 6 FM-E1 rows at $n\ge60$) and none superior; 95\% intervals lie above 1 in 2 rows and below 1 in 65. Signed-probability strata gain where the shift is class-dependent (Karolinska to Radboud: 1.14 at $n=60$, 1.19 [1.14, 1.24] at $n=120$). FM-assisted $m$ changes Eq.\ $n$ by $+0.4$ to $+9\%$ (Radboud development) and $-4.5$ to $+1.5\%$ (Karolinska). %
\paragraph{Mixtures.} With E1, confidence strata carry the gain over SRS (1.08 to 1.24) and source adds to it. Of the 72 E2 contrast rows at $n=60$, 50 intervals lie above 1 and 9 below 1. FM rows with E1: provider 38 equivalent, 9 inconclusive, 25 inferior; scanner 39, 4, 29. The scanner split is read from slide resolution (0.452 against 0.503\,$\mu$m/pixel) and is confounded with grade (48\% against 90\% ISUP${}>0$). Model-Neyman coverage falls to 0.882 with 30\% foreign slides (truth above the interval in up to 10\% of draws); the floor rule keeps at least 0.961. %

\begin{table*}[t]
\centering
\scriptsize
\setlength{\tabcolsep}{4pt} %
\caption{Provider shift, every FM design (supplement to Tab.~\ref{tab:shift}): exact Eq.\ $n$ at $n=60$, E2, mean over $k$-means seeds 0 to 4 (and over 5 mixtures at 10 and 30\% foreign). S+S: score+site; FM[$\cdot$]: $k$-means strata; S+S+FM[$\cdot$]: score+site cells split by 2-means; V2: Virchow2, H1: H-optimus-1, U2: UNI2-h; P+S: signed-probability strata within provider. The main table uses S+S+FM[V2] as a fixed comparator.} %
\label{tab:s_shift_fm}
\begin{tabular}{@{}rrrrrrrrrr@{}}
\toprule
Foreign & SRS & S+S & FM[V2] & FM[H1] & FM[U2] & S+S+FM[V2] & S+S+FM[H1] & S+S+FM[U2] & P+S \\ %
\midrule
\multicolumn{10}{@{}l}{\emph{Probe and $m$ fitted on Radboud}} \\ %
0 & 72.6 & 73.7 & 71.9 & 73.8 & 72.0 & 68.4 & 73.1 & 75.3 & 73.7 \\ %
10 & 66.4 & 78.0 & 71.0 & 73.2 & 73.8 & 75.1 & 72.0 & 73.0 & 77.5 \\ %
30 & 62.9 & 74.7 & 76.8 & 75.7 & 77.4 & 78.7 & 76.7 & 78.0 & 74.8 \\ %
67 & 61.1 & 79.0 & 75.9 & 73.2 & 76.1 & 79.1 & 76.3 & 76.3 & 79.3 \\ %
100 & 61.8 & 72.7 & 72.9 & 67.8 & 71.8 & 74.7 & 70.9 & 72.7 & 74.5 \\ %
\multicolumn{10}{@{}l}{\emph{Probe and $m$ fitted on Karolinska}} \\ %
0 & 73.3 & 72.9 & 73.0 & 73.5 & 72.7 & 77.2 & 75.9 & 73.1 & 73.5 \\ %
10 & 70.1 & 78.7 & 70.9 & 71.2 & 71.3 & 75.2 & 71.1 & 73.2 & 73.7 \\ %
30 & 65.9 & 72.5 & 70.1 & 72.4 & 71.5 & 73.8 & 73.4 & 73.7 & 72.8 \\ %
33 & 65.3 & 74.9 & 69.8 & 71.6 & 71.9 & 75.3 & 75.5 & 75.0 & 78.5 \\ %
100 & 62.6 & 73.7 & 68.7 & 69.6 & 70.2 & 74.8 & 74.5 & 70.2 & 84.5 \\ %
\bottomrule
\end{tabular}
\end{table*}

\section{Allocation frontier}
\label{sec:s_frontier}
Inclusion ratio of injected F4 slides under model-Neyman at $n=30,60,120,240$: 0.56, 0.50, 0.50, 0.50 (probe) and 0.58, 0.52, 0.52, 0.52 (ABMIL); F2 and F5 gain inclusion (1.27 to 1.31 and 1.77 to 1.94 for the probe). Every design shifts the estimate by 9.8 to 10.2 points; under F1 the standard error grows to 2.08 against 1.54 times its no-failure value. The floor rule keeps 53 to 70\% of the precision gain on the probe (where it was picked) and 48 to 83\% on ABMIL at $n\in\{60,120\}$; its largest F4 power loss is 0.042 (interval to 0.055) for $\lambda=0.5$ on ABMIL at $n=60$ ($\lambda=1$: 0.018). Under gross shift model-Neyman reaches 47 to 55 (proportional 73 to 79), power at +10\,pt 0.19 to 0.44, and coverage 0.66 at $n=30$ in Karolinska to Radboud; the floor rule keeps 65 to 86 and power 0.38 to 0.72. %

\section{Interval stress tests and sample sizes}
\label{sec:s_stress}
\paragraph{PANDA (the motivating populations).} At $n=30$, KG-E2 with proportional allocation covers 0.924 to 0.931 for ABMIL (truth above the interval in 5.8 to 6.4\%, below in 0.9 to 1.6\%). On populations thinned to 1 to 3\% error with $m$ recalibrated or saturated, the worst-case coverage of KG-E2 at $n=60$ is 0.775 (probe, confidence strata) to 0.854 (probe, SRS), with 0.808 for ABMIL under SRS; a guard that reports the E1 interval when no error is sampled, added after seeing this, restored at least 0.946 there for proportional designs, and under allocation by $m$ KG failed with E1 and E2 while CP-Kish covered in all 1{,}728 rows. \Cref{tab:s_stress} shows that the guard does not carry over to archives not used to build it. %
\paragraph{Archives not used to construct the interval rules.} Populations thin the TCGA, cross-fitted CAMELYON16 and CAMELYON16 locked-model archives to 5, 3, 2 and 1\% error uniformly, by confidence, or concentrated in one source, with injected confident errors, under development, recalibrated or saturated $m$; 2{,}970 tasks. 35 thinning populations were infeasible on the locked-model archive (more errors than exist) and skipped; that archive has no source variable, so its source scenarios reduce to uniform thinning. %

\begin{table*}[t]
\centering
\scriptsize
\setlength{\tabcolsep}{4pt} %
\caption{Stress test of the interval rules (rules fixed before any archive run) on TCGA NSCLC, cross-fitted CAMELYON16 and the three CAMELYON16 locked UNI ABMIL models. Cells with an upper-bound violation (true error above the one-sided 95\% upper bound in more than $0.05+2$ MC SE of draws; can give false certification) / a lower-bound violation (true error below the lower bound as often; can give false detection alarms), at $n=30, 60, 120$, out of 990 (SRS), 2283 (proportional strata) and 1980 (allocation by $m$) cells per $n$. Worst: largest upper-bound miss in any cell ($^{e}$exact). Cells share archives and $m$ variants and are not independent replications.} %
\label{tab:s_stress}
\begin{tabular}{@{}llllr@{}}
\toprule
Rule & SRS & Proportional strata & Allocation by $m$ & Worst \\ %
\midrule
HG & 0/0, 0/0, 0/0 & 0/0, 0/0, 0/0 & 0/0, 0/0, 0/0 & .048$^{e}$ \\ %
CP-Kish & 0/0, 0/0, 0/0 & 0/0, 0/0, 0/0 & 0/14, 0/0, 0/0 & .043 \\ %
KG-E1 & 0/1, 0/0, 174/43 & 0/15, 0/0, 87/0 & 53/0, 206/0, 240/0 & .903 \\ %
KGG0 (PANDA-derived guard) & 0/161, 46/226, 167/212 & 0/140, 0/50, 225/70 & 52/15, 339/74, 182/0 & .903 \\ %
KG-E2 & 599/221, 562/226, 266/212 & 1458/334, 1246/66, 560/72 & 1248/61, 822/74, 275/0 & .903 \\ %
\bottomrule
\end{tabular}
\end{table*}

\paragraph{Sample sizes.} Power 0.8 needs about 63 slides at +10\,pt and 190 at +5\,pt (probe, SRS-E2, KG, $R_0=R$); with the development error as is, 166 at +5\,pt. With $R_0=R+2$\,pt, SRS-E2 certification stays below 0.8 up to $n=600$. Proportional designs miss mostly below the lower bound (0.033 to 0.039 at $n=60$; above the upper bound 0.004 to 0.012), model-Neyman above the upper bound (0.034). %

\begin{table}[t]
\centering
\scriptsize
\setlength{\tabcolsep}{2.0pt} %
\caption{What $n$ audited slides certify (PANDA probe, $R=7.83\%$, E2, 5{,}000 draws per cell). Width: median / mean 95\% KG width (pt). Miss: rate of true error above the one-sided 95\% upper bound / below the lower bound (nominal 0.05 each). Power: one-sided test after a +10\,pt failure, for an acceptance limit $R_0$ of $R$, $R+2$ or $R+5$\,pt, and after a +5\,pt failure at $R_0=R$. Certify: probability that the upper bound is below $R_0$ when nothing fails. S+S: score+site; MN: model-Neyman; MN+3: with a floor of 3.} %
\label{tab:samplesize}
\begin{tabular}{@{}lrrrrrrrrr@{}}
\toprule
 & & & & \multicolumn{4}{c}{Power, $R_0=$} & \multicolumn{2}{c}{Certify, $R_0=$} \\ \cmidrule(lr){5-8}\cmidrule(l){9-10} %
Design & $n$ & Width & Miss & $R$ & $R{+}2$ & $R{+}5$ & $+5$ & $R{+}2$ & $R{+}5$ \\ %
\midrule
SRS & 30 & 19.8/19.9 & .024/.032 & 0.50 & 0.34 & 0.16 & 0.21 & 0.06 & 0.12 \\ %
 & 60 & 13.3/13.2 & .012/.039 & 0.78 & 0.58 & 0.28 & 0.38 & 0.07 & 0.29 \\ %
 & 120 & 8.9/8.9 & .020/.043 & 0.97 & 0.86 & 0.49 & 0.62 & 0.15 & 0.60 \\ %
 & 240 & 6.0/6.0 & .030/.045 & 1.00 & 0.99 & 0.77 & 0.89 & 0.30 & 0.91 \\ %
S+S & 60 & 15.2/15.2 & .004/.036 & 0.77 & 0.57 & 0.27 & 0.35 & 0.01 & 0.16 \\ %
 & 120 & 9.5/9.4 & .019/.039 & 0.97 & 0.85 & 0.48 & 0.60 & 0.12 & 0.57 \\ %
MN & 60 & 9.6/12.5 & .034/.027 & 0.60 & 0.37 & 0.13 & 0.21 & 0.16 & 0.53 \\ %
 & 120 & 6.4/7.3 & .048/.028 & 0.95 & 0.77 & 0.35 & 0.52 & 0.30 & 0.79 \\ %
MN+3 & 60 & 11.4/11.8 & .031/.029 & 0.78 & 0.56 & 0.25 & 0.35 & 0.13 & 0.43 \\ %
 & 120 & 8.0/7.9 & .044/.032 & 0.97 & 0.86 & 0.47 & 0.64 & 0.21 & 0.70 \\ %
\bottomrule
\end{tabular}
\end{table}

\section{CAMELYON16} %
\label{sec:s_c16}
\paragraph{Locked-model audit.} The audit protocol was fixed before the models were trained. Strata: UNI and Virchow2 slide means (PCA-64 fitted on the 270 training slides) and the audited model's attention-pooled vector, with designs SRS, confidence strata (also signed and at $n/10$), FM and confidence+FM and their controls. With 2 or 3 errors, $P(\text{no error sampled})$ is 0.07 to 0.31 at $n=60$; with no error drawn, the E2 residual variance comes only from $m$ and the KG interval is too narrow. At $n=120$ (sampling fraction 0.93) strata are often censused and relative efficiencies infinite, so no verdict is summarised. Virchow2 seed 2 has $m=0$ on every test slide, so its E2 equals E1. %
\paragraph{Cross-fitted audit.} A UNI probe with 5-fold cross-fitted losses over all 399 slides ($R=23.6\%$, AUROC 0.814) gave non-oracle designs 58 to 65 at $n=60$ (MC SE about 2) and oracle Neyman 68; it is a conditional sampling experiment, not a locked-model audit, and is reported for completeness. %

\begin{table}[t]
\centering
\scriptsize
\setlength{\tabcolsep}{3pt} %
\caption{CAMELYON16 locked-model audit: gated ABMIL trained on the 270 official training slides, audited on the 129 official test slides. Dev.: 5-fold out-of-fold on the training slides; errors on test with the archive error in \%; $\bar m$: mean predicted error on test (\%).} %
\label{tab:s_c16}
\begin{tabular}{@{}lrrrrrr@{}}
\toprule
Encoder & Seed & Dev.\ AUROC & Dev.\ err. & Test AUROC & Test err. & $\bar m$ \\ %
\midrule
UNI & 0 & 0.994 & 3 & 0.998 & 2 (1.6) & 1.0 \\ %
UNI & 1 & 0.989 & 5 & 0.999 & 3 (2.3) & 2.2 \\ %
UNI & 2 & 0.995 & 3 & 0.996 & 3 (2.3) & 1.2 \\ %
Virchow2 & 0 & 0.999 & 4 & 0.999 & 3 (2.3) & 0.9 \\ %
Virchow2 & 1 & 0.998 & 2 & 0.995 & 3 (2.3) & 1.1 \\ %
Virchow2 & 2 & 1.000 & 2 & 0.995 & 3 (2.3) & 0.0 \\ %
\bottomrule
\end{tabular}
\end{table}

\begin{table}[t]
\centering
\scriptsize
\setlength{\tabcolsep}{2pt} %
\caption{CAMELYON16 locked models: intervals and one-sided bounds over 102 rows per $n$ (6 models $\times$ 17 design and embedding cells; 10{,}000 draws). Cov.: two-sided 95\% coverage. U miss: largest rate of true error above the one-sided 95\% upper bound; rows $>0.05$: rows where it exceeds 0.05. L miss: largest rate below the lower bound. U and L misses refer to one-sided 95\% bounds, which lie inside the two-sided 95\% interval, so they can exceed one minus Cov. Mean upper bound for SRS and for the stratified designs (true error 0.016 to 0.023).} %
\label{tab:s_c16int}
\begin{tabular}{@{}rllrrrrl@{}}
\toprule
$n$ & Bound & Cov. & U miss & rows $>0.05$ & L miss & U, SRS & U, strata \\ %
\midrule
30 & KG-E2 & 0.532 to 1.000 & .466 & 68 & .025 & .096 & .074 to .264 \\ %
30 & KG-E1 & 0.986 to 1.000 & .000 & 0 & .050 & .120 & .117 to .308 \\ %
30 & HG & 0.986 to 1.000 & .000 & 0 & .014 & .113 & .301 to .668 \\ %
60 & KG-E2 & 0.828 to 1.000 & .172 & 70 & .042 & .057 & .054 to .116 \\ %
60 & KG-E1 & 1.000 to 1.000 & .000 & 0 & .068 & .064 & .062 to .131 \\ %
60 & HG & 1.000 to 1.000 & .000 & 0 & .000 & .062 & .299 to .547 \\ %
120 & KG-E2 & 0.794 to 1.000 & .206 & 40 & .074 & .028 & .016 to .061 \\ %
120 & KG-E1 & 0.824 to 1.000 & .227 & 18 & .000 & .029 & .023 to .061 \\ %
120 & HG & 0.986 to 1.000 & .014 & 0 & .000 & .028 & .078 to .093 \\ %
\bottomrule
\end{tabular}
\end{table}

\section{Deterministic covering sets}
\label{sec:s_fl}
One facility-location set of 60 PANDA slides with Voronoi weights errs by $+5.3$\,pt (E1) and $+2.5$\,pt (E2). Recomputed on 200 random 80\% archive subsamples, its E2 RMSE is below that of SRS-E2 in three of five PANDA runs, similar in one and worse in one (6.09 against 4.12\,pt), and it is biased on cross-fitted CAMELYON16 ($-8.7$ and $-5.4$\,pt). %

\section{False-negative rate and pen marks}
\label{sec:s_fnr}
ABMIL misses 49 of 1{,}544 positives (3.17\%), all in the less confident half of the archive (as for the probe); a 60-slide sample holds about 42 positives and 1.3 ABMIL false negatives (none in 26\% of samples). SRS-E2 gives a median FNR interval of 11.9\,pt for ABMIL; a median width of 10\,pt needs about 80 slides (87 and 58 with model-Neyman and a floor of 3). FM strata do not help for the FNR (Eq.\ $n$ 86 and 73 against 84 and 74 for score+site), while allocation by predicted error gives 137 and 126 (SRS-E2 81 and 74). KG coverage is 0.963 to 0.995 in all 96 FNR rows (truth above the interval 0 to 2.3\%, below 0.5 to 2.8\%), and the ratio estimators are biased by $-0.32$ to $+0.06$\,pt. %
Pen marks: against clean Radboud archive slides the error difference after grade standardization is $-1.0$\,pt [$-3.3$, 1.4]. At $n\in\{60,120\}$ the lower bound of the overall error exceeds $R_0$ in 0.006 to 0.027 of samples (without pen slides 0.022 to 0.046) and the upper bound falls below it in 0.005 to 0.105 (0.003 to 0.047); a one-sided Korn-Graubard test of the archive false-positive rate (lower bound above its value without pen slides) has low power for the 1.26\,pt rise at 60 to 240 slides (0.04 to 0.11; 0.03 to 0.06 without the pen slides). The 89 pen slides that the original split had placed in validation or test lower the error by 0.13\,pt. %

\section{Error predictor without a development set}
\label{sec:s_e2var}
Relative efficiency against the development-calibrated $m$ (E2, MSE ratio): $m=1-c$ gives 1.006 (probe, SRS, $n=60$) and 0.884 (ABMIL, SRS), 0.995 (ABMIL, score+site); a 20-slide pilot charged to the budget gives 0.57 to 0.78 and covers 0.888 for ABMIL at $n=60$, and the development $m$ with $n-20$ labels 0.64 to 0.86. The pilot form $m=\mathrm{clip}(s(1-c),0,1)$ with $s=(\sum\ell+0.5)/(\sum(1-c)+0.5)$ was not in the analysis plan. %

\end{document}